\pdfoutput=1

\documentclass[10pt,twocolumn]{article}
\usepackage[a4paper,top=2.2cm,bottom=2.2cm,left=2cm,right=2cm,
            columnsep=0.6cm,headheight=14pt,headsep=10pt]{geometry}
\usepackage[T1]{fontenc}
\usepackage[utf8]{inputenc}
\usepackage[scale=0.90]{tgheros}
\usepackage[helvratio=0.90]{newpxtext}
\usepackage{amsmath,amsthm}
\usepackage{newpxmath}
\usepackage{inconsolata}
\usepackage{microtype}
\usepackage{graphicx}
\usepackage[table]{xcolor}
\usepackage{booktabs,multirow}
\usepackage{caption,subcaption}
\usepackage{algorithm,algpseudocode}
\usepackage{enumitem,balance,needspace}
\usepackage{fancyhdr,titlesec}
\usepackage{tikz,tcolorbox,fontawesome5}
\usepackage{natbib}
\usepackage[hyperfootnotes=false]{hyperref}

\definecolor{brandnavy}{HTML}{1B365D}
\definecolor{linkblue}{HTML}{1D4E89}
\definecolor{accentteal}{HTML}{0D9488}
\definecolor{cardbg}{HTML}{F6F9FC}
\definecolor{cardborder}{HTML}{D6E2EE}
\definecolor{pillbg}{HTML}{FFFFFF}
\definecolor{pillborder}{HTML}{CBD5E1}
\definecolor{inkdark}{HTML}{0F172A}
\definecolor{inkmuted}{HTML}{475569}
\definecolor{groupbg}{HTML}{F3F4F6}
\definecolor{bestteal}{HTML}{E6F4F1}
\definecolor{bestblue}{HTML}{EAF1F8}

\newcommand{\onepassrow}{\rowcolor{bestteal}}
\newcommand{\irlspassrow}{\rowcolor{bestblue}}

\newtheorem{proposition}{Proposition}

\newcommand{\calibflow}{\textup{CalibFlow}}
\newcommand{\calibflowirls}{\textup{CalibFlow (IRLS)}}
\newcommand{\calibflowirlmild}{\textup{CalibFlow (IRLS-Mild)}}
\newcommand{\tr}{\operatorname{tr}}
\newcommand{\clip}{\operatorname{clip}}
\newcommand{\median}{\operatorname{median}}

\hypersetup{colorlinks=true,linkcolor=linkblue,citecolor=linkblue,urlcolor=linkblue,
  pdftitle={CalibFlow: Self-Calibrated Spectral Flow for Training-Free Model Merging},
  pdfauthor={Yan Hong, Ziheng Peng, Yujie Zhou, Zhihao Chen, Jun Lan, Huijia Zhu, Weiqiang Wang, Jianfu Zhang},
  pdfsubject={Technical Report -- InclusionAI, Ant Group},
  pdfkeywords={Model Merging, Multimodal Large Language Models, Spectral Flow, Training-Free Merging, CalibFlow, Uni-merge}}
\fancypagestyle{plain}{\fancyhead{}}

\titleformat{\section}{\large\bfseries\color{brandnavy}\raggedright}{\thesection}{.65em}{}
\titleformat{\subsection}{\normalsize\bfseries\color{inkdark}\raggedright}{\thesubsection}{.65em}{}
\titleformat{\paragraph}[runin]{\normalsize\bfseries\color{inkdark}}{}{0pt}{}
\titlespacing*{\section}{0pt}{10pt plus 2pt minus 2pt}{5pt plus 1pt}
\titlespacing*{\subsection}{0pt}{8pt plus 2pt minus 1pt}{3pt plus 1pt}
\titlespacing*{\paragraph}{0pt}{6pt plus 2pt minus 1pt}{.55em}
\AddToHook{cmd/normalsize/after}{\fontsize{10.5pt}{13pt}\selectfont}
\newcommand{\masthead}{%
  \noindent\raisebox{-2pt}{\includegraphics[height=18pt]{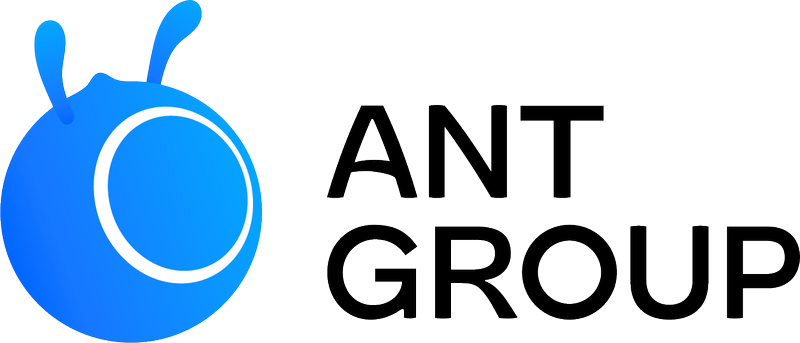}}%
  \hspace{8pt}{\color{pillborder}\rule[-2pt]{0.7pt}{18pt}}\hspace{8pt}%
  \raisebox{1.25pt}{\includegraphics[height=11.5pt]{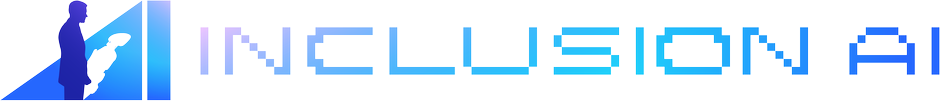}}%
  \hfill\raisebox{4pt}{\sffamily\small\textbf{\color{inkdark}Technical Report}%
    \color{inkmuted}\enspace\textperiodcentered\enspace December 2026}\par
  \vspace{6pt}{\color{brandnavy}\hrule height 0.9pt}
  \vspace{7pt}
  {\centering\fontsize{18pt}{22pt}\selectfont\bfseries\color{inkdark}
    \calibflow{}: Self-Calibrated Spectral Flow\\for Training-Free Model Merging\par}
  \vspace{7pt}{\color{brandnavy!65}\hrule height 0.55pt}
  \vspace{7pt}
  {\centering\normalsize\bfseries\color{inkdark}\setlength{\baselineskip}{13.5pt}
    Yan Hong$^{1}$,\enspace Ziheng Peng$^{2}$,\enspace Yujie Zhou$^{3}$,\enspace Zhihao Chen$^{1}$,\\
    Jun Lan$^{\ast,1}$,\enspace Huijia Zhu$^{1}$,\enspace Weiqiang Wang$^{1}$,\enspace Jianfu Zhang$^{\ast,3}$\par}
  \vspace{4pt}
  {\centering\small\color{inkmuted}\setlength{\baselineskip}{12pt}
    $^{1}$Ant Group\qquad $^{2}$Gaoling School of Artificial Intelligence, Renmin University of China\\
    $^{3}$Shanghai Jiao Tong University\par}
  \vspace{7pt}}

\newcommand{\modelbadge}{%
  \tikz[baseline=-3pt,x=1pt,y=1pt]{
    \fill[orange!64!yellow] (0,0) circle (4.6pt);
    \fill[inkdark] (-1.65,1) circle (.56pt) (1.65,1) circle (.56pt);
    \draw[inkdark,line width=.7pt,line cap=round] (-2,-.85) .. controls
      (-1,-2.7) and (1,-2.7) .. (2,-.85);}}
\newcommand{\resource}[3]{%
  \href{#1}{\tikz[baseline=(pill.base)]{
    \node[draw=pillborder,fill=pillbg,line width=.55pt,rounded corners=9pt,
          inner xsep=10pt,inner ysep=0pt,minimum height=19pt,
          font=\small\sffamily\bfseries,text=linkblue] (pill) {\strut #2\enspace #3};}}}
\newcommand{\resources}{%
  \centering
  \resource{https://github.com/inclusionAI/Uni-merge}{\faGithub}{Code}\quad
  \resource{https://www.inclusion-ai.org/Uni-merge/}{\faGlobe}{Project Page}\quad
  \resource{https://huggingface.co/collections/inclusionAI/uni-merge}{\modelbadge}{Hugging Face Models}\par
  \vspace{5pt}
  {\footnotesize\color{inkmuted}\setlength{\baselineskip}{11pt}%
    \faEnvelope[regular]\enspace\textbf{Lead Author:}\enspace
    Yan Hong \href{mailto:yanhong.sjtu@gmail.com}{\textless yanhong.sjtu@gmail.com\textgreater}\\
    \textbf{Correspondence$^{\ast}$:}\enspace
    Jun Lan \href{mailto:yelan.lj@antgroup.com}{\textless yelan.lj@antgroup.com\textgreater},\enspace
    Jianfu Zhang \href{mailto:c.sis@sjtu.edu.cn}{\textless c.sis@sjtu.edu.cn\textgreater}\par}}

\begin{document}
\normalsize
\twocolumn[{
\masthead
\begin{tcolorbox}[width=\textwidth,colback=cardbg,colframe=cardborder,boxrule=0.6pt,
  arc=5pt,boxsep=0pt,left=13pt,right=13pt,top=10pt,bottom=9pt,before={},after={}]
{\centering\normalsize\bfseries\color{brandnavy}Abstract\par}
\vspace{4pt}
When specialist models share a pretrained checkpoint, their weights record what parameters moved but not which inputs depend on each move.
If domain activations overlap while update energies span two orders of magnitude, parameter averaging dilutes small-norm updates, weight-only objectives miss activation-sensitive directions, and equilibrium activation regressions amplify drift on poorly sampled modes.
\textbf{\calibflow{}} resolves all three conflicts in two closed-form passes per layer.
\emph{Dual-Metric Pilot Flow} blends each specialist's weight proxy with unlabeled prompt activations by directional alignment, optionally anchors the pretrained model (Base) as a zero-target boundary on general prompts, and solves a uniform-weight pilot.
\emph{Residual-Calibrated Spectral Flow} then maps relative pilot errors into bounded smooth weights and restarts width-normalized finite-time spectral flow from the same update sum, locking the joint kernel to Base while bounding weak-mode drift.
Evaluated on five base models spanning Qwen3.5 (0.8B--9B) and Gemma-4-12B-IT over five suites of 4 to 16 experts without retuning, \textbf{\calibflow{}} raises both retention and absorption, beating WUDI on Gemma-4-12B-IT by $+4.55\%$ retention and $+2.37\%$ absorption ($23/25$ tasks) while preventing WUDI's multimodal collapse at 16 experts ($+63.13\%$ absorption at 0.8B and $+13.41\%$ at 9B).
We release code and merged checkpoints for single-model multi-skill deployment without retraining or routing.
\par\vspace{5pt}{\color{cardborder}\hrule height 0.45pt}\vspace{5pt}
\resources
\end{tcolorbox}
\vspace{6pt}
}]
\thispagestyle{plain}
\begingroup
\renewcommand\thefootnote{}%
\footnotetext{\textsuperscript{$\ast$}Corresponding authors.}%
\endgroup
\setlength{\abovedisplayskip}{6pt plus 2pt minus 2pt}
\setlength{\belowdisplayskip}{6pt plus 2pt minus 2pt}

\setlength{\parskip}{1.6pt plus .5pt}
\section{Introduction}

Foundation models are routinely adapted into single-domain specialists for visual grounding, document OCR, chart reasoning, GUI navigation and domain question answering. Serving every specialist separately multiplies inference memory and blocks cross-skill composition, whereas joint multi-task retraining demands simultaneous access to every training corpus. \emph{Training-free model merging} resolves this deployment bottleneck by fusing specialist checkpoints that share a pretrained base model (Base) into one deployable model without retraining or inference-time routing \citep{ilharco2023editing,yang2026survey}. Effective merging must unify specialist skills while preserving the broad out-of-distribution generalization of Base.

\begin{figure*}[t]
    \centering
    \includegraphics[width=\textwidth]{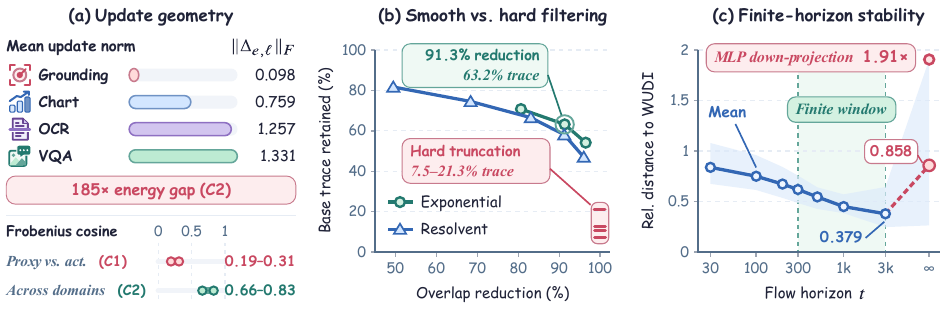}
    \caption{\textbf{Three geometric conflicts govern multimodal merging.} (a) \textbf{C1:} Weight proxies align weakly with empirical prompt activations (Frobenius cosine $0.19$--$0.31$). \textbf{C2:} Prompt activations overlap strongly across domains ($0.66$--$0.83$), while squared mean update norms span $185\times$. (b) \textbf{C3:} Hard orthogonal projection retains only $7.5$--$21.3\%$ of the Base activation trace, versus $63.2\%$ under smooth spectral filtering. (c) At the equilibrium pseudoinverse ($\infty$), relative distance to WUDI rebounds to $0.858$ on average across 12 layers and reaches $1.91\times$ on MLP down-projections.}
    \label{fig:diagnosis}
\end{figure*}

Existing training-free methods follow three paradigms (\S\ref{sec:related}), yet each breaks down when domains overlap in activation space while specialist update energies span $185\times$ (Figure~\ref{fig:diagnosis}a). First, \emph{coordinate-space heuristics} such as Model Soups \citep{wortsman2022model}, Task Arithmetic \citep{ilharco2023editing}, TIES-Merging \citep{yadav2023ties} and DARE \citep{yu2024dare} average or prune weights element-wise without modeling input geometry, diluting small-norm updates such as Grounding along shared features. Second, \emph{weight-only spectral and interference methods}, including TSV-M \citep{gargiulo2025tsv}, CSP \citep{sun2026csp}, SVC \citep{li2026svc}, WUDI \citep{cheng2025wudi} and SWUDI \citep{wei2026swudi}, resolve conflicts using singular subspaces or parameter proxies; however, weight magnitude aligns poorly with prompt activations (Figure~\ref{fig:diagnosis}a) and provides no finite-time bound against drift on weakly constrained general directions. Third, \emph{activation-guided regressions} such as RegMean \citep{jin2023dataless}, RegMean++ \citep{nguyen2026regmeanpp} and Functional TSV \citep{gargiulo2026functionaltsv} protect empirical layer outputs, but inverting finite-sample Grams at equilibrium amplifies drift on poorly sampled modes while hard orthogonal projection discards most pretrained energy (Figure~\ref{fig:diagnosis}b--c). High-fidelity merging requires resolving all three conflicts at once.

\begin{figure*}[t]
    \centering
    \includegraphics[width=\textwidth]{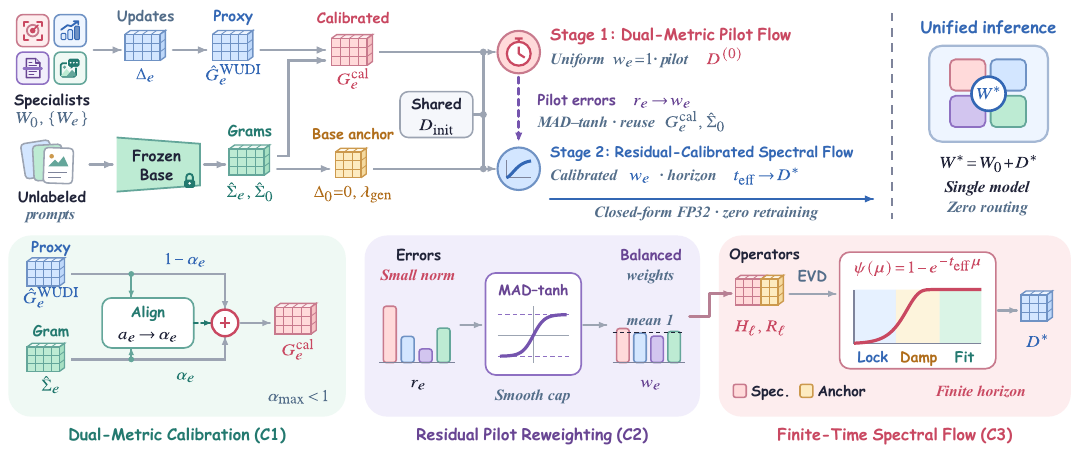}
    \caption{\textbf{Overview of \calibflow{} and its three geometric mechanisms.} \emph{Top:} At each linear layer, specialist updates $\Delta_e$ and frozen-Base prompt Grams $(\hat\Sigma_e,\hat\Sigma_0)$ feed two closed-form passes from a shared start $D_{\mathrm{init}}$: \emph{Stage~1 (Dual-Metric Pilot Flow)} solves a uniform-weight pilot $D^{(0)}$ to diagnose pilot errors $r_e$, and \emph{Stage~2 (Residual-Calibrated Spectral Flow)} restarts with MAD--tanh weights $w_e$ and reused metrics to produce one zero-routing checkpoint $W^*=W_0+D^*$. \emph{Bottom:} Three mechanisms directly counter C1--C3: alignment-adaptive dual-metric blending (left), smooth residual reweighting of small-norm specialists (center), and finite-horizon spectral filtering $\psi(\mu)=1-e^{-t_{\mathrm{eff}}\mu}$ that locks $\ker H_\ell$, damps weak modes and avoids pseudoinverse blow-up (right).}
    \label{fig:method}
\end{figure*}

We introduce \textbf{\calibflow{}} (\emph{Self-Calibrated Spectral Flow}), an activation-guided spectral merging framework that solves each linear layer in closed form across two stages starting from the update sum (Figure~\ref{fig:method}). In \emph{Stage~1 (Dual-Metric Pilot Flow)}, \calibflow{} mixes each specialist's weight proxy with unlabeled prompt activations according to their directional alignment, optionally incorporates Base as a zero-target boundary domain on unlabeled general prompts, and solves a uniform-weight finite-time pilot to measure each specialist's relative functional error. In \emph{Stage~2 (Residual-Calibrated Spectral Flow)}, \calibflow{} maps those pilot errors into smooth MAD--tanh weights and restarts width-normalized finite-time spectral flow from the same initial update; finite-horizon stopping locks the joint kernel to Base while smoothly damping weakly constrained directions without equilibrium inversion (Proposition~\ref{prop:flow}).

Across five pretrained base models from two architecture families, Qwen3.5 (0.8B, 2B, 4B and 9B; \citealp{qwen2026qwen35}) and Gemma-4-12B-IT \citep{gemma2026gemma4}, spanning five suites of 4 to 16 experts without hyperparameter retuning, \calibflow{} consistently advances both general retention and specialist absorption over competitive baselines. On Gemma-4-12B-IT, anchored \calibflow{} improves over WUDI by $+4.55\%$ in retention and $+2.37\%$ in absorption while winning $23/25$ tasks; on 16-expert cross-modal merges across 0.8B--9B, it preserves multimodal capability where weight-only WUDI degrades severely or collapses (Appendix~\ref{app:mix16}).

\Needspace{4\baselineskip}
\noindent\textbf{Contributions.}
\begin{itemize}[leftmargin=1.1em,itemsep=2pt,topsep=2pt]
    \item \textbf{Dual-Metric Pilot Flow (Stage~1).} We align weight proxies with unlabeled prompt Grams via adaptive mixing, integrate an optional zero-target Base boundary, and run a uniform-weight pilot solve to diagnose relative specialist errors without labeled data.
    \item \textbf{Residual-Calibrated Spectral Flow (Stage~2).} We convert pilot errors into smooth MAD--tanh weights and restart width-normalized finite-time spectral flow (Proposition~\ref{prop:flow}), preserving Base on the joint kernel while bounding drift on weak modes without equilibrium inversion.
    \item \textbf{Cross-architecture validation and open release.} Across five merging suites on Qwen3.5 (0.8B--9B) and Gemma-4-12B-IT, \calibflow{} advances both retention and absorption over competitive baselines, accompanied by open-source code and merged checkpoints (\href{https://github.com/inclusionAI/Uni-merge}{\texttt{GitHub}}).
\end{itemize}

\section{Related Work}
\label{sec:related}

\paragraph{Coordinate-space and heuristic merging.}
Early training-free methods operate directly on parameter coordinates: Model Soups averages checkpoints \citep{wortsman2022model}, Task Arithmetic adds task vectors \citep{ilharco2023editing}, TIES-Merging trims small entries and resolves sign conflicts \citep{yadav2023ties}, and DARE drops and rescales coordinates \citep{yu2024dare}. To refine global or layerwise mixing coefficients, subsequent methods weight updates by Fisher information \citep{matena2022merging}, test-time entropy in AdaMerging \citep{yang2024adamerging}, layer depth in LiNeS \citep{wang2025lines}, or layer-grouped alignment in Expert-Merging++ \citep{zhang2025expertmerging}. Related formulations frame merging as probabilistic inference in PoE-EBM \citep{bui2026poeebm} or target safety, RL retention and online adapter fusion via LED-Merging, SafeMERGE, RAM and K-Merge \citep{ma2025led,djuhera2026safemerge,yuan2026ram,shenaj2026kmerge}. Because coordinate rules ignore input feature geometry, they dilute small-norm updates such as localization whenever domains share active directions.

\paragraph{Weight-only spectral and interference-minimization merging.}
Matrix-level methods reduce parameter conflict by reshaping singular subspaces: TSV-M whitens stacked task singular vectors \citep{gargiulo2025tsv}, CSP shields the pretrained core subspace \citep{sun2026csp}, JNSP projects updates onto a joint null space \citep{xia2026jnsp}, and Iso-CTS, KnOTS, CoreSpace and PRIME separate shared and task-specific components \citep{marczak2025iso,stoica2025knots,panariello2025corespace,lee2026prime}. Complementary studies correct spectral over-accumulation in SVC \citep{li2026svc}, analyze spectral tails and alignment \citep{wang2026commonunique,shin2026gs3r,kim2026psa}, and characterize mergeability \citep{wang2026whydomore,rahamim2026willitmerge}. Rather than orthogonalizing weights directly, WUDI iteratively minimizes energy-normalized interference using parameter-proxy Grams \citep{cheng2025wudi}, and SWUDI accelerates this solve via spectral filtering \citep{wei2026swudi}. Singular structure alone, however, cannot identify which directions prompts actually excite at inference time.

\paragraph{Activation-guided and multimodal merging.}
Data-aware methods incorporate forward-pass statistics to preserve functional behavior across domains. RegMean and RegMean++ solve closed-form regressions over empirical activation Grams \citep{jin2023dataless,nguyen2026regmeanpp}, AMARIS and Functional TSV select or whiten subspaces in a data metric \citep{kang2026amaris,gargiulo2026functionaltsv}, ESM restricts merging to an essential subspace \citep{li2026esm}, and ProDistill transfers representations layer by layer \citep{xu2025prodistill}. In vision-language models, OptMerge unifies multimodal skills \citep{wei2026optmerge}, TAC-Merge coordinates cross-layer influence \citep{zhou2026crosslayer}, and recent analyses study temporal merging and hallucination transfer \citep{dziadzio2025time,li2026mergeheir}. Yet equilibrium Gram inversion on small prompt sets can amplify drift along poorly sampled general directions, while hard orthogonal projection sacrifices most pretrained activation energy. \calibflow{} bridges weight-proxy and activation-guided paradigms by combining both metrics adaptively, balancing residual errors across two passes, and stopping spectral flow at a finite horizon with an optional zero-target Base boundary.

\Needspace{6\baselineskip}
\section{Preliminaries and Empirical Motivation}
\label{sec:diagnosis}

\subsection{Functional Preservation}
Consider a linear layer of Base with pretrained weights $W_0$ and specialist updates $\Delta_e = W_e - W_0$. Following RegMean \citep{jin2023dataless}, the expected squared output discrepancy of a shared merged update $D$ on inputs $x$ from domain $e$ with second moment $\Sigma_e=\mathbb{E}[xx^\top]$ is
\[
 \mathbb{E}\|(D-\Delta_e)x\|_2^2
 =\tr\!\big((D-\Delta_e)\Sigma_e(D-\Delta_e)^\top\big).
\]
WUDI's normalized interference objective \citep{cheng2025wudi}, $\|(D-\Delta_e)\Delta_e^\top\|_F^2/\|\Delta_e\|_F^2$, recovers this exact quadratic form when $\Sigma_e$ is replaced by the unit-trace parameter proxy $\Delta_e^\top\Delta_e/\|\Delta_e\|_F^2$. Thus, the choice of quadratic metric determines \emph{where} in input space a merged layer preserves each specialist.

\subsection{Three Geometric Conflicts in Multimodal Merging}
\label{sec:pathologies}

Diagnosing four Qwen3.5-9B specialists (Grounding, Chart, VQA and OCR) reveals three coupled failure modes that motivate our design (Figure~\ref{fig:diagnosis}).

\paragraph{C1. Proxy--activation misalignment.}
Parameter proxies align only weakly with empirical prompt activations (Frobenius cosine $0.19$--$0.31$, Figure~\ref{fig:diagnosis}a). Update magnitude therefore fails to indicate which directions govern inference behavior: weight-only merging leaves activation-sensitive VQA directions underconstrained, whereas pure activation fitting overfits sampled directions and degrades Grounding, whose update norm is smallest (Appendix Table~\ref{tab:app_official22_full}).

\paragraph{C2. Overlapping subspaces with extreme norm disparity.}
Empirical prompt Grams overlap heavily across domains (cosine $0.66$--$0.83$), yet squared mean update norms vary by $185\times$ from Grounding to VQA (Figure~\ref{fig:diagnosis}a). Under uniform weights, a shared movement along an overlapping direction inflicts far larger relative distortion on small-norm specialists than on large-norm ones. Reweighting specialists by their relative functional error directly counters this asymmetry.

\paragraph{C3. Weakly constrained modes and equilibrium rebound.}
Protecting Base via hard orthogonal projection suppresses specialist overlap but discards $78.7$--$92.5\%$ of the Base activation trace, whereas smooth spectral filters retain $63.2\%$ while cutting overlap by $91.3\%$ (Figure~\ref{fig:diagnosis}b). Even without general prompts, weight-only spectral flow first approaches WUDI and then rebounds sharply near the equilibrium pseudoinverse, reaching $0.858$ relative distance on average and $1.91\times$ on poorly conditioned MLP down-projections (Figure~\ref{fig:diagnosis}c). Stopping at a finite horizon prevents weak-mode amplification before equilibrium inversion occurs.

\section{Method}
\calibflow{} resolves C1--C3 in two closed-form stages at every active linear layer (Figure~\ref{fig:method}). \emph{Stage~1 (Dual-Metric Pilot Flow)} constructs alignment-calibrated domain metrics with an optional zero-target Base boundary and solves a uniform-weight finite-time pilot to measure relative specialist errors. \emph{Stage~2 (Residual-Calibrated Spectral Flow)} converts those pilot errors into smooth specialist weights and restarts width-normalized finite-time spectral flow from the shared update sum.

\subsection{Stage 1: Calibrated Multi-Domain Objective}
\label{sec:method_obj}
At layer $\ell$, specialist $e\in\{1,\ldots,K\}$ defines an update $\Delta_{e,\ell}=W_{e,\ell}-W_{0,\ell}$ relative to Base $W_{0,\ell}$, while Base itself forms boundary domain $e=0$ with zero target $\Delta_{0,\ell}=0$. To match each domain where its inputs concentrate and scale its influence explicitly, we minimize the multi-domain quadratic objective
\begin{equation}
\begin{aligned}
 \min_{D_\ell}\;\mathcal J_\ell(D_\ell)
 &=\frac12\sum_{e=0}^{K} w_{e,\ell}\,\tr\!\big(
 \delta_{e,\ell}G_{e,\ell}^{\mathrm{cal}}\delta_{e,\ell}^{\top}\big),\\
 \delta_{e,\ell}&=D_\ell-\Delta_{e,\ell},
\end{aligned}
\label{eq:obj}
\end{equation}
where the unit-trace metric $G_{e,\ell}^{\mathrm{cal}}$ specifies \emph{where} to preserve domain $e$ and the scalar weight $w_{e,\ell}$ specifies \emph{how strongly}.

\paragraph{Dual-metric calibration (C1).}
To pair weight-space coverage with empirical input sensitivity, we combine each specialist's unit-trace WUDI proxy $\hat{G}_{e,\ell}^{\mathrm{WUDI}}$ \citep{cheng2025wudi} with empirical prompt activations captured in a single frozen forward pass without decoding responses. From the $L$ token positions of each flattened layer input, we sample $k=\min(32,L)$ evenly spaced rows $\lfloor jL/k\rfloor$ ($0\le j<k$) and normalize each block $X_i$ by its Frobenius norm so all $N$ prompts contribute equally to the unit-trace Gram $\hat\Sigma_{e,\ell}=\frac{1}{N}\sum_{i=1}^N X_i^\top X_i/\|X_i\|_F^2$.

We quantify proxy--activation alignment via the Frobenius cosine
$a_{e,\ell} = \langle \hat{G}_{e,\ell}^{\mathrm{WUDI}}, \hat{\Sigma}_{e,\ell} \rangle_F / \allowbreak\bigl(\|\hat{G}_{e,\ell}^{\mathrm{WUDI}}\|_F\|\hat{\Sigma}_{e,\ell}\|_F\bigr)$.
Whenever alignment falls below the layer mean $\bar a_\ell=K^{-1}\sum_{j=1}^K a_{j,\ell}$, we raise the activation share via $\alpha_{e,\ell} = \clip(\alpha_0 + \kappa_\alpha(\bar{a}_\ell - a_{e,\ell})/\bar{a}_\ell, \allowbreak\alpha_{\min}, \alpha_{\max})$ (defaulting to center $\alpha_0$ if $\bar a_\ell$ vanishes), yielding the blended metric
\begin{equation}
    G_{e,\ell}^{\mathrm{cal}} = (1 - \alpha_{e,\ell})\,\hat{G}_{e,\ell}^{\mathrm{WUDI}} + \alpha_{e,\ell}\,\hat{\Sigma}_{e,\ell}.
    \label{eq:gcal}
\end{equation}
This convex combination remains positive semidefinite with unit trace. Bounding $\alpha_{\max}<1$ guarantees positive curvature along every direction modified by specialist $e$, eliminating activation blindspots when few prompts are sampled.

\paragraph{Optional Base boundary.}
To actively suppress drift on out-of-distribution inputs, we include Base ($e=0$) with $G_{0,\ell}^{\mathrm{cal}}=\hat\Sigma_{0,\ell}$ built from unlabeled general prompts and weight $w_{0,\ell}=\lambda_{\mathrm{gen}}\ge0$. Setting $\lambda_{\mathrm{gen}}=0$ removes general prompts entirely.

\paragraph{Pilot error diagnosis and smooth reweighting (C2).}
Starting from the update sum $D_\ell(0)=\sum_{e=1}^K\Delta_{e,\ell}$, Stage~1 runs a uniform-weight pilot flow ($w_{e,\ell}=1$ for $e\ge1$, fixed $w_{0,\ell}=\lambda_{\mathrm{gen}}$) to obtain $D_\ell^{(0)}$ and measures each specialist's relative functional error,
\begin{equation}
    r_{e,\ell} = \frac{\tr\!\big(\delta_{e,\ell}^{(0)} G_{e,\ell}^{\mathrm{cal}} (\delta_{e,\ell}^{(0)})^\top\big)}{\tr\!\big(\Delta_{e,\ell} G_{e,\ell}^{\mathrm{cal}} \Delta_{e,\ell}^\top\big) \vee \epsilon}\vee\epsilon,
    \label{eq:residual}
\end{equation}
where $\delta_{e,\ell}^{(0)}=D_\ell^{(0)}-\Delta_{e,\ell}$ and $x\vee\epsilon=\max(x,\epsilon)$ applies a small numerical floor ($\epsilon=10^{-12}$). To boost under-represented small-norm specialists without letting outliers destabilize a layer \citep{huber1964robust}, we center log residuals at $m_\ell=\median_j(\log r_{j,\ell})$, scale by the median absolute deviation $\mathrm{MAD}_\ell=1.4826\,\median_j|\log r_{j,\ell}-m_\ell|$, and apply smooth bounded reweighting,
\[
 \tilde w_{e,\ell}=\exp\!\left(\gamma_{\max}\tanh\!\frac{\log r_{e,\ell}-m_\ell}{\tau\max(\mathrm{MAD}_\ell,0.25)}\right).
\]
Normalizing $w_{e,\ell}=K\tilde w_{e,\ell}/\sum_{j=1}^K\tilde w_{j,\ell}$ across specialists keeps total specialist weight fixed at $K$. Stage~2 then restarts spectral flow from the same initial sum $D_\ell(0)$ while reusing $(G_{e,\ell}^{\mathrm{cal}},\hat\Sigma_{0,\ell})$, avoiding iterative degradation around a perturbed base (Appendix~\ref{app:negatives}). We ablate this smooth two-pass rule against one-pass interference weights and hard-clipped variants in \S\ref{sec:analysis} and Appendix~\ref{app:repro}.

\subsection{Stage 2: Width-Normalized Finite-Time Spectral Flow}
\label{sec:method_flow}
For fixed metrics and weights, Eq.~\eqref{eq:obj} defines joint curvature $H_\ell=\sum_{e=0}^{K}w_{e,\ell}G_{e,\ell}^{\mathrm{cal}}$ and forcing $R_\ell=\sum_{e=1}^{K}w_{e,\ell}\Delta_{e,\ell}G_{e,\ell}^{\mathrm{cal}}$. Because $\Delta_{0,\ell}=0$, the Base boundary strengthens curvature along general directions without adding forcing.

Because $\tr(H_\ell)=K+\lambda_{\mathrm{gen}}$ whereas layer widths $d_{\mathrm{in}}$ vary widely across attention and MLP projections, an unscaled time horizon would damp narrow and wide layers unevenly. We therefore evolve gradient flow from $D_\ell(0)=\sum_{e=1}^K\Delta_{e,\ell}$ to a width-normalized horizon $t_{\mathrm{eff}}$ that fixes the mean spectral exponent at $t_s$:
\begin{equation}
\begin{gathered}
    \frac{\mathrm{d}D_\ell(t)}{\mathrm{d}t} = -\big(D_\ell(t) H_\ell - R_\ell\big),\\
    t_{\mathrm{eff}}=\frac{t_s d_{\mathrm{in}}}{K+\lambda_{\mathrm{gen}}}.
\end{gathered}
\label{eq:ode}
\end{equation}

To solve Eq.~\eqref{eq:ode} without dividing by near-zero eigenvalues (C3), we apply the exact exponential integrator \citep{hochbruck2010exponential} at $t=t_{\mathrm{eff}}$:
\begin{equation}
    D_\ell^* = D_\ell(0) + (R_\ell - D_\ell(0)H_\ell)\,t\varphi_1(tH_\ell),
    \label{eq:closed}
\end{equation}
where $\varphi_1(z)=(1-e^{-z})/z$ extends smoothly to $\varphi_1(0)=1$. Evaluating $\varphi_1(tH_\ell)$ via FP32 eigendecomposition $H_\ell=V_\ell\operatorname{diag}(\mu)V_\ell^\top$ applies a monotone spectral response $\psi(\mu)=1-e^{-t_{\mathrm{eff}}\mu}$ to each eigenmode (Figure~\ref{fig:method}): strongly excited specialist modes converge rapidly, weakly constrained modes are smoothly damped, and zero-curvature modes remain locked to Base.

\begin{proposition}[Finite-time preservation]
\label{prop:flow}
Let the metrics be positive semidefinite with unit trace, $w_{e,\ell}>0$ for $e\ge1$, $\sum_{e=1}^K w_{e,\ell}=K$, $w_{0,\ell}=\lambda_{\mathrm{gen}}\ge0$ and $0\le t_s<\infty$.
(i) The closed-form update $D_\ell^*$ uniquely solves Eq.~\eqref{eq:ode} at $t_{\mathrm{eff}}$.
(ii) The mean exponent $\frac{1}{d_{\mathrm{in}}}\sum_j t_{\mathrm{eff}}\mu_j=t_s$ is invariant to width, $K$ and $\lambda_{\mathrm{gen}}$.
(iii) For nonzero specialist updates and Eq.~\eqref{eq:gcal} with $0\le\alpha_{e,\ell}\le\alpha_{\max}<1$, we have $\|D_\ell^*v_j\|_2\le C_\ell\sqrt{\mu_j}$ on every unit eigenmode of $H_\ell$. Thus $W_{0,\ell}+D_\ell^*$ agrees exactly with Base on the joint kernel $\ker H_\ell$ in exact arithmetic.
\end{proposition}
\noindent Together, $\alpha_{\max}<1$ and finite $t_s$ ensure that weakly constrained modes stay close to Base before export rounding. Appendix~\ref{app:proof} provides the complete proof and remarks, and Algorithm~\ref{alg:calibflow} (Appendix~\ref{app:algo}) summarizes both stages.

\section{Experiments}
\subsection{Experimental Setup}
\label{sec:setup}

\renewcommand{\dbltopfraction}{0.82}
\begin{table*}[t]
\centering
\scriptsize
\renewcommand{\arraystretch}{0.95}
\setlength{\tabcolsep}{5.5pt}
\resizebox{\textwidth}{!}{%
\begin{tabular}{lcccccccc}
\toprule
\multirow{2}{*}{\textbf{Method}} & \multicolumn{2}{c}{\textbf{General}} & \multicolumn{2}{c}{\textbf{Specialist}} & \multicolumn{4}{c}{\textbf{Score by domain}} \\
\cmidrule(lr){2-3}\cmidrule(lr){4-5}\cmidrule(lr){6-9}
 & \textbf{Ret. (\%)} & \textbf{Avg} & \textbf{Abs. (\%)} & \textbf{Avg} & \textbf{Gnd} & \textbf{Chart} & \textbf{VQA} & \textbf{OCR} \\
\midrule
\rowcolor{groupbg}\multicolumn{9}{l}{\emph{Reference}} \\
\textrm{Qwen3.5-9B (Base)} & 100.00 & 71.69 & 88.58 & 75.57 & 78.59 & 74.68 & 72.86 & 75.14 \\
\emph{Single-Domain Specialists} & --- & --- & 100.00 & 87.10 & 91.08 & 78.84 & 79.82 & 91.60 \\
\midrule
\rowcolor{groupbg}\multicolumn{9}{l}{\emph{Baselines}} \\
\textrm{Mean} \citep{wortsman2022model} & 93.12 & 66.76 & 94.55 & 82.46 & 83.88 & 75.67 & 74.15 & 89.04 \\
\textrm{Mean + CSP} \citep{sun2026csp} & 92.80 & 66.53 & 94.46 & 82.35 & 83.78 & 75.75 & 74.14 & 88.77 \\
\textrm{Mean + SVC} \citep{li2026svc} & 93.49 & 67.03 & 97.50 & 85.21 & 87.51 & 75.45 & 78.80 & 91.13 \\
\textrm{Task Arithmetic (TA)} \citep{ilharco2023editing} & 84.19 & 60.36 & 83.98 & 72.14 & 47.84 & 71.59 & 75.49 & 89.79 \\
\textrm{TA + CSP} \citep{sun2026csp} & 85.07 & 60.99 & 84.56 & 72.66 & 48.92 & 71.18 & 76.86 & 89.73 \\
\textrm{TA + SVC} \citep{li2026svc} & 93.33 & 66.92 & 97.45 & 85.20 & 87.53 & 74.99 & \textbf{79.19} & 91.03 \\
\textrm{TIES-Merging} \citep{yadav2023ties} & 90.62 & 64.94 & 87.55 & 74.96 & 52.17 & 75.84 & 77.34 & \textbf{91.42} \\
\textrm{TSV-M} \citep{gargiulo2025tsv} & 96.62 & 69.24 & 94.80 & 82.53 & 78.66 & 75.25 & 78.06 & 91.21 \\
\textrm{OptMerge} \citep{wei2026optmerge} & 92.76 & 66.50 & 94.49 & 82.43 & 83.79 & 75.48 & 74.22 & 89.05 \\
\textrm{PoE-EBM} \citep{bui2026poeebm} & \underline{98.24} & \underline{70.43} & 92.44 & 79.58 & 90.45 & 75.81 & 72.13 & 76.87 \\
\textrm{RegMean} \citep{jin2023dataless} & 93.02 & 66.69 & 97.01 & 84.64 & 87.64 & 75.74 & 77.98 & 89.79 \\
\textrm{RegMean++} \citep{nguyen2026regmeanpp} & 87.77 & 62.92 & 91.45 & 78.86 & 87.10 & 72.94 & 74.48 & 77.26 \\
\textrm{ESM} \citep{li2026esm} & 82.84 & 59.39 & 76.17 & 64.87 & 37.41 & 65.02 & 73.43 & 81.64 \\
\textrm{Expert-Merging++} \citep{zhang2025expertmerging} & 89.94 & 64.48 & 88.16 & 75.74 & 56.90 & 74.36 & 77.78 & 90.14 \\
\textrm{ProDistill} \citep{xu2025prodistill} & 73.51 & 52.68 & 81.95 & 70.04 & 85.44 & 61.39 & 72.65 & 59.63 \\
\textrm{WUDI} \citep{cheng2025wudi} & 97.06 & 69.59 & \underline{98.39} & \underline{85.46} & \textbf{90.61} & \textbf{78.20} & 78.54 & 88.38 \\
\midrule
\rowcolor{groupbg}\multicolumn{9}{l}{\emph{Spectral flow}} \\
\irlspassrow
\textbf{\calibflow{}} & \textbf{98.32} & \textbf{70.46} & \textbf{98.88} & \textbf{86.36} & \underline{90.47} & \underline{76.91} & \underline{79.02} & \underline{91.27} \\
\bottomrule
\end{tabular}}
\caption{\textbf{Four-expert merging on Qwen3.5-9B (22 benchmarks): \calibflow{} leads all four summary metrics.} Avg and \emph{Score by domain} report unweighted raw means over 7 general tasks (Common7), 14 specialist tasks (Expert14) and each specialist domain (Gnd, Chart, VQA, OCR). Reference rows give pretrained Base and single-domain specialists on their native tasks. \textbf{Bold} and \underline{underlining} rank the top two distinct merged scores. Shading marks two-pass \calibflow{}; Table~\ref{tab:qwen9b_ablation} reports frozen-Base ($\lambda_{\mathrm{gen}}\in\{0,2\}$) and component ablations, and Appendix Table~\ref{tab:app_official22_full} lists per-domain absorption and protocol controls. Gnd denotes Grounding.}
\label{tab:official22}
\end{table*}

\paragraph{Models, scopes and baselines.}
Our proprietary suites (\S\ref{sec:results}) merge four or six Qwen3.5-9B specialists \citep{qwen2026qwen35}, updating all 248 active language linear matrices while freezing vision and non-2D parameters across WUDI \citep{cheng2025wudi} and all spectral flows (Appendix~\ref{app:repro}). To evaluate zero-retuning cross-family transfer, we apply the identical solver to six Gemma-4-12B-IT specialists \citep{gemma2026gemma4} across 328 active language matrices and 25 benchmarks (\S\ref{sec:gemma4}, Appendix~\ref{app:gemma4}). We further evaluate public Hugging Face Qwen3.5 checkpoints across 0.8B--9B on multimodal, cross-modal and 16-expert suites (Appendices~\ref{app:openweight} and~\ref{app:mix16}). Across our four-expert comparison of 29 baselines, matched-protocol runs are ranked jointly while historical-protocol baselines (including RegMean++) serve as reference context (Appendix Table~\ref{tab:app_official22_full}); Functional TSV is profiled separately for runtime and kernel stability (Appendices~\ref{app:cost} and~\ref{app:numerics}), and Uniform-Flow denotes the equal-weight control ($\alpha{=}0.5, w{=}1$).

\paragraph{Benchmarks and metrics.}
The four-expert suite spans 317,755 examples across 22 benchmarks, of which 297,625 evaluate 14 specialist tasks. \emph{Specialist absorption} averages merged-to-specialist ratios of summed scores equally across domains, in percent; absolute score differences are likewise expressed in \% on the native benchmark scale. \emph{General retention} measures the ratio of merged to Base macro accuracy (\%) on 7,552 out-of-distribution (OOD) examples across MMStar \citep{chen2024mmstar}, CV-Bench-3D \citep{tong2024cambrian}, BabyVision \citep{chen2026babyvision}, MATH-Vision \citep{wang2024mathvision}, SafetyVision, HRBench-8K \citep{wang2025hrbench} and V*Bench \citep{wu2024vstar}. The remaining 12,578 GQA test examples are tracked separately in Appendix~\ref{app:common7} \citep{hudson2019gqa}, and semantic grading defaults to Qwen3.6-35B-A3B \citep{qwen2026qwen36}.

\paragraph{Paired diagnostics.}
For mechanism ablations and statistical testing, we construct a 1,313-item diagnostic panel disjoint from calibration (used for model selection during development), pairing 801 specialist-corrected Base errors with 512 general OOD items from MathVista \citep{lu2024mathvista}, MME-RealWorld \citep{zhang2025mmerealworld} and ColorBench \citep{liang2025colorbench}. We report macro accuracy alongside exact two-sided McNemar tests \citep{mcnemar1947note}, with joint Holm--Bonferroni adjustments and pointwise Tango $95\%$ intervals in Appendix Table~\ref{tab:app_stat_rigor}.

\begin{table*}[t]
\centering
\scriptsize
\renewcommand{\arraystretch}{0.94}
\setlength{\tabcolsep}{4.2pt}
\resizebox{\textwidth}{!}{%
\begin{tabular}{lcccccccccc}
\toprule
\multirow{2}{*}{\textbf{Method}} & \multicolumn{2}{c}{\textbf{General}} & \multicolumn{2}{c}{\textbf{Specialist}} & \multicolumn{6}{c}{\textbf{Score by domain}} \\
\cmidrule(lr){2-3}\cmidrule(lr){4-5}\cmidrule(lr){6-11}
 & \textbf{Ret. (\%)} & \textbf{Avg} & \textbf{Abs. (\%)} & \textbf{Avg} & \textbf{Gnd} & \textbf{Chart} & \textbf{VQA} & \textbf{OCR} & \textbf{GUI} & \textbf{Emb} \\
\midrule
\rowcolor{groupbg}\multicolumn{11}{l}{\emph{Reference}} \\
\textrm{Qwen3.5-9B (Base)} & 100.00 & 71.69 & 84.97 & 68.89 & 78.59 & 74.68 & 72.86 & 75.14 & 53.25 & 37.73 \\
\emph{Single-Domain Specialists} & --- & --- & 100.00 & 80.89 & 91.08 & 78.84 & 80.02 & 91.60 & 56.38 & 61.57 \\
\midrule
\rowcolor{groupbg}\multicolumn{11}{l}{\emph{Baselines}} \\
\textrm{Mean} \citep{wortsman2022model} & 91.83 & 65.83 & 90.78 & 74.06 & 81.81 & 74.31 & 72.18 & 86.88 & 53.22 & 49.95 \\
\textrm{Mean + CSP} \citep{sun2026csp} & 92.17 & 66.08 & 90.70 & 73.99 & 81.79 & 74.29 & 72.19 & 86.69 & 53.13 & 49.90 \\
\textrm{Mean + SVC} \citep{li2026svc} & 91.51 & 65.60 & \underline{96.04} & \underline{77.97} & 86.02 & \underline{74.86} & 75.72 & \underline{90.82} & 51.22 & 62.95 \\
\textrm{Task Arithmetic (TA)} \citep{ilharco2023editing} & 83.29 & 59.71 & 64.21 & 54.73 & 21.64 & 70.50 & 69.89 & 87.64 & 0.00 & 54.85 \\
\textrm{TA + CSP} \citep{sun2026csp} & 83.89 & 60.14 & 65.72 & 56.53 & 30.22 & 69.47 & 68.46 & 87.96 & 0.00 & 56.30 \\
\textrm{TA + SVC} \citep{li2026svc} & 91.02 & 65.25 & 95.75 & 77.77 & 85.80 & 74.13 & 75.51 & 90.71 & 49.88 & 64.30 \\
\textrm{TIES-Merging} \citep{yadav2023ties} & 91.16 & 65.35 & 72.32 & 62.74 & 47.31 & 72.93 & 73.39 & 90.43 & 0.00 & 60.99 \\
\textrm{TSV-M} \citep{gargiulo2025tsv} & 92.65 & 66.42 & 95.12 & 76.82 & 83.77 & 72.72 & 72.86 & 90.06 & 51.12 & \textbf{65.53} \\
\textrm{OptMerge} \citep{wei2026optmerge} & 92.37 & 66.22 & 90.54 & 73.88 & 81.91 & 74.25 & 71.66 & 86.60 & 53.16 & 49.72 \\
\textrm{PoE-EBM} \citep{bui2026poeebm} & 93.64 & 67.13 & 90.13 & 73.30 & \textbf{89.41} & 74.04 & 71.80 & 79.26 & \textbf{56.32} & 44.67 \\
\textrm{RegMean} \citep{jin2023dataless} & 93.11 & 66.75 & 92.92 & 76.07 & 85.76 & \textbf{74.88} & 74.16 & 88.72 & 53.92 & 51.25 \\
\textrm{RegMean++} \citep{nguyen2026regmeanpp} & 93.93 & 67.34 & 94.63 & 77.38 & 87.93 & 74.24 & \underline{76.39} & 89.40 & \underline{55.05} & 53.17 \\
\textrm{ESM} \citep{li2026esm} & 81.89 & 58.71 & 62.51 & 50.99 & 9.89 & 64.26 & 71.35 & 81.34 & 0.00 & 64.50 \\
\textrm{Expert-Merging++} \citep{zhang2025expertmerging} & 88.72 & 63.60 & 91.15 & 74.53 & 84.32 & 72.20 & 70.20 & 87.43 & 48.70 & 57.36 \\
\textrm{ProDistill} \citep{xu2025prodistill} & 90.85 & 65.13 & 94.80 & 77.78 & 88.67 & 72.50 & \textbf{78.81} & 89.62 & 52.47 & 55.47 \\
\textrm{WUDI} \citep{cheng2025wudi} & \underline{96.61} & \underline{69.26} & 95.53 & 77.49 & 88.99 & 73.49 & 71.20 & 89.28 & 50.46 & \underline{65.47} \\
\midrule
\rowcolor{groupbg}\multicolumn{11}{l}{\emph{Spectral flow}} \\
\irlspassrow
\textbf{\calibflow{}} & \textbf{97.81} & \textbf{70.12} & \textbf{96.99} & \textbf{78.65} & \underline{89.24} & 74.58 & 73.64 & \textbf{90.89} & 52.38 & 64.78 \\
\bottomrule
\end{tabular}}
\caption{\textbf{Six-expert merging on Qwen3.5-9B (25 benchmarks): anchored \calibflow{} leads both retention and absorption.} Avg and \emph{Score by domain} give unweighted raw means over 7 general tasks (Common7), 18 specialist tasks (Expert18) and each specialist domain. Reference rows give pretrained Base and single-domain specialists on their native tasks. \textbf{Bold} and \underline{underlining} rank the top two distinct merged scores. Shading marks \calibflow{} with 256 unlabeled general prompts ($\lambda_{\mathrm{gen}}{=}2$). Gnd and Emb denote Grounding and Embodied. Table~\ref{tab:qwen9b_ablation} reports anchor and horizon controls, and Appendix Table~\ref{tab:k6_frontier} lists all 24 methods.}
\label{tab:k6_main}
\end{table*}

\paragraph{Calibration and implementation.}
Canonical runs capture activations on frozen Base from 256 unlabeled prompts per domain (plus 256 unlabeled general prompts when $\lambda_{\mathrm{gen}}{>}0$); the initial four-expert benchmark additionally evaluates auxiliary capture on a frozen WUDI checkpoint using 3,176 curated or matched-size random prompts (Appendix~\ref{app:repro}). Every layer solves in FP32 via eigendecomposition at $t_s{=}2.5$ with stabilized cubic $\varphi_1$ near zero (Appendix~\ref{app:numerics}) before BF16 export; Appendices~\ref{app:repro} and~\ref{app:cost} detail defaults, code release and runtime.

\subsection{Main Results Across Merging Suites}
\label{sec:results}

\begin{table*}[t]
\centering
\footnotesize
\renewcommand{\arraystretch}{0.95}
\setlength{\tabcolsep}{3.0pt}
\resizebox{\textwidth}{!}{%
\begin{tabular}{@{}lrrrrrr@{\hspace{8pt}}rrrrrr@{}}
\toprule
\multirow{3}{*}{\textbf{Method}} & \multicolumn{6}{c}{\textbf{Multimodal ($K{=}8$, 17 tasks)}} & \multicolumn{6}{c}{\textbf{Cross-modal ($K{=}6$, 14 tasks)}} \\
\cmidrule(lr){2-7}\cmidrule(lr){8-13}
 & \multicolumn{2}{c}{\textbf{General}} & \multicolumn{2}{c}{\textbf{Spec.\ Abs.\ (\%)}} & \multicolumn{2}{c}{\textbf{Raw Avg}} & \multicolumn{2}{c}{\textbf{General}} & \multicolumn{2}{c}{\textbf{Spec.\ Abs.\ (\%)}} & \multicolumn{2}{c}{\textbf{Raw Avg}} \\
\cmidrule(lr){2-3}\cmidrule(lr){4-5}\cmidrule(lr){6-7}\cmidrule(lr){8-9}\cmidrule(lr){10-11}\cmidrule(lr){12-13}
 & Ret. & Avg & Core & All & Spec. & All & Ret. & Avg & Core & All & Spec. & All \\
\midrule
\rowcolor{groupbg}\multicolumn{13}{l}{\emph{Reference}} \\
Qwen3.5-9B (Base) & 100.00 & 74.52 & 92.23 & 98.15 & 64.18 & 69.05 & 100.00 & 74.52 & 93.26 & 95.43 & 67.80 & 71.64 \\
\emph{Single-Domain Specialists} & --- & --- & 100.00 & 100.00 & 66.66 & --- & --- & --- & 100.00 & 100.00 & 72.08 & --- \\
\midrule
\rowcolor{groupbg}\multicolumn{13}{l}{\emph{Baselines}} \\
Mean \citep{wortsman2022model} & 101.94 & 75.80 & 100.38 & 106.05 & 67.67 & 71.50 & 102.45 & 76.14 & 99.73 & 101.39 & 72.09 & 74.40 \\
Mean + CSP \citep{sun2026csp} & \underline{102.15} & \underline{75.92} & 100.86 & 106.44 & 68.08 & \textbf{71.77} & \textbf{102.72} & \textbf{76.33} & 99.48 & 101.22 & 71.92 & 74.44 \\
Mean + SVC \citep{li2026svc} & 101.77 & 75.56 & \underline{101.29} & 106.20 & 67.63 & 71.36 & 101.54 & 75.37 & \underline{100.93} & \underline{102.07} & 72.00 & 73.92 \\
Task Arithmetic (TA) \citep{ilharco2023editing} & 77.56 & 57.69 & 65.19 & 59.04 & 47.20 & 52.13 & 89.32 & 66.37 & 66.74 & 70.89 & 48.19 & 58.58 \\
TA + CSP \citep{sun2026csp} & 87.40 & 64.86 & 76.28 & 73.12 & 54.44 & 59.34 & 93.64 & 69.37 & 94.60 & 94.55 & 66.17 & 68.00 \\
TA + SVC \citep{li2026svc} & 100.85 & 74.86 & 97.70 & 101.87 & 65.60 & 69.96 & 99.13 & 73.67 & 99.41 & 100.35 & 70.67 & 72.38 \\
TIES-Merging \citep{yadav2023ties} & 97.95 & 72.80 & 82.30 & 93.02 & 57.37 & 64.63 & 91.66 & 68.08 & 93.72 & 92.89 & 65.66 & 67.04 \\
TSV-M \citep{gargiulo2025tsv} & 101.39 & 75.27 & 100.12 & 105.20 & 67.15 & 70.97 & 100.66 & 74.88 & 98.67 & 99.90 & 70.71 & 73.09 \\
OptMerge \citep{wei2026optmerge} & \textbf{102.17} & \textbf{75.94} & 100.49 & 105.89 & 67.76 & 71.61 & 102.66 & \underline{76.29} & 99.98 & 101.62 & \underline{72.14} & \underline{74.51} \\
PoE-EBM \citep{bui2026poeebm} & 80.79 & 60.06 & 49.11 & 49.48 & 42.40 & 50.71 & 72.99 & 53.90 & 83.65 & 86.10 & 59.96 & 56.50 \\
RegMean \citep{jin2023dataless} & 101.98 & 75.80 & 101.23 & \underline{106.85} & \underline{68.16} & \underline{71.76} & \underline{102.67} & 76.27 & 98.43 & 100.24 & 71.25 & 74.12 \\
RegMean++ \citep{nguyen2026regmeanpp} & 101.91 & 75.77 & 100.82 & 106.45 & 67.99 & 71.65 & 102.50 & 76.22 & 98.82 & 100.57 & 71.40 & 74.16 \\
ESM \citep{li2026esm} & 37.66 & 28.27 & 30.87 & 28.10 & 22.24 & 25.08 & 1.59 & 1.32 & 0.00 & 0.00 & 0.00 & 0.75 \\
WUDI \citep{cheng2025wudi} & 100.45 & 74.64 & 100.56 & 105.22 & 67.59 & 70.91 & 100.96 & 75.00 & 98.07 & 99.94 & 70.46 & 73.05 \\
\midrule
\rowcolor{groupbg}\multicolumn{13}{l}{\emph{Spectral flow}} \\
\irlspassrow
\textbf{\calibflow{}} & 101.44 & 75.37 & \textbf{102.44} & \textbf{107.42} & \textbf{68.28} & 71.62 & 101.97 & 75.84 & \textbf{102.98} & \textbf{103.84} & \textbf{73.28} & \textbf{74.75} \\
\bottomrule
\end{tabular}}
\caption{\textbf{Public open-weight Qwen3.5-9B suites: \calibflow{} leads specialist transfer across all 14 baselines.} \emph{General} reports Common-8 retention (\%) and raw mean (Avg). \emph{Spec.\ Abs.} reports absorption (\%) over specialists beating Base on every native task (Core, 5/8 or 5/6) and over all specialists (All). \emph{Raw Avg} averages distinct specialist tasks (Spec., 9 or 6) and all tasks equally (All, 17 or 14). Reference rows give Base and single-domain specialists (strongest native specialist where shared). \textbf{Bold} and \underline{underlining} rank the top two distinct merged scores; dashes (---) denote inapplicable entries. Shading marks \calibflow{} with 256 unlabeled general prompts ($\lambda_{\mathrm{gen}}{=}2$). Appendix~\ref{app:openweight} lists checkpoints and $\lambda_{\mathrm{gen}}\in\{0,1,2\}$ for 4B and 9B.}
\label{tab:openweight_main}
\end{table*}

\paragraph{Four proprietary specialists: leading every aggregate metric.}
On the 22-benchmark Qwen3.5-9B suite (Table~\ref{tab:official22}), \calibflow{} ranks first on all four summary metrics simultaneously, improving over WUDI \citep{cheng2025wudi} by $+1.26\%$ in general retention and $+0.49\%$ in specialist absorption ($+0.90$ raw specialist mean) while finishing in the top two across every domain.
Under frozen-Base capture with 256 random unlabeled prompts per domain (Table~\ref{tab:qwen9b_ablation}), unanchored \calibflow{} likewise beats matched-protocol WUDI (Appendix Table~\ref{tab:app_official22_full}) on all four domains ($+0.42\%$ absorption); adding the zero-target Base anchor lifts retention to $99.16\%$ ($+0.51\%$ above matched WUDI), with random unlabeled prompts matching or edging curated prompts on both axes.

\begin{table}[t]
\centering
\scriptsize
\renewcommand{\arraystretch}{0.94}
\setlength{\tabcolsep}{2.3pt}
\resizebox{\columnwidth}{!}{%
\begin{tabular}{@{}lrrrrr@{}}
\toprule
\multirow{2}{*}{\textbf{Method}} & \multicolumn{2}{c}{\textbf{General}} & \multicolumn{2}{c}{\textbf{Specialist}} & \multirow{2}{*}{\textbf{Raw25}} \\
\cmidrule(lr){2-3}\cmidrule(lr){4-5}
 & \textbf{Ret.} & \textbf{Avg} & \textbf{Abs.} & \textbf{Avg} & \\
\midrule
\rowcolor{groupbg}\multicolumn{6}{l}{\emph{Reference}} \\
Gemma-4-12B-IT (Base) & 100.00 & 63.28 & 77.34 & 55.08 & 57.37 \\
\emph{Single-Domain Specialists} & --- & --- & 100.00 & 68.70 & --- \\
\midrule
\rowcolor{groupbg}\multicolumn{6}{l}{\emph{Baselines}} \\
Mean & \underline{99.24} & \underline{62.80} & 84.73 & 57.90 & 59.27 \\
Mean + CSP & 98.53 & 62.35 & 85.09 & 57.99 & 59.21 \\
Mean + SVC & 87.34 & 55.27 & 91.50 & 62.44 & 60.43 \\
Task Arithmetic (TA) & 61.03 & 38.62 & 35.51 & 23.52 & 27.75 \\
TA + CSP & 62.78 & 39.73 & 38.95 & 26.30 & 30.06 \\
TA + SVC & 87.07 & 55.10 & 92.60 & 62.76 & 60.62 \\
TIES-Merging & 83.08 & 52.57 & 82.03 & 58.38 & 56.75 \\
TSV-M & 89.54 & 56.66 & 94.56 & 63.71 & 61.74 \\
OptMerge & \textbf{99.29} & \textbf{62.83} & 84.86 & 57.92 & 59.29 \\
PoE-EBM & 84.73 & 53.62 & 83.86 & 57.15 & 56.16 \\
RegMean & 98.72 & 62.47 & 94.46 & 62.27 & 62.33 \\
RegMean++ & 32.10 & 20.31 & 25.12 & 17.64 & 18.39 \\
ESM & 89.18 & 56.43 & 95.58 & \underline{65.71} & \underline{63.11} \\
Expert-Merging++ & 84.17 & 53.26 & 82.60 & 58.48 & 57.02 \\
ProDistill & 91.43 & 57.86 & 88.31 & 60.45 & 59.73 \\
WUDI & 92.02 & 58.23 & \underline{96.72} & 64.21 & 62.53 \\
\midrule
\rowcolor{groupbg}\multicolumn{6}{l}{\emph{Spectral flow}} \\
\irlspassrow
\textbf{\calibflow{}} & 96.57 & 61.11 & \textbf{99.09} & \textbf{65.98} & \textbf{64.62} \\
\bottomrule
\end{tabular}}
\caption{\textbf{Zero-retuning cross-family transfer on Gemma-4-12B-IT (25 benchmarks).} Metrics and baseline citations follow Table~\ref{tab:k6_main}; \textbf{Raw25} is the unweighted raw score mean across all 25 evaluated tasks (7 general and 18 specialist). \textbf{Bold} and \underline{underlining} rank merged models. Shading marks anchored \calibflow{} ($\lambda_{\mathrm{gen}}{=}1$, 256 general prompts), strictly dominating $12/16$ baselines.}
\label{tab:gemma4_main}
\end{table}

\begin{figure*}[t]
    \centering
    \includegraphics[width=\textwidth]{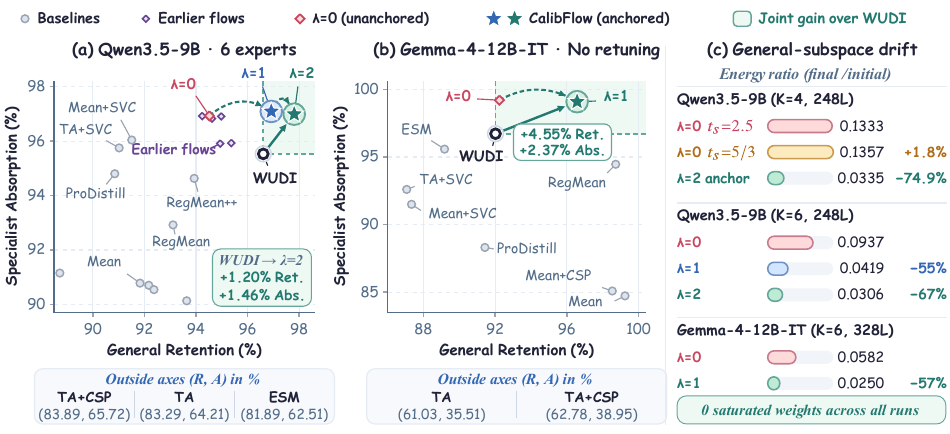}
    \caption{\textbf{Anchored \calibflow{} advances the retention--absorption frontier across architectures.} (a) Qwen3.5-9B with six experts across 22 methods. (b) Twelve representative Gemma-4-12B-IT merges without retuning (full 17-method matrix in Table~\ref{tab:gemma4_main}); green shading marks joint wins over WUDI on both axes. (c) Final-to-initial general-subspace energy ratios for Qwen3.5-9B ($K{=}4$ with matched-horizon control $t_s{=}5/3$, and $K{=}6$) and Gemma-4-12B-IT ($K{=}6$), confirming that the Base anchor suppresses general drift far more strongly than shortening flow time alone.}
    \label{fig:cross_arch}
\end{figure*}

\paragraph{Six proprietary specialists: anchoring resolves scaling tension.}
Adding GUI and Embodied specialists across 25 benchmarks sharpens the tension between retention and absorption (Table~\ref{tab:k6_main}): unanchored \calibflow{} lifts specialist absorption by $+1.40\%$ over WUDI \citep{cheng2025wudi} but concedes general retention. Introducing the zero-target Base boundary on 256 unlabeled general prompts eliminates this compromise and strictly dominates all 22 unanchored methods on both axes (Figure~\ref{fig:cross_arch}a), surpassing WUDI by $+1.20\%$ in retention and $+1.46\%$ in absorption ($+1.16$ specialist mean).
Stronger anchoring recovers $+3.29\%$ retention over the unanchored solver with no absorption loss, reversing the steepest general drops on MathVision ($+6.78\%$) and HRBench-8K ($+6.12\%$) to beat WUDI on $6/7$ general tasks while cutting general-subspace update energy by $67\%$ (Figure~\ref{fig:cross_arch}c). A horizon-matched unanchored control ($t_s{=}15/8$) still trails by $3.68\%$ in retention, confirming that the Base boundary rather than shorter flow time drives the gain; our 27-dataset overlap audit confirms zero exact file, pixel or COCO-ID matches (Appendix~\ref{app:k6_scaling}).

\paragraph{Public open-weight suites: consistent cross-modal advantage.}
\label{sec:public}
Across public Hugging Face Qwen3.5 checkpoints, \calibflow{} delivers the strongest specialist transfer on both an 8-expert multimodal suite and a 6-expert cross-modal suite pairing three text LLMs with three MLLMs (full-model scope with text experts excluded from visual layers; Table~\ref{tab:openweight_main}, full checkpoint inventory and protocol in Appendix~\ref{app:openweight}). Because conservative shrinking toward Base inflates ratios on weak experts that trail Base, we evaluate \emph{Core} absorption over specialists that strictly beat Base on every native task alongside all-expert and raw means.

At 9B, \calibflow{} tops all 14 baselines on every specialist metric across both suites: on multimodal merging it leads core absorption ($+1.15\%$ over Mean + SVC, $+1.88\%$ over WUDI \citep{cheng2025wudi}), all-expert absorption ($+0.57\%$ over RegMean) and specialist mean while raising retention $+0.99\%$ over WUDI, whereas heuristic and energy-based baselines (TA, TA + CSP, TIES-Merging, PoE-EBM and ESM) degrade sharply. On cross-modal merging, its lead widens to $+4.91\%$ core absorption and $+1.70$ overall raw mean over WUDI while topping all baselines in both specialist and overall raw means. This cross-modal advantage holds at Qwen3.5-4B ($+3.78\%$ core absorption over WUDI, $+2.10\%$ over Mean and $+1.86\%$ over RegMean++; Appendix~\ref{app:openweight}) and scales to 16-expert cross-modal merges across Qwen3.5-0.8B--9B, where anchored \calibflow{} beats WUDI by $+63.13\%$ absorption at 0.8B and $+13.41\%$ at 9B while preventing multimodal collapse (Appendix~\ref{app:mix16}).

\begin{figure*}[t]
    \centering
    \includegraphics[width=\textwidth]{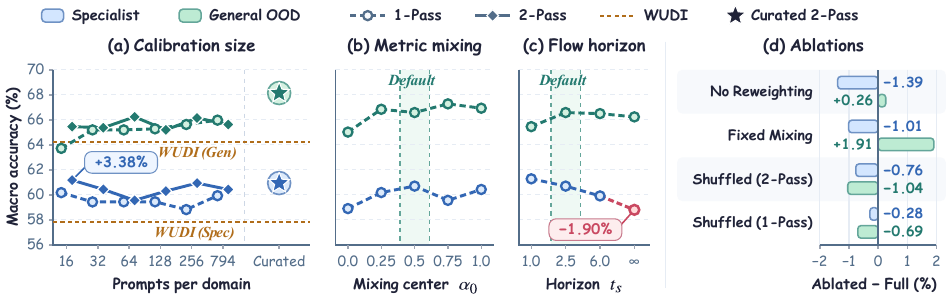}
    \caption{\textbf{Every component contributes and 16 unlabeled prompts suffice to beat WUDI.} (a) Nested random calibration draws and curated two-pass \calibflow{} (2-Pass, $\star$) on the 1,313-item diagnostic panel; full budget averages domain counts. (b) One-pass dual-metric sweep across mixing centers $\alpha_0$ with fixed endpoints. (c) One-pass horizons up to the thresholded equilibrium pseudoinverse ($\infty$), which loses $1.90\%$ specialist accuracy. (d) Ablated minus full accuracy (first two rows one-pass): fixed mixing trades specialist accuracy ($-1.01\%$) for general accuracy ($+1.91\%$).}
    \label{fig:ablations}
\end{figure*}

\paragraph{Cross-family transfer to Gemma-4-12B-IT: largest gains without retuning.}
\label{sec:gemma4}
Deploying the solver unchanged on six Gemma-4-12B-IT specialists \citep{gemma2026gemma4} across 328 language matrices (vision and audio frozen; Table~\ref{tab:gemma4_main}, Appendix~\ref{app:gemma4}) yields our largest cross-baseline margins. Anchored \calibflow{} defines the high-absorption frontier alongside OptMerge and RegMean (Figure~\ref{fig:cross_arch}b), strictly dominating $12/16$ baselines including RegMean++ (which collapses across architectures), TSV-M, ESM, TIES-Merging, PoE-EBM, Expert-Merging++ and ProDistill. It leads every method in specialist absorption ($+2.37\%$ over WUDI), specialist mean ($+1.77$ over WUDI) and Raw25 (the unweighted 25-task mean; $+2.09$ over WUDI and $+1.51$ over runner-up ESM).
Against WUDI \citep{cheng2025wudi}, anchored \calibflow{} simultaneously lifts retention by $+4.55\%$ and wins $23/25$ tasks (Appendix Figure~\ref{fig:gemma4_tasks}), including $+11.05\%$ on MathVision and $+2.08\%$ on SafetyVision, trailing only VStar and ViewSpatial. Enabling the general anchor ($\lambda_{\mathrm{gen}}{=}0{\to}1$) delivers $+4.33\%$ retention (MathVision $+11.61\%$) for just $-0.11\%$ absorption while cutting general-subspace update energy by $57\%$ (Figure~\ref{fig:cross_arch}c).

\subsection{Ablations and Paired Diagnostics}
\label{sec:analysis}

\begin{table}[t]
\centering
\scriptsize
\renewcommand{\arraystretch}{0.98}
\setlength{\tabcolsep}{3.0pt}
\resizebox{\columnwidth}{!}{%
\begin{tabular}{@{}lrrrr@{}}
\toprule
\multirow{2}{*}{\textbf{Variant (Qwen3.5-9B)}} & \multicolumn{2}{c}{\textbf{General}} & \multicolumn{2}{c}{\textbf{Specialist}} \\
\cmidrule(lr){2-3}\cmidrule(lr){4-5}
 & \textbf{Ret.} & \textbf{Avg} & \textbf{Abs.} & \textbf{Avg} \\
\midrule
\rowcolor{groupbg}\multicolumn{5}{l}{\emph{Four experts (22 benchmarks)}} \\
Zero-Data Flow ($\alpha{=}0$) & 97.44 & 69.83 & 98.14 & 85.73 \\
Uniform-Flow ($\alpha{=}0.5, w{=}1$) & 98.64 & 70.69 & 98.77 & \underline{86.32} \\
\calibflow{} (1-Pass, ablated) & \underline{98.97} & \underline{70.93} & \underline{98.78} & \textbf{86.36} \\
\calibflow{} (2-Pass, aux.\ curated) & 98.32 & 70.46 & \textbf{98.88} & \textbf{86.36} \\
\calibflow{} (Base, $\lambda_{\mathrm{gen}}{=}0$) & 98.11 & 70.31 & 98.68 & 86.27 \\
\irlspassrow
\textbf{\calibflow{}} (Base, $\lambda_{\mathrm{gen}}{=}2$)$^\dagger$ & \textbf{99.16} & \textbf{71.06} & 98.06 & 85.77 \\
\midrule
\rowcolor{groupbg}\multicolumn{5}{l}{\emph{Six experts (25 benchmarks)}} \\
Uniform-Flow & 94.62 & 67.83 & 96.83 & 78.56 \\
\calibflow{} ($\lambda_{\mathrm{gen}}{=}0, t_s{=}2.5$) & 94.52 & 67.76 & 96.93 & 78.60 \\
\calibflow{} ($\lambda_{\mathrm{gen}}{=}0, t_s{=}15/8$)$^\ddagger$ & 94.13 & 67.48 & \underline{97.02} & \underline{78.66} \\
\irlspassrow
\calibflow{} ($\lambda_{\mathrm{gen}}{=}1$)$^\dagger$ & \underline{96.92} & \underline{69.48} & \textbf{97.09} & \textbf{78.71} \\
\irlspassrow
\textbf{\calibflow{}} ($\lambda_{\mathrm{gen}}{=}2$)$^\dagger$ & \textbf{97.81} & \textbf{70.12} & 96.99 & 78.65 \\
\bottomrule
\end{tabular}}
\caption{\textbf{Component, anchor and horizon ablations on Qwen3.5-9B.} Four-expert top rows use auxiliary capture and the last two use frozen Base with 256 random prompts per domain; six-expert rows vary anchor weight and horizon. \textbf{Bold} and \underline{underlining} rank each block separately. $^\dagger$Adds 256 unlabeled general prompts. $^\ddagger$Unanchored matched-horizon control ($t_s{=}15/8$, frozen-Base Grams). Public Qwen3.5 and Gemma-4 ablations appear in Appendices~\ref{app:openweight} and~\ref{app:gemma4}.}
\label{tab:qwen9b_ablation}
\end{table}

\paragraph{Each stage contributes complementary gains.}
Removing dual-metric calibration (Zero-Data Flow, $\alpha{=}0$) reduces specialist absorption by $0.63\%$--$0.74\%$ and costs up to $1.53\%$ in general retention, while adding second-pass residual reweighting pushes four-expert absorption to its peak of $98.88\%$ ($+0.11\%$ over Uniform-Flow; Table~\ref{tab:qwen9b_ablation}, Appendix Figure~\ref{fig:pareto}). On the 1,313-item paired diagnostic set (Appendix Table~\ref{tab:paired_sota}), two-pass \calibflow{} outperforms WUDI \citep{cheng2025wudi} by $+3.14\%$ on specialist items and $+3.91\%$ on general OOD items, with both pooled gains surviving joint Holm--Bonferroni correction ($p_{\mathrm{Holm}}{=}0.039$, Appendix Table~\ref{tab:app_stat_rigor}).

\paragraph{Dual metrics and finite-time stopping prevent directional collapse.}
Replacing the blended metric with pure activations ($\alpha{=}1$) lifts VQA by $+14.1\%$ relative to weight-only flow but drops small-norm Grounding by $-5.5\%$, confirming why both metrics are required (Figure~\ref{fig:ablations}b,d). Shuffling mixing and weight pairs across experts degrades both specialist ($-0.76\%$) and general ($-1.04\%$) accuracy, and pushing the flow to its equilibrium pseudoinverse ($\infty$) drops specialist accuracy by $-1.90\%$ ($p{=}0.0107$, Figure~\ref{fig:ablations}c), directly validating finite-horizon stopping.

\paragraph{Sixteen unlabeled prompts suffice to beat WUDI.}
\calibflow{} operates in the ultra-low-data regime: with just $N{=}16$ random unlabeled prompts per domain (64 prompts total; Figure~\ref{fig:ablations}a), two-pass \calibflow{} already beats WUDI by $+3.38\%$ on specialist diagnostics ($p_{\mathrm{Holm}}{=}0.0144$, Appendix Table~\ref{tab:app_stat_rigor}). Under frozen-Base capture (Appendix Table~\ref{tab:k4_diagnostics}), 256 random unlabeled prompts match or outperform curated prompts on the full 22-benchmark suite without requiring labels or larger calibration pools.

\section{Conclusion}
\label{sec:conclusion}

Training-free model merging succeeds only when a single closed-form update respects three geometric constraints simultaneously: \emph{where} empirical inputs activate each layer, \emph{how strongly} norm-mismatched specialists pull, and \emph{when} spectral flow stops before weakly constrained modes diverge. \calibflow{} unifies these requirements in two lightweight passes per layer, delivering consistent joint gains in general retention and specialist absorption across five pretrained base models (Qwen3.5-0.8B--9B and Gemma-4-12B-IT) without task-specific retuning, while preventing the severe multimodal collapse of weight-only merging at 16 experts. Two concrete directions naturally follow: developing modality-aware or layerwise horizon and boundary schedules to combine \calibflow{}'s multimodal preservation with long-chain text reasoning in large cross-modal pools, and extending finite-time calibrated flow beyond linear projections to non-linear recurrent states and continual online expert assimilation.\label{sec:conclusion-end}

\setlength{\parskip}{0pt plus 1pt}
\normalsize
\section*{Limitations}
\phantomsection
\begingroup
\makeatletter
\def\@currentlabel{Limitations}
\label{sec:limitations}
\makeatother
\endgroup

\paragraph{Intrinsic trade-offs in high-multiplicity merging.}
Anchoring Base with $\lambda_{\mathrm{gen}}{>}0$ shifts curvature and shortens $t_{\mathrm{eff}}$. Although matched-horizon controls verify that the Base boundary drives retention rather than shorter flow time alone (trailing $\lambda_{\mathrm{gen}}{=}2$ by $3.68\%$ at $K{=}6$, Table~\ref{tab:qwen9b_ablation}, Appendix~\ref{app:k6_scaling}), stronger anchoring trades slightly against 16K-context text reasoning: in 16-expert cross-modal merges at 2B--9B, WUDI leads on the 16K reasoning benchmarks even as it degrades sharply on multimodal tasks (Appendix~\ref{app:mix16}).

\paragraph{Controlled scope and calibration sensitivity.}
Our evaluation targets multimodal and cross-modal merging on Qwen3.5 and Gemma-4 rather than text-only pools, with parameter scopes matched to each architecture (Appendices~\ref{app:openweight} and~\ref{app:gemma4}). General prompts are needed only for $\lambda_{\mathrm{gen}}{>}0$; our 27-dataset audit found zero exact file, pixel or COCO-ID matches across the 256 internal anchor prompts (128 drawn from COCO train2014, \citealp{lin2014coco}), though two share Visual Genome \citep{krishna2017visualgenome} scene IDs with GQA-val (Appendix~\ref{app:k6_scaling}) and exact hashing cannot exclude near-duplicates. Full-suite frozen-Base evaluation covers our primary four-expert configurations while extended budget and horizon sweeps use the diagnostic panel; seed variance across independent random calibration draws remains unquantified.

\paragraph{Compute overhead and export precision.}
Projected timings (Appendix Table~\ref{tab:efficiency}) assume ideal parallelism from precomputed Grams and exclude forward-pass capture; end-to-end cost depends on prompt budget and I/O. Finally, while Proposition~\ref{prop:flow} ensures exact Base agreement on $\ker H_\ell$ in FP32, BF16 export rounding can slightly perturb weak modes (Appendix~\ref{app:numerics}).\label{sec:limitations-end}

\section*{Broader Impact}

Consolidating specialists into one checkpoint reduces serving compute, provided deployments respect upstream licenses and validate OCR or grounding errors in clinical, financial, legal or assistive settings. Safety behavior also responds to anchoring: on Gemma-4-12B-IT, SafetyVision rises from $81.99\%$ unanchored to $83.14\%$ at $\lambda_{\mathrm{gen}}{=}1$, above Base and WUDI ($81.06\%$, Appendix Table~\ref{tab:gemma4_tasks}). Because accuracy alone can mask unsafe compliance or over-refusal, deployments should jointly audit harmful refusal and benign helpfulness.

\bibliography{custom}

\clearpage
\appendix

\section{Computational Cost}
\label{app:cost}

We separate time projections from memory measurements for all 248 active matrices (Table~\ref{tab:efficiency}).

\begin{table}[ht]
\centering
\footnotesize
\renewcommand{\arraystretch}{1.02}
\setlength{\tabcolsep}{2.6pt}
\resizebox{\columnwidth}{!}{%
\begin{tabular}{@{}>{\raggedright\arraybackslash}p{158pt}rrr@{}}
\toprule
\textbf{Solver (248 Active Matrices)} & \textbf{8-GPU} & \textbf{1-GPU} & \textbf{VRAM} \\
\midrule
\textrm{Task Arithmetic} \citep{ilharco2023editing} & 0.3\,s & 2.4\,s & 6.06\,GiB \\
\textrm{TIES}-Merging / \textrm{DARE-TIES}\newline \citep{yadav2023ties,yu2024dare} & 1.4/1.8\,s & 10.9/14.5\,s & 10.2/11.7\,GiB \\
\textrm{TSV-M} (layer SVD, \citealp{gargiulo2025tsv}) & 3.1\,m & 24.9\,m & 7.40\,GiB \\
\textrm{Uniform-Flow} & 3.2\,m & 25.5\,m & 10.57\,GiB \\
\textrm{Zero-Data Flow} & 13.9\,m & 111.4\,m & 10.57\,GiB \\
\textbf{\calibflow{}} (1-Pass) & 13.5\,m & 108.3\,m & 13.01\,GiB \\
\textbf{\calibflowirls{}} (2-Pass) & 15.8\,m & 126.3\,m & 13.38\,GiB \\
\midrule
\textrm{WUDI}$^\dagger$ (Adam 300, \citealp{cheng2025wudi}) & 18.2\,m & 145.3\,m & 9.83\,GiB \\
\textbf{\calibflow{}}$^\dagger$ (same host) & 17.0\,m & 136.1\,m & 12.64\,GiB \\
\bottomrule
\end{tabular}}
\caption{\textbf{Projected solver times and measured peak allocations for 248 matrices.} We time one representative per shape, weight by multiplicity and assume ideal parallel scaling. The dagger marks a second host pairing WUDI and \calibflow{}. Timings start with precomputed Grams and exclude anchor construction and capture. On the first host, the 32 MLP down-projections ($4096{\times}12288$) dominate both proposed solvers.}
\label{tab:efficiency}
\end{table}

On the second host, we project $17.0$ minutes for one pass and $18.2$ for 300-step WUDI \citep{cheng2025wudi} on eight GPUs. Our solvers peak at 12.6--13.4\,GiB excluding caches (see \ref{sec:limitations}).

\paragraph{Measured cost on real weights.}
We profiled all 248 editable Qwen3.5-9B matrices on the curated four-expert cohort (Table~\ref{tab:b2_runtime}). We compared our solvers with Functional TSV \citep{gargiulo2026functionaltsv} and RegMean-FG, a nonsequential control for RegMean++ \citep{nguyen2026regmeanpp}.
A single-GPU cold replay of 3,176 prompts took 3,765.48\,s including $45.71$\,s for model loading, with $75.0$\,GB peak allocation.
All traces (3,176/3,176) matched byte for byte. The merges used the frozen traces. Materializing and verifying the shared FP32 Grams took $350.18$\,s.

\begin{table}[H]
\centering
\footnotesize
\setlength{\tabcolsep}{2pt}
\resizebox{\columnwidth}{!}{%
\begin{tabular}{@{}lrrrrrr@{}}
\toprule
& \multicolumn{4}{c}{Worker seconds} & Wall s & Count \\
\cmidrule(lr){2-5}
Method & Solve & \texttt{eigh} & SVD & Linear & Export & CPU \\
\midrule
RegMean-FG (0.9) & 119.7 & 0 & 0 & 91.2 & 1,187.9 & 57 \\
RegMean-FG (0.5) & 131.7 & 0 & 0 & 103.6 & 887.5 & 89 \\
Functional TSV & 10,098.5 & 5,148.3 & 4,921.9 & 0 & 1,682.3 & 120 \\
CalibFlow-IRLS (mean) & 7,941.3 & 7,845.9 & 0 & 0 & 1,513.8 & 125 \\
CalibFlow-IRLS (median) & 7,886.7 & 7,789.6 & 0 & 0 & 1,383.5 & 125 \\
CalibFlow (unit pilot) & 4,057.1 & 4,000.4 & 0 & 0 & 778.6 & 63 \\
\bottomrule
\end{tabular}}
\caption{\textbf{Computational cost with fixed Grams on 248 matrices.} RegMean-FG omits the sequential step of RegMean++ \citep{nguyen2026regmeanpp}. Functional TSV \citep{gargiulo2026functionaltsv} uses the same Grams. Solve sums synchronized worker times, including decompositions and linear solves. Export measures elapsed time including profiling and I/O. CPU counts retries.}
\label{tab:b2_runtime}
\end{table}

The synchronized eigensolver path accounts for $98.6$--$98.8\%$ of \calibflow{} worker solve time, including 7,789.6 of 7,886.7\,s for median-centered IRLS and 4,000.4 of 4,057.1\,s for its unit-weight pilot.
The timer includes accelerator attempts, data transfers and CPU retries. Median-centered IRLS retried 125 of 496 calls on the CPU. These timings measure the combined execution path and do not isolate accelerator throughput or CPU time.
RegMean-FG scales off-diagonal entries as indicated and omits the sequential propagation of merged features in RegMean++. Its separate kernel eigensolve contributes to profiling only. We use these exports only to study computational cost and numerical behavior.

\section{Layerwise Algorithm}
\label{app:algo}

Algorithm~\ref{alg:calibflow} uses two calls to the same flow. We form deltas in BF16, solve in FP32, then round the update before adding it to Base. We suppress layer indices and write $G_e=G_{e,\ell}^{\mathrm{cal}}$ and $\lambda=\lambda_{\mathrm{gen}}$.

\begin{algorithm}[H]
\caption{\calibflow{} at one active layer}
\label{alg:calibflow}
\footnotesize
\begin{algorithmic}[1]
\Require $W_0$, specialist updates and unit-trace Grams $\{\Delta_e,\hat\Sigma_e\}_{e=1}^K$, $t_s$ (default $2.5$), $\lambda\ge0$, and $\hat\Sigma_0$ if $\lambda>0$.
\Statex \textbf{Stage 1. Calibrated multi-domain objective}
\State For $e=1,\ldots,K$, form $\hat G_e^{\mathrm{WUDI}}=\Delta_e^\top\Delta_e/\|\Delta_e\|_F^2$.
\State Compute $a_e,\alpha_e$ by dual-metric calibration (\S\ref{sec:method_obj}) and form $G_e$ by Eq.~\eqref{eq:gcal}.
\State Set $\Delta_0=0$, $w_0=\lambda$. Use $G_0=\hat\Sigma_0$ if $\lambda>0$, otherwise omit domain zero.
\Statex \textit{The one-pass ablation is in Appendix~\ref{app:repro}.}
\State $D^{(0)}\gets\Call{Flow}{\lambda,1,\ldots,1}$.
\State $u_e\gets\log r_e$ from Eq.~\eqref{eq:residual}.
\State $m\gets\median_j u_j$, $s\gets\max(1.4826\,\median_j|u_j-m|,0.25)$.
\State $\tilde w_e\gets\exp(\gamma_{\max}\tanh((u_e-m)/(\tau s)))$.
\State $w_e\gets K\tilde w_e/\sum_{j=1}^K\tilde w_j$ for $e\ge1$.
\State $D^*\gets\Call{Flow}{\lambda,w_1,\ldots,w_K}$.
\State \Return $\operatorname{BF16}(W_0+\operatorname{BF16}(D^*))$.
\Statex \textbf{Stage 2. Width-normalized finite-time spectral flow}
\Function{Flow}{$w_0,w_1,\ldots,w_K$}
    \State $H\gets\sum_{e=0}^K w_eG_e$, \quad $R\gets\sum_{e=1}^K w_e\Delta_e G_e$.
    \State $D(0)\gets\sum_{e=1}^K\Delta_e$, \quad $t_{\mathrm{eff}}\gets t_s d_{\mathrm{in}}/(K+\lambda)$.
    \State Eigendecompose $H$ in FP32.
    \State \Return the closed-form exponential update (\S\ref{sec:method_flow}) using stabilized $\varphi_1$.
\EndFunction
\end{algorithmic}
\end{algorithm}

\section{Proof of \texorpdfstring{Proposition~\ref{prop:flow}}{Proposition 1}}
\label{app:proof}

\noindent\emph{Proof sketch.} Integrate each mode and use the trace identity. Since $\lambda_{\mathrm{gen}}\hat\Sigma_{0,\ell}\succeq0$, the weight proxy and Cauchy--Schwarz bound the initial update and forcing by multiples of $\sqrt{\mu_j}$.

\begin{proof}[Proof]
\textbf{(i) Exact closed-form solution.}
Let $H_\ell = V_\ell \Lambda V_\ell^\top$ with $\Lambda = \operatorname{diag}(\mu_1,\dots,\mu_{d_{\mathrm{in}}})$, $\mu_j \ge 0$, and $V_\ell^\top V_\ell = I_{d_{\mathrm{in}}}$. Setting $\widetilde{D}(t) = D_\ell(t)V_\ell$ and $\widetilde{R} = R_\ell V_\ell$ decouples Eq.~\eqref{eq:ode} into independent scalar-rate vector ODEs for each column $j$,
\begin{equation}
    \frac{\mathrm{d}\widetilde{d}_j(t)}{\mathrm{d}t} + \mu_j\widetilde{d}_j(t) = \widetilde{r}_j,
    \quad \widetilde{d}_j(0) = D_\ell(0)v_j.
\end{equation}
Integrating with factor $e^{\mu_j t}$ on $[0,t_{\mathrm{eff}}]$ yields
\begin{align}
    \widetilde{d}_j(t_{\mathrm{eff}})
    &= e^{-\mu_j t_{\mathrm{eff}}}\widetilde{d}_j(0) + \int_0^{t_{\mathrm{eff}}} e^{-\mu_j(t_{\mathrm{eff}}-s)}\widetilde{r}_j\,\mathrm{d}s \nonumber \\
    &= \widetilde{d}_j(0) + (\widetilde{r}_j{-}\mu_j\widetilde{d}_j(0))\,t_{\mathrm{eff}}\varphi_1(t_{\mathrm{eff}}\mu_j),
\end{align}
where $\varphi_1(z) = (1{-}e^{-z})/z$ extends continuously to $\varphi_1(0){=}1$, handling $\mu_j{=}0$ without division by zero. Multiplying on the right by $V_\ell^\top$ gives the closed-form update $D_\ell^*$ in \S\ref{sec:method_flow}. Uniqueness follows from the linear ODE.

\textbf{(ii) Invariance of the mean exponent.}
The specialist weights sum to $K$. The Base term contributes trace $\lambda_{\mathrm{gen}}$ and zero forcing. For every $\lambda_{\mathrm{gen}}\ge0$, unit-trace normalization gives
\[
 \frac{t_{\mathrm{eff}}}{d_{\mathrm{in}}}\sum_j\mu_j
 =\frac{t_s}{K+\lambda_{\mathrm{gen}}}\tr(H_\ell)
 =t_s.
\]

\textbf{(iii) Base preservation on low-curvature modes.}
Suppress $\ell$ and write $G_e=G_{e,\ell}^{\mathrm{cal}}$, $t=t_{\mathrm{eff}}$. Let $Hv=\mu v$ with $\|v\|_2=1$ and put $H_+=\sum_{e=1}^K w_eG_e$. For fixed specialist weights, the zero target leaves $R$ unchanged. Since $H-H_+=\lambda_{\mathrm{gen}}\hat\Sigma_0\succeq0$, Eq.~\eqref{eq:gcal} implies
\begin{equation}
 \sum_{e=1}^K w_e(1-\alpha_e)\frac{\|\Delta_e v\|_2^2}{\|\Delta_e\|_F^2}
 \le v^\top H_+v \le \mu .
 \label{eq:anchor_energy}
\end{equation}
All sums below run over specialists only.

Each summand is nonnegative, so $\|\Delta_e v\|_2\le
\|\Delta_e\|_F\sqrt{\mu/[w_e(1-\alpha_e)]}$. Applying Cauchy--Schwarz to $\|D(0)v\|_2\le\sum_e\|\Delta_e v\|_2$ and using the \emph{sum} in Eq.~\eqref{eq:anchor_energy} yields $\|D(0)v\|_2\le A\sqrt\mu$, where
\begin{equation}
  A^2=\sum_e\frac{\|\Delta_e\|_F^2}{w_e(1-\alpha_e)} .
\end{equation}
For the forcing term, set $B^2=\|\sum_e w_e\Delta_e G_e\Delta_e^\top\|_2$ (spectral norm). For any unit output vector $u$, Cauchy--Schwarz applied to the stacked vectors $\big(\sqrt{w_e}G_e^{1/2}\Delta_e^\top u\big)_e$ and $\big(\sqrt{w_e}G_e^{1/2}v\big)_e$ gives $|u^\top Rv|\le B\sqrt{v^\top H_+ v}\le B\sqrt{\mu}$. Taking the supremum over $u$ yields $\|Rv\|_2\le B\sqrt\mu$.

Part~(i) gives $D^*v=e^{-z}D(0)v+t\varphi_1(z)Rv$ for $z=t\mu$. Since both filter factors $e^{-z}$ and $\varphi_1(z)$ lie in $[0,1]$,
\begin{equation}
  \|D^*v\|_2\le\big(e^{-z}A+t\varphi_1(z)B\big)\sqrt\mu .
  \label{eq:base_anchor}
\end{equation}
Thus $C_\ell=A+tB$ works for every mode of this layer. In particular, $D(0)v=Rv=D^*v=0$ on $\ker H$, giving exact Base outputs there for every $\lambda_{\mathrm{gen}}\ge0$. With $w_*=\min_{1\le e\le K} w_e>0$, we have $A^2\le\sum_e\|\Delta_e\|_F^2/[w_*(1-\alpha_{\max})]$. Also $B^2\le\sum_e w_e\|\Delta_e\|_2^2$ since $\|G_e\|_2\le\tr(G_e)=1$.

The square-root rate and its dependence on the mixing cap are necessary even for one expert at $\lambda_{\mathrm{gen}}=0$. Take $w=1$, $\hat\Sigma=\operatorname{diag}(1,0)$ and $\Delta=\operatorname{diag}(\sqrt{1-s^2},s)$ for $0<s\le1$. Here $R=\Delta H$ and $D^*=D(0)=\Delta$. The second coordinate has $\mu=(1-\alpha)s^2$ and perturbation $s=\sqrt{\mu/(1-\alpha)}$ for $\alpha<1$. At $\alpha=1$ this same coordinate lies in $\ker H$ with its perturbation intact. This activation blindspot permits Base leakage and is consistent with the losses in \S\ref{sec:pathologies}.
\end{proof}

\paragraph{Remarks on finite-time bounds.}
For fixed metrics and weights, shortening time tightens the coarse uniform envelope $(A+tB)\sqrt{\mu}$. Neither the sharper bound in Eq.~\eqref{eq:base_anchor} nor the displacement itself need vary monotonically with time. The guarantee concerns the update before rounding. Its implications for unseen inputs depend on their energy in weak modes.

\section{Four-Expert Results and Controls}
\subsection{Results by Benchmark}

\label{app:common7}

\paragraph{Benchmark coverage.}
Table~\ref{tab:app_common7} reports the general tasks in \S\ref{sec:setup}, including BabyVision \citep{chen2026babyvision}. Table~\ref{tab:app_exp14} groups specialist tasks by domain. Grounding covers RefCOCO and RefCOCO+ \citep{yu2016refcoco}, RefCOCOg \citep{mao2016refcocog} and GRefCOCO \citep{liu2023grefcoco}. Chart reasoning uses ChartX \citep{xia2024chartx} and ChartQA \citep{masry2022chartqa}. VQA covers GQA-val \citep{hudson2019gqa}, OKVQA \citep{marino2019okvqa} and VizWiz \citep{gurari2018vizwiz}.

Our OCR score aggregates five reading and extraction tasks and is distinct from the OCRBench score \citep{liu2024ocrbench}. They comprise OCR-VQA \citep{mishra2019ocrvqa}, TextVQA \citep{singh2019textvqa}, SynthDog \citep{kim2022donut}, DeepForm \citep{stray2020deepform} and Kleister Charity (KLC) \citep{stanislawek2021kleister}.

\begin{table*}[t]
\centering
\footnotesize
\renewcommand{\arraystretch}{0.92}
\setlength{\tabcolsep}{3.8pt}
\resizebox{\textwidth}{!}{%
\begin{tabular}{@{}lccccccccc@{}}
\toprule
\textbf{Method (matched protocol)} & \textbf{Com7} & \textbf{MMStar} & \textbf{CVB-3D} & \textbf{BabyV} & \textbf{MathV} & \textbf{Safety} & \textbf{HRB8K} & \textbf{VStar} & \textbf{GQA} \\
\midrule
\textrm{Qwen3.5-9B} (Base) & 100.00 & 76.80 & 91.75 & 17.27 & 67.04 & 82.91 & 80.75 & 85.34 & --- \\
\midrule
\textrm{TIES-Merging} \citep{yadav2023ties} & 90.62 & 69.80 & \textbf{92.08} & 18.04 & 34.84 & 83.14 & 71.37 & 85.34 & 76.09 \\
\textrm{TSV-M} \citep{gargiulo2025tsv} & 96.62 & 73.53 & 91.33 & 15.21 & 60.16 & 82.91 & 76.75 & 84.82 & 75.78 \\
\textrm{SWUDI-fixed} (rank 0.65) & 96.89 & 74.20 & 89.42 & 18.04 & 62.43 & 82.91 & 76.88 & 82.20 & 75.45 \\
\textrm{BF16-Adam Hybrid ($\alpha{=}0.5$)} & 97.57 & 74.13 & \underline{91.42} & 15.98 & 63.42 & 83.37 & 76.88 & 84.29 & 76.21 \\
\textrm{Graph-WUDI} & 97.91 & \textbf{75.33} & 88.75 & 17.01 & 63.45 & 82.68 & 78.63 & 85.34 & 75.57 \\
\textrm{FFN-WUDI} & 98.52 & 75.20 & 90.33 & 16.24 & 63.32 & \textbf{84.06} & \underline{79.75} & 85.34 & 75.89 \\
\textrm{Protected-50} (CSP, \citealp{sun2026csp}) & 98.12 & 74.20 & 89.00 & 17.27 & 65.10 & 83.37 & 79.50 & 83.77 & 76.01 \\
\textrm{Screened-50} (screened projection) & 98.08 & 74.07 & 89.83 & 15.72 & 64.14 & 82.91 & \textbf{80.00} & 85.34 & 76.09 \\
\textrm{Joint-3Constraint} (native joint) & 97.38 & 73.93 & 90.58 & \underline{18.30} & 62.20 & 82.91 & 77.88 & 82.72 & 76.05 \\
\textrm{WUDI} (primary anchor, \citealp{cheng2025wudi}) & \underline{98.64} & \underline{75.27} & 90.25 & \underline{18.30} & 63.39 & \textbf{84.06} & 78.25 & 85.34 & 76.03 \\
\midrule
1. \textrm{Zero-Data Flow ($\alpha{=}0$)} & 97.44 & 74.27 & 88.58 & 17.01 & 64.11 & 82.22 & 79.37 & 83.25 & 75.47 \\
2. \textrm{Explicit-Base Flow ($\lambda_B{=}0.08$)} & 97.63 & 73.93 & 91.25 & 15.72 & 64.41 & 81.99 & 76.62 & 85.86 & 76.32 \\
3. \textrm{\calibflow{} (Unlabeled)} & 98.02 & 74.67 & 89.83 & 17.27 & 64.05 & 82.68 & 77.88 & 85.34 & \textbf{76.54} \\
4. \textrm{\calibflow{} (+Stage-2 Base)} & 98.55 & 74.60 & 90.42 & 16.24 & \textbf{66.22} & 82.22 & 77.25 & \textbf{87.43} & 76.19 \\
5. \textrm{Uniform-Flow ($\alpha{=}0.5, w{=}1$)} & \underline{98.64} & 74.27 & 91.25 & \textbf{18.56} & 64.61 & 82.91 & 77.38 & 85.86 & 76.38 \\
6. \textbf{\calibflow{}} (1-Pass) & \textbf{98.97} & 74.47 & 91.17 & 17.53 & \underline{65.39} & \underline{83.60} & 79.00 & 85.34 & \underline{76.47} \\
7. \textrm{\calibflowirlmild{}} (2-Pass, $\alpha_0{=}0.50$) & 97.52 & 73.80 & 91.00 & 15.72 & 63.62 & 82.91 & 77.38 & 84.82 & 76.32 \\
8. \textbf{\calibflowirls{}} (2-Pass, $\alpha_0{=}0.42$) & 98.32 & 74.93 & 90.33 & 16.24 & 64.67 & 82.91 & 77.75 & \underline{86.39} & 76.37 \\
\bottomrule
\end{tabular}}
\caption{\textbf{General benchmarks (7,552 examples) and GQA test (12,578 examples).} Com7 is retention relative to Base. All other columns report individual benchmark scores in percent. \textbf{Bold} and \underline{underlining} rank merged models (excluding Base). GQA test contributes to neither aggregate.}
\label{tab:app_common7}
\end{table*}

\begin{table*}[t]
\centering
\scriptsize
\renewcommand{\arraystretch}{0.96}
\setlength{\tabcolsep}{2.7pt}
\resizebox{\textwidth}{!}{%
\begin{tabular}{@{}lcccccccccccccc@{}}
\toprule
\multirow{2}{*}{\textbf{Model / Method}} & \multicolumn{4}{c}{\textbf{Grounding (4 tasks)}} & \multicolumn{2}{c}{\textbf{Chart (2)}} & \multicolumn{3}{c}{\textbf{VQA (3)}} & \multicolumn{5}{c}{\textbf{OCR (5 tasks)}} \\
\cmidrule(lr){2-5} \cmidrule(lr){6-7} \cmidrule(lr){8-10} \cmidrule(lr){11-15}
 & \textbf{RefC} & \textbf{RefC+} & \textbf{RefCg} & \textbf{GRef} & \textbf{ChtX} & \textbf{ChtQA} & \textbf{GQAv} & \textbf{OKVQ} & \textbf{VizW} & \textbf{OCRV} & \textbf{TxtV} & \textbf{SynD} & \textbf{DeepF} & \textbf{KLC} \\
\midrule
\textrm{Qwen3.5-9B} (Base) & 91.02 & 85.78 & 87.83 & 49.72 & 64.32 & 85.04 & 78.79 & 69.88 & 69.90 & 80.52 & 82.52 & 52.60 & 70.80 & 89.27 \\
\emph{Single-Domain Specialists} & 94.31 & 92.05 & 90.37 & 87.58 & 68.75 & 88.92 & 83.12 & 71.19$^\ddagger$ & 85.15 & 86.17 & 83.96 & 96.20 & 95.17 & 96.50 \\
\midrule
\textrm{TIES-Merging} \citep{yadav2023ties} & 59.77 & 54.28 & 57.86 & 36.78 & \textbf{69.44} & 82.24 & 82.77 & 70.93 & 78.33 & 85.90 & \textbf{84.70} & \textbf{96.60} & 94.02 & 95.87 \\
\textrm{TSV-M} \citep{gargiulo2025tsv} & 83.56 & 80.42 & 74.74 & 75.91 & 68.06 & 82.44 & 82.94 & 70.75 & 80.49 & \underline{86.00} & \underline{84.60} & 96.20 & 93.79 & 95.47 \\
\midrule
1. \textrm{Zero-Data Flow ($\alpha{=}0$)} & 94.47 & 92.28 & 89.65 & \textbf{86.10} & \underline{69.18} & \textbf{84.80} & 82.24 & 69.44 & 79.70 & 85.92 & 84.26 & 96.20 & 92.41 & 93.55 \\
2. \textrm{Explicit-Base ($\lambda_B{=}0.08$)} & 94.61 & \underline{92.72} & 89.74 & 84.61 & 68.49 & 83.92 & 83.35 & 71.22 & 82.17 & 85.99 & 84.28 & 96.00 & \underline{94.25} & 96.17 \\
3. \textrm{\calibflow{} (Unlabeled)} & 94.61 & \textbf{92.79} & \textbf{89.97} & 84.69 & 68.49 & 84.12 & \textbf{83.43} & 71.58 & 81.74 & 85.83 & 84.40 & 96.20 & \underline{94.25} & 96.09 \\
4. \textrm{\calibflow{} (+Stage-2)} & 94.68 & 92.60 & \underline{89.89} & \underline{84.99} & 68.75 & 83.88 & 83.35 & \underline{71.66} & 82.05 & 85.76 & 84.20 & 96.20 & 93.79 & 96.13 \\
5. \textrm{Uniform-Flow ($\alpha{=}0.5$)} & 94.68 & \underline{92.72} & 89.64 & 84.44 & 68.75 & 84.36 & 83.39 & 71.28 & \underline{82.38} & \textbf{86.06} & 84.26 & 96.20 & \underline{94.25} & 96.09 \\
6. \textbf{\calibflow{}} (1-Pass) & 94.73 & 92.65 & 89.74 & 84.75 & 68.06 & 84.64 & \underline{83.41} & 71.54 & \textbf{82.50} & 85.90 & 84.32 & 96.00 & \textbf{94.48} & \textbf{96.31} \\
7. \textrm{\calibflowirlmild{}} ($\alpha_0{=}0.50$) & \underline{94.75} & \underline{92.72} & 89.71 & 84.81 & 68.49 & 84.40 & 83.40 & 71.58 & 82.21 & 85.98 & 84.34 & \underline{96.40} & \underline{94.25} & \underline{96.24} \\
8. \textbf{\calibflowirls{}} ($\alpha_0{=}0.42$) & \textbf{94.80} & 92.61 & 89.73 & 84.76 & 69.10 & \underline{84.72} & 83.35 & \textbf{71.74} & 81.96 & 85.88 & 84.22 & 96.20 & 93.79 & \underline{96.24} \\
\bottomrule
\end{tabular}}
\caption{\textbf{Specialist tasks (297,625 examples).} \textbf{Bold} and \underline{underlining} rank merged models. $^\ddagger$The matched OKVQA specialist scores $71.19\%$ (previous protocol $71.79\%$). Strict wins over specialists at displayed precision total 5/14 for \calibflow{} and 6/14 for \calibflowirls{}. The SynthDog tie adds no win. RefC denotes RefCOCO grounding. DeepF and KLC denote DeepForm and Kleister Charity document extraction.}
\label{tab:app_exp14}
\end{table*}

We compare 18 merged models alongside Base (Table~\ref{tab:app_common7}). Relative to weight-only flow ($\alpha{=}0$), \calibflow{} improves on 6/7 general benchmarks, including MATH-Vision ($+1.28\%$), CV-Bench-3D ($+2.59\%$), V*Bench ($+2.09\%$) and SafetyVision ($+1.38\%$). GQA test accuracy rises by $+1.00\%$. On MATH-Vision, the margins over TSV-M \citep{gargiulo2025tsv} and TIES-Merging \citep{yadav2023ties} are $+5.23\%$ and $+30.55\%$, respectively.
One pass surpasses the corresponding specialist on 5/14 tasks (Table~\ref{tab:app_exp14}), namely RefCOCO ($94.73\%$ vs.\ $94.31\%$), RefCOCO+ ($92.65\%$ vs.\ $92.05\%$), GQA-val ($83.41\%$ vs.\ $83.12\%$), TextVQA ($84.32\%$ vs.\ $83.96\%$) and OKVQA ($71.54\%$ vs.\ $71.19\%$). IRLS surpasses specialists on 6/14 tasks, reaching $71.74\%$ on OKVQA and adding ChartX ($69.10\%$ vs.\ $68.75\%$).

\subsection{Baseline Comparisons and Evaluation Protocols}
\label{app:historical}

\begin{table*}[t]
\centering
\scriptsize
\renewcommand{\arraystretch}{1.01}
\setlength{\tabcolsep}{4.2pt}
\resizebox{\textwidth}{!}{%
\begin{tabular}{@{}lccccccccc@{}}
\toprule
\multirow{2}{*}{\textbf{Method}} & \multicolumn{2}{c}{\textbf{General ret.}} & \multicolumn{2}{c}{\textbf{Specialist abs.}} & \multicolumn{4}{c}{\textbf{Absorption by domain (\%)}} & \textbf{GQA} \\
\cmidrule(lr){2-3} \cmidrule(lr){4-5} \cmidrule(lr){6-9} \cmidrule(lr){10-10}
 & \textbf{\%} & \textbf{Gap\,$\uparrow$} & \textbf{\%} & \textbf{Gap\,$\uparrow$} & \textbf{Gnd} & \textbf{Chart} & \textbf{VQA} & \textbf{OCR} & \textbf{test} \\
\midrule
\rowcolor{groupbg}\multicolumn{10}{@{}l}{\emph{Classical baselines (Historical-protocol reference, 13 runs)}} \\
\textrm{Mean} (Model Soups, \citealp{wortsman2022model}) & 93.12 & --- & 94.55 & --- & 92.10 & 95.99 & 92.90 & 97.20 & --- \\
\textrm{Task Arithmetic (TA)} \citep{ilharco2023editing} & 84.19 & --- & 83.98 & --- & 52.53 & 90.81 & 94.57 & 98.02 & --- \\
\textrm{TA + CSP} \citep{sun2026csp} & 85.07 & --- & 84.56 & --- & 53.71 & 90.29 & 96.29 & 97.96 & --- \\
\textrm{Mean + CSP} \citep{sun2026csp} & 92.80 & --- & 94.46 & --- & 91.99 & 96.09 & 92.88 & 96.91 & --- \\
\textrm{TA + SVC} \citep{li2026svc} & 93.33 & --- & 97.45 & --- & 96.11 & 95.12 & 99.21 & 99.38 & --- \\
\textrm{Mean + SVC} \citep{li2026svc} & 93.49 & --- & 97.50 & --- & 96.08 & 95.71 & 98.72 & 99.49 & --- \\
\textrm{ESM} \citep{li2026esm} & 82.84 & --- & 76.17 & --- & 41.07 & 82.48 & 92.00 & 89.13 & --- \\
\textrm{PoE-EBM} \citep{bui2026poeebm} & 98.24 & --- & 92.44 & --- & 99.31 & 96.16 & 90.36 & 83.92 & --- \\
\textrm{RegMean} \citep{jin2023dataless} & 93.02 & --- & 97.01 & --- & 96.23 & 96.08 & 97.70 & 98.02 & --- \\
\textrm{RegMean++} \citep{nguyen2026regmeanpp} & 87.77 & --- & 91.45 & --- & 95.63 & 92.52 & 93.31 & 84.35 & --- \\
\textrm{OptMerge} \citep{wei2026optmerge} & 92.76 & --- & 94.49 & --- & 92.00 & 95.75 & 92.98 & 97.22 & --- \\
\textrm{Expert-Merging++} \citep{zhang2025expertmerging} & 89.94 & --- & 88.16 & --- & 62.47 & 94.32 & 97.44 & 98.41 & --- \\
\textrm{WUDI} (historical, \citealp{cheng2025wudi}) & 97.06 & --- & 98.39 & --- & 99.49 & 99.19 & 98.40 & 96.49 & --- \\
\midrule
\rowcolor{groupbg}\multicolumn{10}{@{}l}{\emph{External and structural baselines (matched protocol, 16 runs)}} \\
\textrm{TIES-Merging} \citep{yadav2023ties} & 90.62 & $-591.8\%$ & 87.55 & $-614.8\%$ & 57.28 & 96.20 & 96.90 & \underline{99.80} & 76.09 \\
\textrm{TSV-M} \citep{gargiulo2025tsv} & 96.62 & $-149.2\%$ & 94.80 & $-198.7\%$ & 86.36 & 95.45 & 97.80 & 99.58 & 75.78 \\
\textrm{ProDistill} \citep{xu2025prodistill} & 73.51 & $-1854.0\%$ & 81.95 & $-936.1\%$ & 93.81 & 77.87 & 91.01 & 65.09 & --- \\
\textrm{TAC-Merge} \citep{zhou2026crosslayer} (4 experts) & --- & --- & 91.37 & $-395.3\%$ & 78.10 & 95.57 & 92.88 & 98.93 & 76.31 \\
\textrm{PoE+Rubric} (Base fallback$^\S$) & 99.10$^\S$ & --- & 93.00 & $-301.8\%$ & 98.93 & 95.42 & 89.55 & 88.08 & --- \\
\textrm{JNSP} \citep{xia2026jnsp} & 94.99 & $-269.6\%$ & 97.48 & $-44.6\%$ & 98.33 & 94.76 & 98.24 & 98.60 & --- \\
\textrm{SWUDI-fixed} (fixed rank 0.65, \citealp{wei2026swudi}) & 96.89 & $-129.1\%$ & 98.35 & $+5.0\%$ & 98.90 & 96.26 & 98.84 & 99.37 & 75.45 \\
\textrm{SWUDI-A} (adaptive-rank spectral, \citealp{wei2026swudi}) & 98.18 & $-34.3\%$ & 98.22 & $-2.2\%$ & 99.34 & \textbf{97.93} & 96.79 & 98.80 & --- \\
\textrm{Graph-WUDI} & 97.91 & $-54.0\%$ & 98.42 & $+9.2\%$ & 99.50 & \underline{97.66} & 97.30 & 99.21 & 75.57 \\
\textrm{FFN-WUDI} & 98.52 & $-9.1\%$ & 98.17 & $-4.7\%$ & 99.20 & 96.50 & 97.88 & 99.13 & 75.89 \\
\textrm{Protected-50} (CSP, \citealp{sun2026csp}) & 98.12 & $-38.7\%$ & 98.59 & $+19.1\%$ & 98.97 & 97.32 & 98.74 & 99.34 & 76.01 \\
\textrm{Screened-50} (screened projection) & 98.08 & $-41.6\%$ & 98.61 & $+20.2\%$ & 98.94 & 97.25 & 98.80 & 99.45 & 76.09 \\
\textrm{Joint-3Constraint} (native joint) & 97.38 & $-93.3\%$ & 98.24 & $-1.0\%$ & 97.94 & 96.40 & 99.04 & 99.57 & 76.05 \\
\textrm{BF16-Adam Act-Only ($\alpha{=}1$)} & 93.05 & $-412.7\%$ & 95.85 & $-138.2\%$ & 89.92 & 94.35 & \textbf{99.34} & 99.79 & --- \\
\textrm{BF16-Adam Hybrid ($\alpha{=}0.5$)} & 97.57 & $-79.3\%$ & 98.69 & $+24.8\%$ & 99.03 & 96.73 & \underline{99.22} & 99.77 & 76.21 \\
\textrm{WUDI} (reference, \citealp{cheng2025wudi}) & 98.64 & 0.0\% & 98.26 & 0.0\% & 99.25 & 97.20 & 97.55 & 99.03 & 76.03 \\
\midrule
\rowcolor{groupbg}\multicolumn{10}{@{}l}{\emph{Spectral flow (matched protocol)}} \\
1. \textrm{Zero-Data Flow ($\alpha{=}0$)} & 97.44 & $-89.0\%$ & 98.14 & $-6.8\%$ & 99.50 & \underline{97.66} & 96.63 & 98.77 & 75.47 \\
2. \textrm{Explicit-Base Flow ($\lambda_B{=}0.08$)} & 97.63 & $-74.6\%$ & 98.63 & $+21.4\%$ & 99.28 & 96.66 & 98.87 & 99.71 & 76.32 \\
3. \textrm{\calibflow{} (Unlabeled)} & 98.02 & $-46.3\%$ & 98.69 & $+25.0\%$ & 99.38 & 96.79 & 98.87 & 99.73 & \cellcolor{bestteal}\textbf{76.54} \\
4. \textrm{\calibflow{} (+Stage-2 Base)} & 98.55 & $-7.2\%$ & 98.70 & $+25.3\%$ & 99.41 & 96.80 & 99.00 & 99.58 & 76.19 \\
5. \textrm{Uniform-Flow ($\alpha{=}0.5, w{=}1$)} & 98.64 & $-0.5\%$ & 98.77 & $+29.4\%$ & 99.22 & 97.11 & 99.00 & 99.75 & 76.38 \\
6. \textbf{\calibflow{}} (1-Pass) & 98.97 & $+24.1\%$ & 98.78 & $+30.0\%$ & 99.33 & 96.85 & 99.16 & 99.78 & \underline{76.47} \\
7. \textrm{\calibflowirlmild{}} (2-Pass, $\alpha_0{=}0.50$) & 97.52 & $-82.6\%$ & \underline{98.80} & \underline{$+31.3\%$} & 99.36 & 96.97 & 99.05 & \textbf{99.83} & 76.32 \\
8. \textbf{\calibflowirls{}} (2-Pass, $\alpha_0{=}0.42$) & 98.32 & $-24.1\%$ & \cellcolor{bestblue}\textbf{98.88} & \cellcolor{bestblue}\textbf{+35.8\%} & 99.34 & 97.56 & 99.00 & 99.64 & 76.37 \\
9. \textrm{\calibflow{}} (Base, random, $\lambda{=}0$) & 98.11 & $-39.7\%$ & 98.68 & $+24.3\%$ & 99.31 & 97.22 & 98.42 & 99.78 & 76.19 \\
10. \textrm{\calibflow{}} (Base, random, $\lambda{=}2$) & \textbf{99.16} & \textbf{$+37.9\%$} & 98.06 & $-11.1\%$ & \underline{99.60} & 97.06 & 96.50 & 99.09 & 75.50 \\
11. \textrm{\calibflow{}} (Base, curated, $\lambda{=}2$) & \underline{99.07} & \underline{$+31.2\%$} & 97.98 & $-16.1\%$ & \textbf{99.61} & 96.50 & 96.60 & 99.21 & 75.46 \\
12. \textrm{\calibflow{}} (Base, curated, $\lambda{=}0$) & 97.98 & $-49.2\%$ & 98.62 & $+20.6\%$ & 98.94 & 97.19 & 98.68 & 99.65 & 76.26 \\
\bottomrule
\end{tabular}}
\caption{\textbf{Full comparison across 22 benchmarks (41 runs).} The first block records 13 historical baselines. We rank the 16 matched baselines and twelve flow configurations together, excluding the Base fallback ($^\S$). \textbf{Bold} and \underline{underlining} mark the two highest distinct scores in each column. Gap\,$\uparrow$ denotes Remaining-Gap Closure relative to matched WUDI, computed before score rounding. Dashes indicate unavailable or inapplicable comparisons.}
\label{tab:app_official22_full}
\end{table*}

\begin{figure}[H]
    \centering
    \includegraphics[width=0.88\columnwidth]{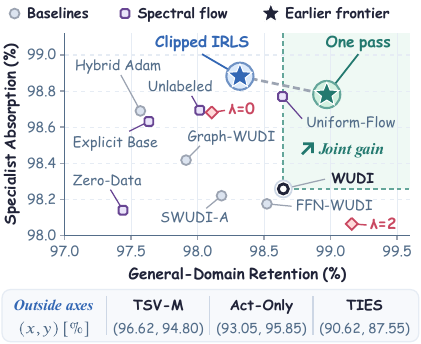}
\caption{\textbf{Four-expert frontier.} Diamonds mark frozen Base, stars the earlier frontier excluding Base fallback, and green joint gains over matched WUDI.}
    \label{fig:pareto}
\end{figure}

We expand Table~\ref{tab:official22} to 29 baseline runs and twelve flow configurations (Table~\ref{tab:app_official22_full}, Figure~\ref{fig:pareto}) and group methods by the information they use (Table~\ref{tab:app_taxonomy}). The BF16 optimization controls use Adam \citep{kingma2015adam}. Historical runs provide context for the methods reevaluated under the matched protocol. The last four rows use two smooth passes and 256 prompts per specialist, with $\lambda=\lambda_{\mathrm{gen}}$. In the earlier tables of this appendix, unqualified \calibflow{} denotes the one-pass ablation and IRLS denotes hard clipping.

\paragraph{Specialist gains and iterative controls.}
Normalized Gain Retention (NGR) asks how much of a specialist's improvement over Base survives merging. We report NGR by domain for the historical protocol and list four additional iterative controls under the matched protocol (Table~\ref{tab:app_historical}).

\paragraph{Intermediate reweighting configuration.}
\calibflowirlmild{} retains the one-pass mixing center $\alpha_0{=}0.50$, gain $\kappa_\alpha{=}0.65$ and limits $[0.32,0.66]$. It uses a pilot solve followed by residual reweighting with $\gamma{=}0.60$ and weight limits $[0.88,1.22]$. Its absorption score lies between those of the one-pass and clipped IRLS controls.

\begin{table*}[!tp]
\centering
\scriptsize
\renewcommand{\arraystretch}{1.08}
\setlength{\tabcolsep}{3pt}
\resizebox{\textwidth}{!}{%
\begin{tabular}{@{}>{\raggedright}p{3.1cm}>{\raggedright}p{4.45cm}>{\raggedright}p{2.3cm}>{\raggedright\arraybackslash}p{5.5cm}@{}}
\toprule
\textbf{Family} & \textbf{Representative methods} & \textbf{Data required} & \textbf{Evidence under $185\times$ heterogeneity} \\
\midrule
1. Coordinate-Space Heuristics & \textrm{Mean} \citep{wortsman2022model}\newline \textrm{Task Arithmetic} \citep{ilharco2023editing}\newline \textrm{TIES-Merging} \citep{yadav2023ties}\newline \textrm{DARE-TIES} \citep{yu2024dare}\newline PoE-EBM \citep{bui2026poeebm} & Data-free & TIES-Merging scores $22.0\%$ on holdout Grounding and retains $57.28\%$ on the Grounding benchmarks. Its MATH-Vision accuracy is $34.84\%$. \\\addlinespace
2. Matrix Spectral Subspace & \textrm{TSV-M} \citep{gargiulo2025tsv}\newline \textrm{Iso-CTS} \citep{marczak2025iso}\newline SVC \citep{li2026svc}\newline CSP \citep{sun2026csp}\newline ESM \citep{li2026esm} & No data except ESM (32/domain) & Whitening separates weight directions. TSV-M retains $86.36\%$ on Grounding, where the smallest updates are at risk. \\\addlinespace
3. Activation-Guided Regression & \textrm{RegMean} \citep{jin2023dataless}\newline \textrm{RegMean++} \citep{nguyen2026regmeanpp}\newline \textrm{AMARIS} \citep{kang2026amaris} & In-domain activations & Empirical Grams guide regression or subspace transfer. Directions absent from the sample remain unconstrained. \\\addlinespace
4. Parameter-Proxy Interference & \textrm{WUDI} \citep{cheng2025wudi}\newline \textrm{SWUDI} \citep{wei2026swudi}, \textrm{Graph-WUDI}, \textrm{FFN-WUDI} & Data-free & The normalized weight Gram anchors output matching. WUDI retains $99.25\%$ on Grounding and $97.55\%$ on VQA. \\\addlinespace
5. \textbf{Self-Calibrated Spectral Flow} & \textbf{\calibflow{}}, \textbf{\calibflowirls{}} & Specialist prompts ($N{\ge}16$, $\lambda_{\mathrm{gen}}{=}0$) & The objective balances errors in a blended metric. Finite-time flow bounds drift on weak modes. \\
\bottomrule
\end{tabular}}
\caption{\textbf{Five approaches to multimodal merging.} Representative methods illustrate the design space. Examples draw on the 22 benchmarks and the separate 1,313-example diagnostic set.}
\label{tab:app_taxonomy}
\end{table*}

\begin{table*}[!tp]
\centering
\footnotesize
\renewcommand{\arraystretch}{1.01}
\setlength{\tabcolsep}{4.0pt}
\resizebox{\textwidth}{!}{%
\begin{tabular}{@{}llcccccc@{}}
\toprule
\textbf{Section / Metric} & \textbf{Method} & \textbf{Avg / Com7} & \textbf{Exp (\%)} & \textbf{Gnd} & \textbf{Chart} & \textbf{VQA} & \textbf{OCR} \\
\midrule
\rowcolor{groupbg}\multicolumn{8}{@{}l}{\emph{Classical baselines under the historical protocol (13 methods, normalized gain retention in \%)}} \\
\multirow{13}{*}{NGR (\%)} & \textrm{WUDI} (historical reference, \citealp{cheng2025wudi}) & \textbf{85.75} & --- & \textbf{96.30} & \textbf{84.60} & 81.62 & 80.47 \\
 & \textrm{Mean + SVC} \citep{li2026svc} & \underline{68.13} & --- & 71.44 & 18.65 & \underline{85.27} & \textbf{97.16} \\
 & \textrm{TA + SVC} \citep{li2026svc} & 66.61 & --- & 71.62 & 7.34 & \textbf{90.96} & \underline{96.54} \\
 & \textrm{RegMean} \citep{jin2023dataless} & 65.19 & --- & 72.52 & 25.63 & 73.64 & 88.96 \\
 & \textrm{Mean} \citep{wortsman2022model} & 42.32 & --- & 42.39 & 23.83 & 18.66 & 84.39 \\
 & \textrm{Mean + CSP} \citep{sun2026csp} & 42.12 & --- & 41.57 & 25.75 & 18.36 & 82.78 \\
 & \textrm{OptMerge} \citep{wei2026optmerge} & 41.26 & --- & 41.65 & 19.37 & 19.51 & 84.52 \\
 & \textrm{PoE-EBM} \citep{bui2026poeebm} & 30.55 & --- & \underline{95.00} & \underline{27.20} & $-10.49$ & 10.48 \\
 & \textrm{RegMean++} \citep{nguyen2026regmeanpp} & 15.63 & --- & 68.15 & $-41.88$ & 23.35 & 12.90 \\
 & \textrm{Expert-Merging++} \citep{zhang2025expertmerging} & $-4.87$ & --- & $-173.64$ & $-7.70$ & 70.69 & 91.18 \\
 & \textrm{TA + CSP} \citep{sun2026csp} & $-43.93$ & --- & $-237.57$ & $-84.24$ & 57.43 & 88.64 \\
 & \textrm{Task Arithmetic (TA)} \citep{ilharco2023editing} & $-48.45$ & --- & $-246.14$ & $-74.37$ & 37.77 & 88.95 \\
 & \textrm{ESM} \citep{li2026esm} & $-128.60$ & --- & $-329.72$ & $-232.49$ & 8.34 & 39.49 \\
\midrule
\rowcolor{groupbg}\multicolumn{8}{@{}l}{\emph{Iterative controls and intermediate reference (retention, absorption and domain scores in \%)}} \\
Intermediate & \textrm{WUDI-R1} (identical weights to \textrm{WUDI}) & 97.98 & 98.44 & 99.28 & 97.48 & 97.76 & 99.23 \\
Same Protocol & \textrm{Direct-25} (unprotected $\gamma{=}1$ activation) & \textbf{97.62} & \textbf{98.62} & \textbf{99.00} & \textbf{97.18} & 98.94 & 99.34 \\
Same Protocol & \textrm{From-Base Absorb} (BF16 Adam, GQA 76.15) & \underline{96.90} & \underline{98.27} & 97.78 & \underline{96.71} & \underline{98.99} & \underline{99.59} \\
Same Protocol & \textrm{From-Base Protect} (BF16 Adam, GQA 75.87) & 96.26 & 97.83 & \underline{98.06} & 96.55 & 97.22 & 99.48 \\
Same Protocol & \textrm{From-Base Joint} (BF16 Adam, GQA 75.83) & 95.68 & 98.17 & 97.47 & 96.40 & \textbf{99.17} & \textbf{99.65} \\
\bottomrule
\end{tabular}}
\caption{\textbf{Specialist gains and iterative controls.} The top block reports NGR for the 13 early baselines. Negative NGR means the merged model scores below Base. The lower block compares 4 matched iterative controls (Appendix~\ref{app:negatives}). The intermediate \textrm{WUDI-R1} anchor is shown for context and excluded from ranks.}
\label{tab:app_historical}
\end{table*}

\renewcommand{\dblfloatpagefraction}{0.83}
\begin{table*}[t]
\centering
\small
\renewcommand{\arraystretch}{1.05}
\setlength{\tabcolsep}{2.7pt}
\resizebox{\textwidth}{!}{%
\begin{tabular}{lccccccccccc}
\toprule
\multirow{2}{*}{\textbf{Method}} & \multicolumn{5}{c}{\textbf{Specialist (\%)}} & \multicolumn{4}{c}{\textbf{General OOD (\%)}} & \multicolumn{2}{c}{\textbf{McNemar $p$ vs.\ WUDI}} \\
\cmidrule(lr){2-6} \cmidrule(lr){7-10} \cmidrule(lr){11-12}
 & \textbf{Macro} & \textbf{Gnd} & \textbf{Chart} & \textbf{VQA} & \textbf{OCR} & \textbf{Macro} & \textbf{MV} & \textbf{MRW} & \textbf{Col} & \textbf{$p_{\text{spec}}$} & \textbf{$p_{\text{gen}}$} \\
\midrule
\rowcolor{groupbg}\multicolumn{12}{l}{\emph{Baselines and uniform spectral flow}} \\
\textrm{DARE-TIES} \citep{yu2024dare} & 42.55 & 28.00 & 50.00 & 54.04 & 38.16 & 67.36 & 72.92 & \underline{51.04} & \textbf{78.12} & \textbf{\boldmath$3.2{\times}10^{-18}$} & 0.1143 \\
\textrm{TIES-Merging} \citep{yadav2023ties} & 43.43 & 22.00 & 51.53 & 60.10 & 40.10 & 66.75 & 72.92 & 50.00 & \underline{77.34} & \textbf{\boldmath$2.6{\times}10^{-16}$} & 0.2145 \\
\textrm{Task Arithmetic} \citep{ilharco2023editing} & 48.30 & 44.50 & 52.04 & 56.06 & 40.58 & 66.32 & 71.35 & \underline{51.04} & 76.56 & \textbf{\boldmath$2.5{\times}10^{-9\phantom{0}}$} & 0.2892 \\
\textrm{TSV-M} \citep{gargiulo2025tsv} & 55.17 & 66.00 & 53.06 & 59.60 & 42.03 & 66.93 & 73.44 & \textbf{51.56} & 75.78 & \textbf{0.0417} & \textbf{0.0470} \\
\textrm{WUDI} \citep{cheng2025wudi} & 57.80 & 75.50 & \textbf{54.08} & 59.09 & 42.51 & 64.24 & 74.48 & 46.35 & 71.88 & --- & --- \\
\textrm{BF16-Adam Hybrid ($\alpha{=}0.5$)} & 59.93 & 76.00 & \underline{53.57} & 67.17 & \underline{43.00} & 65.36 & 73.44 & 48.44 & 74.22 & \textbf{0.0331} & 0.5114 \\
\textrm{Uniform-Flow ($\alpha{=}0.5, w{=}1$)} & 59.95 & 75.50 & \textbf{54.08} & \underline{68.18} & 42.03 & 67.27 & \underline{77.08} & 47.40 & \underline{77.34} & \textbf{0.0300} & \textbf{0.0243} \\
\midrule
\rowcolor{groupbg}\multicolumn{12}{l}{\emph{Adaptive spectral flow}} \\
\onepassrow
\textbf{\calibflow{}} (1-Pass) & 60.70 & \underline{77.50} & \textbf{54.08} & \textbf{68.69} & 42.51 & 66.58 & 76.04 & 49.48 & 74.22 & \textbf{0.0044} & 0.0730 \\
\irlspassrow
\textbf{\calibflowirlmild{}} & \underline{60.80} & 76.00 & \textbf{54.08} & \textbf{68.69} & \textbf{44.44} & \underline{67.62} & \underline{77.08} & 48.44 & \underline{77.34} & \textbf{0.0037} & \textbf{0.0166} \\
\irlspassrow
\textbf{\calibflowirls{}} (2-Pass) & \textbf{60.94} & \textbf{78.50} & \textbf{54.08} & \underline{68.18} & \underline{43.00} & \textbf{68.14} & \textbf{77.60} & \underline{51.04} & 75.78 & \textbf{0.0035} & \textbf{0.0037} \\
\bottomrule
\end{tabular}}
\caption{\textbf{Paired diagnostic accuracy.} Macro averages weight tasks equally. \textbf{Bold} and \underline{underlining} mark the two highest distinct scores. Exact two-sided McNemar tests pool items within each panel against WUDI (bold for unadjusted $p{<}0.05$). IRLS-Mild uses $\alpha_0{=}0.50$ and $\gamma{=}0.60$. Gnd, MV, MRW and Col denote Grounding, MathVista, MME-RealWorld and ColorBench.}
\label{tab:paired_sota}
\end{table*}

\begin{table*}[t]
\centering
\footnotesize
\renewcommand{\arraystretch}{0.98}
\setlength{\tabcolsep}{4.0pt}
\resizebox{\textwidth}{!}{%
\begin{tabular}{@{}llccccccccc@{}}
\toprule
\textbf{Group} & \textbf{Diagnostic controls (1,313 examples)} & \textbf{Spec.} & \textbf{Gnd} & \textbf{Chart} & \textbf{VQA} & \textbf{OCR} & \textbf{Gen.} & \textbf{MV} & \textbf{MRW} & \textbf{Col} \\
\midrule
\multirow{2}{*}{Full} & \textbf{\calibflow{}} (1-Pass, $\alpha_0{=}0.50, t_s{=}2.5$) & 60.70 & 77.50 & \underline{54.08} & 68.69 & 42.51 & 66.58 & 76.04 & \underline{49.48} & 74.22 \\
 & \textbf{\calibflowirls{}} (2-Pass, $\alpha_0{=}0.42, t_s{=}2.5$) & 60.94 & \underline{78.50} & \underline{54.08} & 68.18 & 43.00 & \underline{68.14} & \textbf{77.60} & \textbf{51.04} & 75.78 \\
\midrule
\multirow{2}{*}{Component} & \textrm{No Reweighting} ($\beta{=}0, w{=}1$) & 59.31 & 74.00 & 53.57 & 66.67 & 43.00 & 66.84 & \textbf{77.60} & 47.92 & 75.00 \\
 & \textrm{Fixed Mixing} (fixed $\alpha{=}0.50$) & 59.68 & 77.00 & 53.06 & 66.16 & 42.51 & \cellcolor{bestteal}\textbf{68.49} & \underline{77.08} & \textbf{51.04} & \underline{77.34} \\
\midrule
\multirow{2}{*}{Shuffled} & \textrm{Shuffled (IRLS)} (deranged) & 60.18 & 77.00 & 52.04 & 68.18 & 43.48 & 67.10 & 76.56 & 48.96 & 75.78 \\
 & \textrm{Shuffled (1-Pass)} (deranged) & 60.41 & 76.00 & 52.04 & 68.69 & 44.93 & 65.89 & 76.04 & 45.83 & 75.78 \\
\midrule
\multirow{2}{*}{$2{\times}2$ Grid} & \textrm{Unlabeled + Uniform} ($\alpha{=}0.5, w{=}1$) & 60.44 & 75.50 & \underline{54.08} & 68.69 & 43.48 & 66.41 & 75.00 & 46.88 & \underline{77.34} \\
 & \textrm{Unlabeled + \calibflowirls{}} ($N{=}794$) & 60.42 & 78.00 & 53.06 & 66.67 & 43.96 & 65.62 & 73.96 & 47.92 & 75.00 \\
\midrule
\multirow{2}{*}{Endpoints} & \textrm{Pure Weight Proxy} ($\alpha{=}0.00$) & 58.90 & \textbf{80.00} & \textbf{55.10} & 55.56 & 44.93 & 65.02 & 75.00 & 44.27 & 75.78 \\
 & \textrm{Pure Real Activation} ($\alpha{=}1.00$) & 60.43 & 74.50 & 53.06 & \underline{69.70} & 44.44 & 66.93 & 72.40 & \underline{49.48} & \textbf{78.91} \\
\midrule
\multirow{2}{*}{Decoupling} & \textrm{w/o Soft Decoupling} ($\lambda_B{=}0.08$, direct) & 59.80 & 75.50 & \underline{54.08} & 65.66 & 43.96 & 66.06 & 75.00 & 45.83 & \underline{77.34} \\
 & \textrm{Strong Stage-2 Shrinkage} ($t_0{=}250$) & 60.04 & 75.50 & 53.06 & 67.17 & 44.44 & 66.49 & 76.56 & 46.35 & 76.56 \\
\midrule
\multirow{4}{*}{Flow / Width} & \textrm{Short Horizon} ($t_s{=}1.0$, norm $1.528$) & \underline{61.28} & 77.50 & 52.04 & 69.19 & \textbf{46.38} & 65.45 & 75.00 & 46.35 & 75.00 \\
 & \textrm{Long Horizon} ($t_s{=}6.0$) & 59.91 & 77.00 & 53.57 & 64.14 & 44.93 & 66.49 & 75.52 & 48.96 & 75.00 \\
 & \textrm{Thresholded pseudoinverse} (init retained below cutoff) & 58.80 & 75.50 & 52.55 & 64.14 & 43.00 & 66.23 & 73.44 & 47.92 & \underline{77.34} \\
 & \textrm{No Width Scaling} (fixed $t_{\mathrm{eff}}{=}300$) & \textbf{61.54} & 78.00 & 52.04 & \textbf{70.71} & \underline{45.41} & 65.36 & 69.27 & \underline{49.48} & \underline{77.34} \\
\bottomrule
\end{tabular}}
\caption{\textbf{Component and solver comparisons on the 1,313-example diagnostic set.} Ranks include all rows. Short Horizon and No Width Scaling lead on specialist tasks but trail both full solvers on general tasks. Versus one pass, removing conflict weights costs $3.5\%$ on Grounding. The thresholded limit ($t_s{=}\infty$, norm $1.436$, Appendix~\ref{app:numerics}) changes specialist accuracy by $-1.90\%$ ($p{=}0.0107$, joint Holm $p{=}0.1494$). Fixed-time uniform flow changes MathVista by $-6.77\%$ ($76.0\%{\to}69.3\%$).}
\label{tab:ablations}
\end{table*}

\subsection{Interpreting the Full Comparison}
At $98.78\%$ absorption, the one-pass ablation ranks second in the four-expert block of Table~\ref{tab:qwen9b_ablation}. Including \calibflowirlmild{} at $98.80\%$ moves that distinction to the mild variant in Table~\ref{tab:app_official22_full}.
The mild variant also leads OCR at $99.83\%$, yet \calibflowirls{} exceeds it on both aggregate axes. A domain leader need not be a frontier point.

\paragraph{Which WUDI run anchors the comparison?}
With the weights of WUDI \citep{cheng2025wudi} held fixed, switching from the intermediate to the matched protocol changes retention by $+0.66\%$ and absorption by $-0.18\%$. The retention shift exceeds the one-pass gain. We therefore use WUDI-A for gap closure. The last row also merges the embedding and output layers.

\smallskip
\begingroup\small
\setlength{\tabcolsep}{3pt}
\noindent\begin{tabular*}{\columnwidth}{@{\extracolsep{\fill}}lrr@{}}
\toprule
WUDI run & Ret. (\%) & Abs. (\%) \\
\midrule
Historical protocol & 97.06 & 98.39 \\
Intermediate (WUDI-R1) & 97.98 & 98.44 \\
Matched reference (WUDI-A) & 98.64 & 98.26 \\
\midrule
Matched, wider scope & 96.43 & 98.65 \\
\bottomrule
\end{tabular*}\par\endgroup
\smallskip

\subsection{Ablations and Diagnostic Controls}
\label{app:scaling}

We cross random and curated prompts with IRLS and Uniform-Flow ($2{\times}2$, Tables~\ref{tab:paired_sota} and~\ref{tab:ablations}). We vary $N\in\{16, 32, 64, 128, 256, 794\}$ (Table~\ref{tab:app_scaling}) and test Base penalties on the 1,313 diagnostic items (Table~\ref{tab:app_base_neg}).
At $t_{\mathrm{eff}}{=}300$, uniform flow leads on specialist tasks but trails one pass and width-scaled Uniform-Flow on MathVista by $6.77\%$ and $7.81\%$, respectively. Only the latter fixes mixing and weights as time varies.
We use one nested draw per solver and domain (Figure~\ref{fig:ablations}a). Seed schedules differ. The drop in IRLS specialist accuracy from $61.17\%$ ($N{=}16$) to $59.55\%$ ($N{=}64$) motivates independent draws to assess variability.

\begin{table*}[p]
\captionsetup{font=footnotesize}
\centering
\footnotesize
\renewcommand{\arraystretch}{0.93}
\setlength{\tabcolsep}{4.2pt}
\begin{tabular}{@{}lccccccccc@{}}
\toprule
\multirow{2}{*}{\textbf{Calibration Budget ($N$/domain)}} & \multirow{2}{*}{\textbf{Total}} & \multicolumn{4}{c}{\textbf{\calibflow{} (1-Pass)}} & \multicolumn{4}{c}{\textbf{\calibflowirls{} (2-Pass)}} \\
\cmidrule(lr){3-6} \cmidrule(lr){7-10}
 & & \textbf{Spec.} & \textbf{$p_{\text{Exp}}$} & \textbf{Gen.} & \textbf{$p_{\text{Gen}}$} & \textbf{Spec.} & \textbf{$p_{\text{Exp}}$} & \textbf{Gen.} & \textbf{$p_{\text{Gen}}$} \\
\midrule
Unlabeled Random, $N{=}16$ & 64 & \underline{60.17} & \textbf{0.0183} & 63.72 & 0.5424 & \textbf{61.17} & \textbf{0.0009} & 65.45 & 0.5327 \\
Unlabeled Random, $N{=}32$ & 128 & 59.43 & 0.1360 & 65.19 & 0.5966 & 60.43 & \textbf{0.0125} & 65.36 & 0.6516 \\
Unlabeled Random, $N{=}64$ & 256 & 59.44 & 0.1421 & 65.19 & 0.6587 & 59.55 & 0.0980 & \underline{66.23} & 0.1755 \\
Unlabeled Random, $N{=}128$ & 512 & 59.44 & 0.1237 & 65.28 & 0.6358 & 60.29 & \textbf{0.0187} & 65.19 & 0.7608 \\
Unlabeled Random, $N{=}256$ & 1,024 & 58.82 & 0.3581 & 65.62 & 0.3368 & \underline{60.94} & \textbf{0.0035} & 66.15 & 0.2295 \\
Unlabeled Random, $N{=}794$ & 3,176 & 59.93 & \textbf{0.0396} & \underline{65.97} & 0.2005 & 60.42 & \textbf{0.0111} & 65.62 & 0.4177 \\
\midrule
Curated Knowledge-Gain & 3,176 & \textbf{60.70} & \textbf{0.0044} & \textbf{66.58} & 0.0730 & \underline{60.94} & \textbf{0.0035} & \textbf{68.14} & \textbf{0.0037} \\
\bottomrule
\end{tabular}
\caption{\textbf{Random and curated calibration (1,313-example diagnostic set).} At full budget, $N{=}794$ is the average across domains. Both pools use the domain counts in \S\ref{sec:setup}. We compute exact two-sided McNemar $p$-values relative to \textrm{WUDI} \citep{cheng2025wudi}, which scores $57.80\%$ on specialist tasks and $64.24\%$ on general tasks. Bold marks $p{<}0.05$.}
\label{tab:app_scaling}
\end{table*}

\begin{table*}[p]
\captionsetup{font=footnotesize}
\centering
\footnotesize
\renewcommand{\arraystretch}{0.93}
\setlength{\tabcolsep}{4.2pt}
\begin{tabular}{@{}lccccccccc@{}}
\toprule
\textbf{Base penalty (1,313 examples)} & \textbf{Spec.} & \textbf{Gnd} & \textbf{Chart} & \textbf{VQA} & \textbf{OCR} & \textbf{Gen.} & \textbf{MV} & \textbf{MRW} & \textbf{Col} \\
\midrule
\textrm{Joint Explicit Base ($\lambda_B{=}0.50$, norm $0.839$)} & 58.68 & 74.50 & 52.04 & 65.66 & 42.51 & 65.89 & 74.48 & 45.83 & \textbf{77.34} \\
\textrm{Joint Explicit Base ($\lambda_B{=}0.08$)} & \underline{60.30} & 75.50 & \textbf{54.59} & 66.67 & \underline{44.44} & \underline{67.62} & \underline{76.56} & 48.96 & \textbf{77.34} \\
\textrm{Hard-Truncated Base ($e{=}90, \lambda_B{=}0.08$)} & 59.42 & \underline{76.00} & 52.55 & 65.15 & 43.96 & 67.10 & 75.52 & 48.44 & \textbf{77.34} \\
\textrm{Prompt-Only Base ($\lambda_B{=}0.08$)} & 59.30 & 75.50 & 52.55 & 66.16 & 43.00 & 65.19 & \underline{76.56} & 43.23 & \underline{75.78} \\
\textrm{\calibflow{} + Stage-2 Base ($t_0{=}120$)} & 60.28 & \underline{76.00} & 52.55 & 67.17 & \textbf{45.41} & 66.49 & 75.52 & 48.96 & 75.00 \\
\textrm{IRLS-m3 + Stage-2 Base} ($\alpha_0{=}0.46, \gamma{=}0.75$) & \textbf{60.94} & \underline{76.00} & \textbf{54.59} & \textbf{69.19} & 43.96 & 66.93 & 75.00 & \underline{50.00} & \underline{75.78} \\
\midrule
\textbf{\calibflowirls{}} (Base-data-free, reference) & \textbf{60.94} & \textbf{78.50} & \underline{54.08} & \underline{68.18} & 43.00 & \textbf{68.14} & \textbf{77.60} & \textbf{51.04} & \underline{75.78} \\
\bottomrule
\end{tabular}
\caption{\textbf{Explicit-Base ablations (1,313-example diagnostic set).} At $\lambda_B{=}0.50$ the joint penalty gives the smallest Grounding score. The prompt-only Base Gram yields $43.2\%$ on MME-RealWorld. The displayed general score for Stage-2 IRLS-m3 is $1.21\%$ lower than for \calibflowirls{}. The runs also differ in $\alpha_0$ and $\gamma$.}
\label{tab:app_base_neg}
\smallskip
\begin{minipage}{\textwidth}
\footnotesize
\textbf{Explicit-Base Flow.} The joint control uses $G_e=G_{e,\ell}^{\mathrm{cal}}$ with $\alpha=0.5$, $w_e=1$ and $\lambda_B=0.08$,
\[
 J_{\mathrm{Base}}(D)=\sum_{e=1}^K \tr\!\big((D-\Delta_e)G_e(D-\Delta_e)^\top\big)
 +\lambda_B K\,\tr(DG_0^\perp D^\top).
\]
With the solver's default combined reference, soft-exponential decoupling filters the general Base prompt-and-response Gram $\Sigma_0$ as $G_0^\perp=P\Sigma_0 P$ with $P=\exp(-\tau\sum_e G_e/(2K))$, $\tau=300$, without renormalization. The direct control sets $P=I$. With sum initialization and $t_s=2.5$, Eq.~\eqref{eq:ode} adds $\lambda_B K G_0^\perp$ to $H$ and leaves $R$ unchanged (flow of $J_{\mathrm{Base}}/2$).
\end{minipage}
\end{table*}

\begin{table*}[p]
\captionsetup{font=footnotesize}
\centering
\footnotesize
\renewcommand{\arraystretch}{0.97}
\setlength{\tabcolsep}{5.5pt}
\resizebox{\textwidth}{!}{%
\begin{tabular}{@{}lrcrrrcrr@{}}
\toprule
\multirow{2}{*}{\textbf{Contrast}} & \multicolumn{4}{c}{\textbf{Specialist (801 items)}} & \multicolumn{4}{c}{\textbf{General OOD (512 items)}} \\
\cmidrule(lr){2-5}\cmidrule(lr){6-9}
 & $\Delta$ & $95\%$ CI & $p_{\mathrm{Holm}}$ & $g$ & $\Delta$ & $95\%$ CI & $p_{\mathrm{Holm}}$ & $g$ \\
\midrule
\rowcolor{groupbg}\multicolumn{9}{@{}l}{\emph{Frontier and reference comparisons (12 tests)}} \\
1-Pass vs WUDI & $+2.87$ & $[0.99, 4.88]$ & 0.0400 & $+0.189$ & $+2.34$ & $[-0.02, 4.87]$ & 0.5836 & $+0.158$ \\
IRLS vs WUDI & $+3.12$ & $[1.12, 5.25]$ & 0.0390 & $+0.181$ & $+3.91$ & $[1.43, 6.62]$ & 0.0390 & $+0.227$ \\
IRLS vs 1-Pass & $+0.25$ & $[-0.87, 1.41]$ & 1.0000 & $+0.056$ & $+1.56$ & $[-0.25, 3.58]$ & 0.9366 & $+0.182$ \\
1-Pass vs Uniform-Flow & $+0.75$ & $[-0.49, 2.08]$ & 1.0000 & $+0.125$ & $-0.39$ & $[-2.35, 1.52]$ & 1.0000 & $-0.045$ \\
IRLS vs Uniform-Flow & $+1.00$ & $[-0.41, 2.50]$ & 1.0000 & $+0.125$ & $+1.17$ & $[-0.91, 3.37]$ & 1.0000 & $+0.107$ \\
1-Pass vs TSV-M & $+5.49$ & $[3.03, 8.07]$ & 0.0003 & $+0.208$ & $-0.20$ & $[-2.80, 2.40]$ & 1.0000 & $-0.012$ \\
\midrule
\rowcolor{groupbg}\multicolumn{9}{@{}l}{\emph{Mechanism, budget and curation controls (16 tests)}} \\
IRLS ($N{=}16$) vs WUDI & $+3.37$ & $[1.47, 5.42]$ & 0.0144 & $+0.214$ & $+0.98$ & $[-1.53, 3.55]$ & 1.0000 & $+0.061$ \\
IRLS ($N{=}64$) vs WUDI & $+1.75$ & $[-0.18, 3.76]$ & 1.0000 & $+0.113$ & $+1.76$ & $[-0.53, 4.18]$ & 1.0000 & $+0.129$ \\
IRLS ($N{=}256$) vs WUDI & $+3.12$ & $[1.12, 5.25]$ & 0.0532 & $+0.181$ & $+1.56$ & $[-0.71, 3.95]$ & 1.0000 & $+0.118$ \\
IRLS (shuffled vs full) & $-0.75$ & $[-2.28, 0.71]$ & 1.0000 & $-0.088$ & $-1.17$ & $[-3.17, 0.68]$ & 1.0000 & $-0.136$ \\
1-Pass (shuffled vs full) & $-0.25$ & $[-1.68, 1.15]$ & 1.0000 & $-0.033$ & $-0.98$ & $[-3.07, 1.00]$ & 1.0000 & $-0.100$ \\
IRLS (curated vs random) & $+0.50$ & $[-0.93, 1.98]$ & 1.0000 & $+0.062$ & $+2.73$ & $[0.60, 5.10]$ & 0.2608 & $+0.219$ \\
1-Pass (curated vs random) & $+0.75$ & $[-0.71, 2.28]$ & 1.0000 & $+0.088$ & $+0.78$ & $[-1.25, 2.90]$ & 1.0000 & $+0.077$ \\
1-Pass (pseudoinverse vs full) & $-1.87$ & $[-3.39, -0.54]$ & 0.1494 & $-0.242$ & $-0.78$ & $[-3.03, 1.39]$ & 1.0000 & $-0.067$ \\
\bottomrule
\end{tabular}}
\caption{\textbf{Multiplicity-adjusted paired diagnostics.} Unless specified, $p$-values are unadjusted. Here Holm--Bonferroni adjustment \citep{holm1979simple} covers the listed exact two-sided McNemar tests jointly across both panels within each family (block). Each item has equal weight in its panel's accuracy difference $\Delta$ (left minus right, \%). Pointwise Tango $95\%$ score intervals \citep{tango1998equivalence} for pooled differences assume independent paired items. Intervals for the macro averages in Table~\ref{tab:paired_sota} would require task-level pairs across the full panel. IRLS versus TSV-M \citep{gargiulo2025tsv} lacks direct discordance counts. Cohen's $g$ is the fraction of discordances favoring the left method minus $0.5$. Random budgets are per domain. Curation uses the full budget.}
\label{tab:app_stat_rigor}
\end{table*}
\clearpage

\renewcommand{\dblfloatpagefraction}{0.5}
\twocolumn[{
\setlength{\columnwidth}{\textwidth}
\section{Numerical Stability and Export}
\label{app:numerics}

\begin{table}[H]
\centering
\small
\setlength{\tabcolsep}{4pt}
\begin{tabular}{@{}lrrrrrrrr@{}}
\toprule
& \multicolumn{2}{c}{Numerical kernel} & \multicolumn{3}{c}{Projected motion} & \multicolumn{3}{c}{Relative BF16 drift (\%)} \\
\cmidrule(lr){2-3}\cmidrule(lr){4-6}\cmidrule(l){7-9}
Method & Total dim. & Empty layers & FP32 & Rounding only & Total BF16 & Concat. & p95 & Max \\
\midrule
RegMean-FG (0.9) & 3,264 & 239 & 3.8017 & 0.0933 & 3.8029 & 4.76 & 12.98 & 18.78 \\
RegMean-FG (0.5) & 1,534 & 240 & 1.6544 & 0.0655 & 1.6557 & 12.12 & 17.67 & 25.44 \\
Functional TSV & 9,829 & 231 & 8.4171 & 0.1573 & 8.4186 & 2.67 & 4.73 & 7.36 \\
CalibFlow-IRLS (mean) & 2,572 & 246 & 0.0020 & 0.0089 & 0.0091 & 7.64 & 10.25 & 13.08 \\
CalibFlow-IRLS (median) & 2,566 & 246 & 0.0081 & 0.0089 & 0.0120 & 7.60 & 10.23 & 13.09 \\
CalibFlow (unit pilot) & 2,569 & 246 & 0.0093 & 0.0089 & 0.0128 & 7.46 & 9.98 & 12.95 \\
\bottomrule
\end{tabular}
\caption{\textbf{Kernel leakage and export drift on Qwen3.5-9B.} Controls include the fixed-Gram variant of RegMean \citep{jin2023dataless} and Functional TSV \citep{gargiulo2026functionaltsv}. Kernel dimensions sum across layers. Empty layers have no modes in the band. Drift divides the Frobenius norm of the BF16 export error by the FP32 update norm, either after concatenation or per layer for the percentile and maximum. All ratios are defined.}
\label{tab:b2_kernel}
\end{table}
}]

\begingroup\small
\paragraph{Remark (Concavity, width heterogeneity, and BF16 export).}
In exponent coordinates, $\psi(z)=1-e^{-z}$ is strictly concave, so Jensen's inequality gives
\[
  \frac{1}{d_{\mathrm{in}}}\sum_i\psi(t_{\mathrm{eff}}\mu_i)
  \le \psi(t_s)=1-e^{-t_s}.
\]
For $t_s>0$, equality holds exactly when $H_\ell=((K+\lambda_{\mathrm{gen}})/d_{\mathrm{in}})I$ is isotropic.
At zero time all responses vanish.
Thus layers of different widths can share the mean exponent yet differ in mean response.
In the synthetic checks below, structural null directions remained fixed and the refined FP32 solution had whole-matrix relative Frobenius error at most \mbox{$7.51\times 10^{-7}$} before export.
These zero-column tests give no guarantee for rotated kernels or BF16 export.

\paragraph{Numerical Stability of $\varphi_1(z)$.}
For $0\le z<10^{-4}$ the cubic $1-z/2+z^2/6-z^3/24$ has absolute truncation error at most $z^4/120$ by the alternating series bound. FP32 rounding dominates this error. For $z\ge 10^{-4}$ we evaluate $-\operatorname{expm1}(-z)/z$ to avoid cancellation. On 72 synthetic attention and MLP systems, the closed-form exponential update (\S\ref{sec:method_flow}) had maximum relative Frobenius error $2.78\times 10^{-6}$ against an FP64 augmented matrix exponential. One FP32 refinement of the eigenpairs reduced this to $7.51\times 10^{-7}$.

\paragraph{Numerical pseudoinverse.}
The infinite-horizon controls in Figures~\ref{fig:diagnosis}c and~\ref{fig:ablations}c invert modes with $\mu>10^{-6}\mu_{\max}$ and retain the initial update on the rest. Only the pseudoinverse uses this cutoff to truncate the solve. The finite-time bound in Proposition~\ref{prop:flow} does not extend uniformly to infinite time.

\paragraph{Numerical kernels on real weights.}
For each of the 248 editable layers in Table~\ref{tab:b2_runtime}, we project onto the undamped eigenspace with $\mu\leq 10^{-6}\mu_{\max}$ (Table~\ref{tab:b2_kernel}). This diagnostic includes small positive modes. It leaves the finite-time solver unchanged.
We measure FP32 motion from Base, rounding error relative to the FP32 sum, and total exported displacement from rounded Base. These projected Frobenius norms need not add.

Total BF16 leakage is $0.0091$--$0.0120$ for CalibFlow-IRLS and $0.0128$ for the pilot, against $1.6557$--$3.8029$ for RegMean-FG and $8.4186$ for Functional TSV \citep{gargiulo2026functionaltsv}. The raw projected norms for the controls are roughly $130\times$--$900\times$ those for \calibflow{} across method-specific nonempty bands.
Only $2/248$ matrices contribute a nonempty band for each \calibflow{} variant. Because the subspaces and their dimensions differ, these ratios do not measure preservation on a matched subspace. Empty bands provide no evidence of preservation.

For mean-centered IRLS, rounding alone produces more projected motion than the FP32 solver ($0.0089$ vs.\ $0.0020$).
Across \calibflow{} variants, the concatenated update drifts by $7.46$--$7.64\%$, with layer p95 of $10.0$--$10.3\%$ and maxima of $12.95$--$13.09\%$. These norm changes alone cannot establish an accuracy effect.

\paragraph{How often does IRLS clip?}
In the four-expert clipping study with the same pilot and bounds $[0.84,1.26]$, both centers clip at least one expert in $248/248$ layers before normalization.
Mean centering clips $986/992$ weights ($738$ low, $248$ high). Median centering clips $484/992$ ($218$ low, $266$ high).
Changing the center alters $992/992$ normalized weights across $248/248$ layers at absolute and relative tolerance $10^{-12}$.
Without clipping, normalization would cancel the shift. The clipping counts and changes in normalized weights alone do not establish a material difference in the merged function.

\begin{table*}[t]
\centering
\footnotesize
\setlength{\tabcolsep}{4pt}
\renewcommand{\arraystretch}{1.18}
\begin{tabular}{@{}p{0.18\textwidth}p{\dimexpr0.82\textwidth-2\tabcolsep\relax}@{}}
\toprule
\textbf{Research artifact} & \textbf{Role, scope and recorded splits} \\
\midrule
Base and specialists & Qwen3.5-9B \citep{qwen2026qwen35} and four non-public derivatives tuned on the language side for Grounding, Chart, VQA and OCR. \\
Semantic judge & Qwen3.6-35B-A3B \citep{qwen2026qwen36} is the default for semantic grading under the matched protocol. \\
\midrule
Specialist tasks & 297,625 examples across 14 tasks in the four specialist domains (Table~\ref{tab:app_exp14}). \\
General tasks & 7,552 out-of-distribution examples for general retention (Table~\ref{tab:app_common7}). \\
GQA test & 12,578 examples scored separately. GQA validation contributes to specialist absorption. \\
Paired diagnostics & 1,313 items disjoint from calibration, with 801 specialist (200, 196, 198, 207 in domain order) and 512 general items from MathVista (192), MME-RealWorld (192) and ColorBench (128). \\
\bottomrule
\end{tabular}
\caption{\textbf{Models and evaluation splits.} The splits are predominantly English. Refer to the upstream model and dataset cards for exact licensing terms.}
\label{tab:app_artifacts}
\end{table*}

\section{Alternative Merging Strategies}
\label{app:negatives}

Four exploratory comparisons motivated the choice of initialization and calibration data.
\begin{enumerate}[leftmargin=1.2em,itemsep=2pt,topsep=2pt]
    \item \textbf{Preference selection.} Exploratory preference-guided and rubric-filtered gates yielded inconclusive differences or reverted to Base. These results motivated direct, closed-form spectral optimization.
    \item \textbf{Iterative replacement.} Replacing $W_0$ with the weights merged by WUDI \citep{cheng2025wudi} reduced performance to $86.35\%$ in round~2. IRLS instead uses its pilot to estimate residuals and restarts from the original initialization.
    \item \textbf{From-Base initialization.} Across the From-Base runs, 66/66 task evaluations completed. Each BF16 Adam variant trails matched WUDI in retention despite higher OCR absorption (Table~\ref{tab:app_historical}). Both initialization and objective differ from WUDI.
    \item \textbf{Prompt-only Base Grams.} Explicit-Base Flow samples prompt and available Base response positions for its separate general Gram. Restricting it to prompt positions lowers MME-RealWorld from $48.96\%$ to $43.23\%$ ($-5.7\%$, Table~\ref{tab:app_base_neg}). Both runs use the same domain prompt Grams from the frozen WUDI anchor.
\end{enumerate}

\section{Data, Implementation and Model Selection}
\label{app:repro}
\fontsize{9.5pt}{12pt}\selectfont

\begingroup
\renewcommand{\UrlFont}{\footnotesize\ttfamily}
\paragraph{Access and intended use.}
Table~\ref{tab:app_artifacts} lists the research inputs. The project page at \url{https://www.inclusion-ai.org/Uni-merge/} links to the open-weight merged checkpoints at \url{https://huggingface.co/collections/inclusionAI/uni-merge}. We do not redistribute proprietary specialist weights or private benchmark items. Reuse of public checkpoints and datasets follows the respective upstream licenses.

\paragraph{Code.}
We release Uni-merge, a training-free LLM and MLLM merging toolkit, under the Apache-2.0 license at \url{https://github.com/inclusionAI/Uni-merge}. Its NumPy/SciPy and PyTorch implementations of Algorithm~\ref{alg:calibflow} combine smooth MAD--tanh two-pass reweighting with finite-time spectral flow and an optional general anchor of strength $\lambda_{\mathrm{gen}}$. The toolkit includes one-pass and clipped IRLS ablations, standard merging baselines and utilities for calibration with answer-free prompts. Users can specify language and vision parameter scopes and cross-modal update policies declaratively. Multi-GPU solvers support checkpoint export with integrity checks.
\endgroup

\paragraph{Compute.}
We used 8-GPU and 16-GPU nodes with 80--96\,GiB per device.

\paragraph{Checkpoint assembly.}
Of 760 tensors, only 248 active 2D language linear matrices vary across matched spectral flows and WUDI \citep{cheng2025wudi}. Of the 512 fixed tensors, 440 match Base bit for bit (111 vision encoder and projector tensors plus 329 language tensors including embeddings, layer norms, biases and output head). All models inherit the same 72 non-2D Gated DeltaNet tensors \citep{yang2025gateddeltanet} from the WUDI reference (\texttt{linear\_attn} fields \texttt{A\_log}, \texttt{conv1d.weight} and \texttt{norm.weight} across 24 layers).

\paragraph{Capture.}
We collect prompt activations from a frozen auxiliary WUDI merge in the early four-expert experiments and from frozen Base in the subsequent ablations and six-expert study. For each image--question prompt we include a generation cue, sample up to 32 evenly spaced prompt positions and decode no response. Both sources approximate specialist activations without $K$ specialist passes. Table~\ref{tab:efficiency} excludes the cost of constructing the auxiliary merge. Proposition~\ref{prop:flow} applies to any unit-trace PSD activation Grams.

We assemble checkpoints deterministically from the 248 layer updates and 512 fixed tensors. With curated prompts, one pass and clipped IRLS produce bit-identical alignments on all 248 active matrices.

\paragraph{Search and selection.}
We varied the horizon scale $t_s\in\{1.0,2.5,6.0,\infty\}$ and tested fixed mixing $\alpha\in\{0,0.25,0.50,0.75,1.0\}$. The mixing sweep uses adaptive interior centers and fixed endpoints (Figure~\ref{fig:ablations}b).
The clipped four-expert IRLS variants use $\gamma\in\{0.60,0.85\}$. Explicit-Base exploration included $\lambda_B\in\{0.08,0.5,1.0\}$ and $t_{\mathrm{ret}}\in\{0.1,0.5\}$.

Ablations on both diagnostic panels informed the defaults. The one-pass deficit on Chart motivated residual reweighting. We froze both auxiliary-capture rules before finalizing results on the 22 benchmarks (\S\ref{sec:setup}).
For nested subsets we shuffled filename-sorted traces within each domain, using seed 42 throughout for one pass and seeds 42, 43, 44 and 45 in domain order for IRLS.

\paragraph{Default hyperparameters.}
For smooth MAD--tanh we set $\gamma_{\max}=\ln 1.26$ and $\tau=2.0$, with the same mixing parameters as clipped IRLS below. Both passes start at the sum of deltas and use $t_s=2.5$ unless specified.

\paragraph{Ablated weighting rules.}
In the earlier auxiliary-capture runs, one pass uses the pre-hoc interference score
$I_{e,\ell} = \log\!\bigl(1 + \sum_{j\ne e} \tr(\Delta_{j,\ell}\hat{\Sigma}_{e,\ell}\Delta_{j,\ell}^\top) / \allowbreak(\tr(\Delta_{e,\ell}\hat{\Sigma}_{e,\ell}\Delta_{e,\ell}^\top) \vee \epsilon)\bigr)$,
where $\epsilon=10^{-12}$ and $x\vee\epsilon=\max(x,\epsilon)$. For specialist mean $\bar I_\ell$ and gain $\beta$, we set
$\tilde w_{e,\ell}=\clip(e^{\beta(I_{e,\ell}-\bar I_\ell)},w_{\min},w_{\max})$.

Hard-clipped IRLS instead uses the pilot of Eq.~\eqref{eq:residual} with $\tilde w_{e,\ell}=\clip(e^{\gamma(\log r_{e,\ell}-m_\ell)},w_{\min},w_{\max})$. In each ablation we normalize the specialist weights to mean one.
For one pass, we set $(\alpha_0,\kappa_\alpha)=(0.50,0.65)$ with mixing limits $[0.32,0.66]$ and $\beta{=}0.08$ with weight limits $[0.90,1.18]$.
For IRLS, we use $(0.42,0.75)$ with $[0.24,0.62]$ and $\gamma{=}0.85$ with $[0.84,1.26]$, respectively. Appendix~\ref{app:historical} gives the intermediate settings for \calibflowirlmild{}.

\paragraph{Statistical scope.}
The retrospective tests in Table~\ref{tab:app_stat_rigor} use Holm correction within each family. The correction does not account for model selection or repeated inspection. Assessing clustering and resampling macro scores would require task-linked pairs and source identifiers. Independent calibration draws and fresh evaluation panels would help quantify selection effects.

\par\endgroup

\section{Six-Expert Scaling and the Base Boundary}
\label{app:k6_scaling}

We add GUI and Embodied specialists to the original four and evaluate 18 specialist and seven general tasks. The additional tasks are ScreenSpot-Pro \citep{li2025screenspotpro}, UI-Vision \citep{nayak2025uivision}, ViewSpatial \citep{li2025viewspatial} and MindCube-Tiny \citep{wang2025mindcube}. We collect activations with frozen Base throughout this study. Benchmark and calibration changes confound comparisons across expert counts. We ask why \calibflow{} trails WUDI \citep{cheng2025wudi} in retention and whether general prompts close the gap.

\begin{figure*}[p]
\centering
\includegraphics[width=\textwidth]{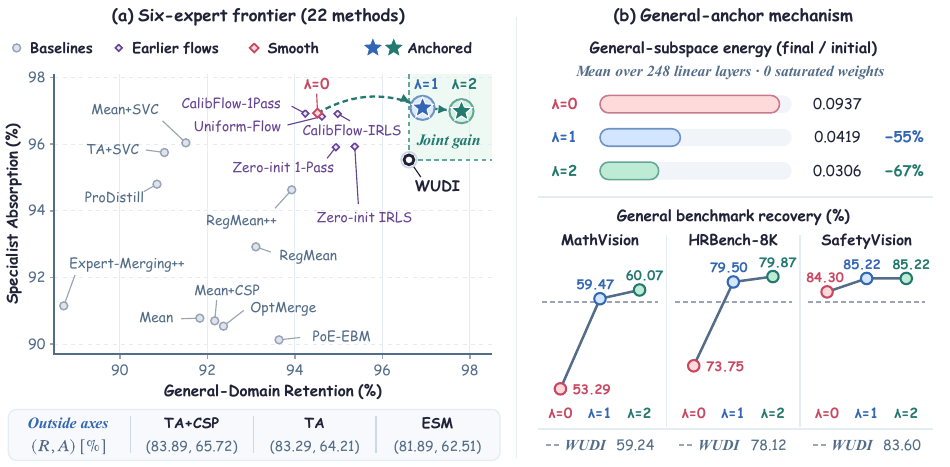}
\caption{\textbf{Six-expert retention and absorption.} (a) Arrows follow increasing anchor strength. Stars improve on WUDI along both axes. (b) Mean energy ratios use the same general inputs throughout. Labels give raw scores. Heights show differences from each task's dashed WUDI reference on a common point scale.}
\label{fig:k6_frontier}
\end{figure*}

\balance
\paragraph{Comparison protocol.}
All eight flows in Table~\ref{tab:k6_frontier} use the same source checkpoints and cover all 25 benchmarks. CalibFlow-IRLS, Uniform-Flow and both zero-initialized variants share specialist Grams. The one-pass baseline uses an earlier capture. Figure~\ref{fig:k6_frontier} labels these five controls as Earlier flows. The three smooth reweighting runs (Smooth and Anchored) share both specialist and general Grams across anchor strengths. The other 14 methods cover the same benchmarks, but individual items and random draws may differ.

\paragraph{Adaptive versus uniform flow.}
With shared Grams and sum initialization at $K{=}6$, CalibFlow-IRLS improves on Uniform-Flow in retention ($+0.36\%$) and absorption ($+0.08\%$).
Gains include MathVision ($+1.18\%$), HRBench-8K ($+0.88\%$), VStar ($+0.52\%$), GRefCOCO ($+0.84\%$) and ChartQA ($+0.40\%$). Without MathVision and HRBench-8K the mean raw gain on the five remaining general tasks reverses to $-0.048\%$. Mixing and weighting both vary.

\paragraph{Retention trade-off.}
CalibFlow-IRLS leads WUDI on $19/25$ benchmarks, including $15/18$ specialist tasks (Table~\ref{tab:k6_deltas}).
Domain absorption rises in five of six cases, with VQA $+3.26\%$, GUI $+2.98\%$, OCR $+2.04\%$, Embodied $+0.14\%$, Grounding $+0.03\%$ and Chart $-0.18\%$.
Among the original methods, CalibFlow-IRLS leads on the specialist mean and the unweighted 25-task mean ($75.68$ vs.\ $75.18$ for WUDI).
WUDI leads retention ($96.61\%$ vs.\ $94.98\%$). MathVision ($-6.61\%$) and HRBench-8K ($-3.62\%$) more than account for the net general deficit.
On the other five, CalibFlow-IRLS scores $69.90$ ($4/5$ wins), Zero-init IRLS $70.15$ and WUDI $69.49$. Rankings use all seven.

\paragraph{Initialization.}
Starting IRLS at zero raises retention to $95.37\%$ at an absorption cost of $0.98\%$.
The HRBench-8K gap more than halves ($-3.62\%$ to $-1.62\%$). SafetyVision and BabyVision exceed WUDI by $+1.16\%$ and $+2.58\%$.
All five initial variants trail WUDI on MathVision by $6.15\%$--$7.89\%$.

At fixed $H,R$, changing the start from zero to the sum adds $D_{\rm sum}(0)e^{-tH}$ to the closed-form solution (\S\ref{sec:method_flow}). In IRLS the start can also affect pilot weights. Comparing the two zero-start variants changes both mixing and the use of pilot-derived weights. Explanations based on weak modes therefore remain hypotheses.

\paragraph{Zero-target general anchor.}
The retention deficit motivates giving Base positive weight in Stage~1. In both the pilot and restart, domain $e=0$ in Eq.~\eqref{eq:obj} has $\Delta_{0,\ell}=0$. Its contribution $\lambda_{\mathrm{gen}}\hat\Sigma_{0,\ell}$ to $H_\ell$ leaves $R_\ell$ unchanged at fixed specialist weights. Stage~2 then sets $t_{\mathrm{eff}}=t_s d_{\mathrm{in}}/(K+\lambda_{\mathrm{gen}})$ as before. Proposition~\ref{prop:flow} applies at every boundary weight.

We write $\lambda=\lambda_{\mathrm{gen}}$ below. A Base forward pass took $57.7$\,s for 128 unit-trace input streams from 256 answer-free training prompts, with 128 from LoMC-good-prompts, 64 from LLaVA-Instruct \citep{liu2023llava} and 64 from VQAv2 \citep{goyal2017vqav2}. At $\lambda{=}0$, general Grams serve only to measure drift. Neither they nor any general prompts affect that merge.

\paragraph{Smooth residual weights.}
The smooth rule in \S\ref{sec:method_obj} replaces the hard thresholds studied in Appendix~\ref{app:numerics}. It bounds the raw log weights before normalization, while the median absolute deviation adapts the response to each layer.
\paragraph{Solve diagnostics.}
We measure drift by the ratio of final to initial energy $\tr(D\hat\Sigma_{0,\ell}D^\top)$, averaged over 248 linear layers. The table gives this ratio, normalized weight statistics, raw saturations and CPU retries.

\smallskip
\begingroup\footnotesize
\renewcommand{\arraystretch}{1.08}
\setlength{\tabcolsep}{1.6pt}
\noindent\begin{tabular*}{\columnwidth}{@{\extracolsep{\fill}}lrrrrrr@{}}
\toprule
$\lambda$ & Energy & Min & Max & SD & Sat. & Retries \\
\midrule
0 & 0.0937 & 0.800 & 1.200 & 0.119 & 0 & 137 \\
1 & 0.0419 & 0.799 & 1.199 & 0.115 & 0 & 127 \\
2 & 0.0306 & 0.798 & 1.198 & 0.112 & 0 & 135 \\
\bottomrule
\end{tabular*}\par\endgroup

\begin{table*}[p]
\centering
\small
\setlength{\tabcolsep}{5pt}
\renewcommand{\arraystretch}{0.92}
\resizebox{\textwidth}{!}{%
\begin{tabular}{lrrrrrc}
\toprule
Method & Ret. (\%) & Abs. (\%) & Common7 & Expert18 & Raw25 & Pareto \\
\midrule
Qwen3.5-9B (Base) & 100.00 & 84.97 & 71.69 & 68.89 & 69.67 & --- \\
\emph{Single-Domain Specialists} & --- & 100.00 & --- & 80.89 & --- & --- \\
\midrule
\irlspassrow
Anchor ($\lambda{=}1$)$^{\dagger}$ & 96.92 & \textbf{97.09} & 69.48 & \textbf{78.71} & 76.13 & yes \\
\irlspassrow
Anchor ($\lambda{=}2$)$^{\dagger}$ & \textbf{97.81} & 96.99 & \textbf{70.12} & 78.65 & \textbf{76.27} & yes \\
Smooth ($\lambda{=}0$) & 94.52 & 96.93 & 67.76 & 78.60 & 75.56 & no \\
CalibFlow-1Pass & 94.24 & 96.92 & 67.56 & 78.58 & 75.50 & no \\
CalibFlow-IRLS & 94.98 & 96.91 & 68.09 & 78.63 & 75.68 & no \\
Uniform-Flow & 94.62 & 96.83 & 67.83 & 78.56 & 75.56 & no \\
Mean + SVC \citep{li2026svc} & 91.51 & 96.04 & 65.60 & 77.97 & 74.50 & no \\
Zero-init IRLS & 95.37 & 95.93 & 68.37 & 77.97 & 75.29 & no \\
Zero-init 1-Pass & 94.94 & 95.91 & 68.06 & 77.90 & 75.14 & no \\
TA + SVC \citep{li2026svc} & 91.02 & 95.75 & 65.25 & 77.77 & 74.26 & no \\
WUDI \citep{cheng2025wudi} & 96.61 & 95.53 & 69.26 & 77.49 & 75.18 & no \\
TSV-M \citep{gargiulo2025tsv} & 92.65 & 95.12 & 66.42 & 76.82 & 73.90 & no \\
ProDistill \citep{xu2025prodistill} & 90.85 & 94.80 & 65.13 & 77.78 & 74.24 & no \\
RegMean++ \citep{nguyen2026regmeanpp} & 93.93 & 94.63 & 67.34 & 77.38 & 74.57 & no \\
RegMean \citep{jin2023dataless} & 93.11 & 92.92 & 66.75 & 76.07 & 73.46 & no \\
Expert-Merging++ \citep{zhang2025expertmerging} & 88.72 & 91.15 & 63.60 & 74.53 & 71.47 & no \\
Mean \citep{wortsman2022model} & 91.83 & 90.78 & 65.83 & 74.06 & 71.76 & no \\
Mean + CSP \citep{sun2026csp} & 92.17 & 90.70 & 66.08 & 73.99 & 71.78 & no \\
OptMerge \citep{wei2026optmerge} & 92.37 & 90.54 & 66.22 & 73.88 & 71.74 & no \\
PoE-EBM \citep{bui2026poeebm} & 93.64 & 90.13 & 67.13 & 73.30 & 71.57 & no \\
TIES-Merging \citep{yadav2023ties} & 91.16 & 72.32 & 65.35 & 62.74 & 63.47 & no \\
TA + CSP \citep{sun2026csp} & 83.89 & 65.72 & 60.14 & 56.53 & 57.54 & no \\
TA \citep{ilharco2023editing} & 83.29 & 64.21 & 59.71 & 54.73 & 56.12 & no \\
ESM \citep{li2026esm} & 81.89 & 62.51 & 58.71 & 50.99 & 53.15 & no \\
\bottomrule
\end{tabular}}
\caption{\textbf{Six-expert methods ranked by absorption.} Common7, Expert18 and Raw25 are unweighted means over general, specialist and all tasks. Retention divides rounded Common7 by the rounded Base mean. Absorption averages six domain ratios equally. Bold scores lead each column. Shading marks the overall retention--absorption frontier. $^{\dagger}$These two merges use 256 unlabeled general prompts. All other rows use no general calibration.}
\label{tab:k6_frontier}
\end{table*}

\twocolumn[{
\setlength{\columnwidth}{\textwidth}
\begin{table}[H]
\centering
\small
\renewcommand{\arraystretch}{1.04}
\setlength{\tabcolsep}{3pt}
\resizebox{\textwidth}{!}{%
\begin{tabular}{@{}lrrrrrrrrr@{}}
\toprule
& & \multicolumn{3}{c}{Sum initialization} & \multicolumn{2}{c}{Zero initialization} & \multicolumn{3}{c}{Smooth IRLS} \\
\cmidrule(lr){3-5}\cmidrule(lr){6-7}\cmidrule(l){8-10}
Benchmark & WUDI & CalibFlow-1Pass & CalibFlow-IRLS & Uniform & 1-Pass & IRLS & Smooth & Anchor & Anchor \\
& (\%) & & & & & & $\lambda{=}0$ & $\lambda{=}1$ & $\lambda{=}2$ \\
\midrule
RefCOCO & 94.01 & $+0.35$ & $+0.33$ & $+0.21$ & $+0.32$ & $+0.32$ & $+0.33$ & $+0.39$ & $+0.30$ \\
RefCOCO+ & 91.18 & $+1.00$ & $+1.14$ & $+0.94$ & $+0.96$ & $+0.89$ & $+0.98$ & $+1.17$ & $+1.15$ \\
RefCOCOg & 89.63 & $+0.53$ & $+0.46$ & $+0.43$ & $+0.42$ & $+0.35$ & $+0.42$ & $+0.71$ & $+0.79$ \\
GRefCOCO & 81.14 & $-2.10$ & $-1.81$ & $-2.65$ & $-2.42$ & $-2.05$ & $-2.09$ & $-1.42$ & $-1.24$ \\
ChartX & 64.50 & $+1.47$ & $+1.47$ & $+1.47$ & $+0.52$ & $+0.17$ & $+1.56$ & $+1.82$ & $+1.73$ \\
ChartQA & 82.48 & $-2.48$ & $-1.76$ & $-2.16$ & $-1.88$ & $-1.84$ & $-1.64$ & $-0.40$ & $+0.44$ \\
GQA\_val & 79.79 & $+1.21$ & $+1.28$ & $+1.26$ & $+1.11$ & $+1.28$ & $+1.21$ & $+1.19$ & $+1.13$ \\
OKVQA & 70.15 & $+0.90$ & $+0.72$ & $+0.96$ & $+0.38$ & $+0.44$ & $+0.82$ & $+0.56$ & $+0.46$ \\
VizWiz & 63.65 & $+5.60$ & $+5.82$ & $+6.40$ & $+2.34$ & $+2.82$ & $+6.00$ & $+5.85$ & $+5.73$ \\
OCRVQA & 83.78 & $+2.05$ & $+2.06$ & $+2.01$ & $+1.47$ & $+1.54$ & $+1.94$ & $+1.86$ & $+1.68$ \\
TextVQA & 83.24 & $+0.68$ & $+0.72$ & $+0.76$ & $+0.70$ & $+0.72$ & $+0.74$ & $+0.82$ & $+0.56$ \\
SynthDog & 96.20 & $+0.20$ & $+0.20$ & $+0.20$ & $-0.40$ & $+0.00$ & $+0.20$ & $+0.20$ & $+0.20$ \\
DeepForm & 90.57 & $+2.30$ & $+2.76$ & $+2.53$ & $+0.23$ & $+0.69$ & $+2.07$ & $+2.07$ & $+2.30$ \\
KLC & 92.59 & $+3.58$ & $+3.58$ & $+3.72$ & $+3.28$ & $+3.39$ & $+3.61$ & $+3.58$ & $+3.32$ \\
ScreenSpot-Pro & 65.46 & $+1.84$ & $+1.52$ & $+1.21$ & $+1.65$ & $+1.59$ & $+1.71$ & $+1.40$ & $+1.21$ \\
UI-Vision & 35.46 & $+1.50$ & $+1.84$ & $+1.55$ & $+1.87$ & $+1.70$ & $+1.67$ & $+2.05$ & $+2.63$ \\
ViewSpatial & 52.17 & $-0.40$ & $-0.49$ & $-0.40$ & $-0.66$ & $-0.58$ & $-0.63$ & $-0.40$ & $-0.61$ \\
MindCube-Tiny & 78.76 & $+1.53$ & $+0.67$ & $+0.95$ & $-2.47$ & $-2.66$ & $+1.05$ & $+0.57$ & $-0.76$ \\
\midrule
MMStar & 73.93 & $+0.74$ & $+0.14$ & $+1.20$ & $+0.07$ & $-0.13$ & $-0.20$ & $+1.87$ & $+1.00$ \\
CVBench-3D & 90.67 & $+0.16$ & $+0.16$ & $+0.16$ & $+0.08$ & $+0.25$ & $+0.16$ & $+0.33$ & $+0.33$ \\
BabyVision & 15.98 & $-1.55$ & $+2.06$ & $+1.29$ & $+0.26$ & $+2.58$ & $+0.77$ & $-3.87$ & $-1.03$ \\
MathVision & 59.24 & $-6.15$ & $-6.61$ & $-7.79$ & $-6.21$ & $-7.89$ & $-5.95$ & $+0.23$ & $+0.83$ \\
SafetyVision & 83.60 & $+0.70$ & $+0.23$ & $+0.70$ & $+0.93$ & $+1.16$ & $+0.70$ & $+1.62$ & $+1.62$ \\
HRBench-8K & 78.12 & $-4.74$ & $-3.62$ & $-4.50$ & $-3.00$ & $-1.62$ & $-4.37$ & $+1.38$ & $+1.75$ \\
VStar & 83.25 & $-1.05$ & $-0.53$ & $-1.05$ & $-0.53$ & $-0.53$ & $-1.57$ & $+0.00$ & $+1.57$ \\
\bottomrule
\end{tabular}}
\caption{\textbf{Benchmark differences from WUDI.} Signed differences (\%) subtract WUDI \citep{cheng2025wudi} from each method. General tasks appear below the rule. Only the last two columns use general calibration.}
\label{tab:k6_deltas}
\end{table}
}]

\nobalance
\paragraph{Two frontiers.}
Among 22 Base-data-free methods, Smooth displaces CalibFlow-1Pass on both axes, joining CalibFlow-IRLS, Zero-init IRLS and WUDI on the frontier. Both anchors strictly dominate all 22 (Figure~\ref{fig:k6_frontier}a). Only these two are nondominated among all 24 methods.
At $\lambda{=}1$, absorption and Expert18 peak at $97.09\%$ and $78.71$. At $\lambda{=}2$, retention, Common7 and Raw25 peak at $97.81\%$, $70.12$ and $76.27$ (Table~\ref{tab:k6_frontier}).

\paragraph{General drift.}
The mean energy ratio falls by $55\%$ and $67\%$ relative to Smooth (Figure~\ref{fig:k6_frontier}b). Both anchors reverse the MathVision and HRBench-8K losses. SafetyVision already exceeds WUDI without the anchor and improves equally at both strengths.

\paragraph{Recovery on a shared cache.}
Relative to Smooth, $\lambda{=}1$ gains $+2.40\%$ in retention and $+0.16\%$ in absorption, including $+0.95\%$ in Chart absorption. MathVision gains $+6.18\%$ and HRBench-8K $+5.75\%$.
At $\lambda{=}2$ the gains over Smooth are $+3.29\%$ and $+0.06\%$, with Chart $+1.43\%$, MathVision $+6.78\%$, HRBench-8K $+6.12\%$ and VStar $+3.14\%$.

Against WUDI, Smooth wins 18 tasks and loses seven. At $\lambda{=}1$ there are 20 wins, one tie and four losses. At $\lambda{=}2$ the merge gains $+1.20\%$ in retention and $+1.46\%$ in absorption. Displayed Raw25 means differ by $+1.09\%$ ($76.27\%$ vs.\ $75.18\%$).
It wins $21/25$ benchmarks, including $15/18$ specialist and $6/7$ general tasks. BabyVision is the only general loss ($-1.03\%$).

\begin{table*}[!t]
\centering
\footnotesize
\setlength{\tabcolsep}{7pt}
\renewcommand{\arraystretch}{0.91}
\begin{tabular}{@{}lrrrrrrrr@{}}
\toprule
Capture set & $N$ & $\lambda$ & General & $t_s$ & Exp4 & Gen3 & Ret. & Abs. \\
\midrule
WUDI & --- & --- & --- & --- & 58.30 & 65.19 & --- & --- \\
Random & 64 & 0 & 0 & 2.5 & 59.64 & 68.06 & --- & --- \\
Random & 64 & 2 & 256 & 2.5 & 57.67 & 62.50 & --- & --- \\
Random & 256 & 0 & 0 & $5/3$ & 59.91 & 66.58 & --- & --- \\
Random & 256 & 0 & 0 & 2.5 & 61.07 & 67.36 & 98.11 & 98.68 \\
Random & 256 & 2 & 64 & 2.5 & 58.31 & 63.89 & --- & --- \\
Random & 256 & 2 & 128 & 2.5 & 58.79 & 62.07 & --- & --- \\
Random & 256 & 2 & 256 & 2.5 & 56.79 & 62.93 & 99.16 & 98.06 \\
Random & 512 & 0 & 0 & 2.5 & 59.43 & 67.88 & --- & --- \\
Random & 512 & 2 & 256 & 2.5 & 57.55 & 64.67 & --- & --- \\
Random & 1024 & 0 & 0 & 2.5 & 59.43 & 67.36 & --- & --- \\
Random & 1024 & 2 & 256 & 2.5 & 58.17 & 64.15 & --- & --- \\
Curated & 256 & 0 & 0 & 2.5 & 60.31 & 66.67 & 97.98 & 98.62 \\
Curated & 256 & 2 & 256 & 2.5 & 57.82 & 63.11 & 99.07 & 97.98 \\
\bottomrule
\end{tabular}
\caption{\textbf{Four-expert frozen-Base ablations.} $N$ and General count domain and anchor prompts. Exp4 and Gen3 give diagnostic macro accuracy (\%). Ret. and Abs. use the 22-benchmark suite. WUDI \citep{cheng2025wudi} is the reference evaluated on the same hardware.}
\label{tab:k4_diagnostics}
\end{table*}

\paragraph{Matched-horizon control.}
For the six-expert matched-horizon control on Qwen3.5-9B, we rebuilt the specialist Grams on frozen Base and used smooth MAD--tanh IRLS at $\lambda{=}0$ and $t_s{=}15/8$ without general prompts.
Across $25/25$ benchmarks, absorption reaches $97.02\%$ (Expert18 $78.66$) and retention $94.13\%$ (Common7 $67.48$, MathVision $51.61$, HRBench-8K $73.25$).
Weights span $0.802$--$1.200$ with 0 saturations and 128 CPU fallbacks.
At $\lambda{=}2$, retention rises to $97.81\%$ ($+3.68\%$) and absorption shifts by $-0.03\%$ (Common7 $+2.64\%$, Expert18 $-0.01\%$). The gap suggests that the Base boundary drives retention, though the caches differ.

\paragraph{Attribution.}
We test 13 four-expert configurations with smooth IRLS and frozen Base capture. Energy measurements use earlier exports than Table~\ref{tab:k4_diagnostics}, with the same fixed tensors (440 from Base and 72 from WUDI).
Across $13\times248$ linear layers we observe 0 saturated weights. The normalized weight range is $[0.845,1.219]$ after rounding.

\noindent\textbf{Matched horizon.}
With $N=256$ random specialist prompts per domain, the three solves share specialist Grams. At $\lambda=0$, reducing $t_s$ from $2.5$ to $5/3$ matches the effective horizon of $(\lambda,t_s)=(2,2.5)$ since $(5/3)/4=2.5/(4+2)$. The mean general-energy ratio rises from $0.1333$ to $0.1357$ ($+1.8\%$). Giving Base weight $\lambda=2$ at $t_s=2.5$ instead lowers it to $0.0335$ ($-74.9\%$ relative to the original unanchored run).
With 256 general prompts fixed, the anchored ratio stays within $0.0334$--$0.0335$ over a $16\times$ span of random specialist budgets $N\in\{64,\,256,\,512,\,1024\}$ and with curated prompts at $N=256$.

Shortening time alone thus fails to explain the four-expert energy reduction over 248 layers. This tests linear perturbations on the measured subspaces.

\noindent\textbf{Diagnostic results.}
Against WUDI ($58.30/65.19$), the unanchored random draw at $N=256$ scores $61.07/67.36$ on Exp4/Gen3, ahead of curated capture ($60.31/66.67$). At $\lambda=2$ with the full anchor budget, curation leads on both panels at this size, yet random capture leads on both metrics on the 22-benchmark suite.

Four configurations have scores on all 22 benchmarks (Table~\ref{tab:app_official22_full}). Both random runs reuse the diagnostic checkpoints. Each curated run uses a separate export with matching settings. The other nine are diagnostic only.
Using unrounded scores on the 22-benchmark suite at $N=256$, random unlabeled prompts lead curated prompts in retention and absorption by $0.13\%$ and $0.07\%$ at $\lambda=0$ and by $0.09\%$ and $0.09\%$ at $\lambda=2$, respectively.
At $\lambda=0$, curated capture averages $70.22$ on Common7 and $86.17$ on Expert14. Relative to WUDI it loses $0.67\%$ in retention and gains $0.36\%$ in absorption.

\paragraph{Image overlap audit.}
We compared the 256 answer-free general prompts against all 27 evaluated datasets, covering the 22 original splits, four GUI and Embodied datasets and the 1,313-item diagnostic panel. We scanned 332,890 rows and hashed 348,560 image references, with 0 missing datasets and 0 unreadable images. We computed SHA-256 for both raw files and EXIF-transposed RGB pixels (including dimensions) and extracted 12-digit COCO IDs \citep{lin2014coco}. We found 0 file matches, 0 pixel matches and 0 COCO-ID matches, hence 0 confirmed overlaps by these criteria.

\noindent\textbf{Filenames.}
The 32 basename-only flags reduce to 9 distinct filename pairs. Seven are unrelated numeric-ID coincidences, one on MMStar, five on MathVision and \texttt{4328.jpg} on GQA-val. The other two are Visual Genome scenes \citep{krishna2017visualgenome} shared by LRV-Instruction \citep{liu2023lrv} and GQA-val (\texttt{2408099.jpg} and \texttt{2412136.jpg}, $2/256=0.78\%$ of general prompts). Their file and pixel hashes differ, consistent with JPEG re-encoding. We count them as potential scene reuse even though exact matching misses them.

All seven Common benchmarks have zero confirmed matches, with six filename flags on the two tasks above. The remaining five Common benchmarks and all four Grounding, five OCR, two Chart, two GUI and two Embodied benchmarks have no hits of any kind.

\twocolumn[{
\setlength{\columnwidth}{\textwidth}
\section{Public Open-Weight Multimodal and Cross-Modal Merging}
\label{app:openweight}

\begin{table}[H]
\centering
\scriptsize
\setlength{\tabcolsep}{2.2pt}
\begin{tabular}{@{}lccllrrc@{}}
\toprule
Checkpoint & Size & Suite & Domain & Native tasks & Expert & Base & Core \\
\midrule
LightOnOCR-3-4B & 4B & Multi & OCR MLLM & olmOCR & 50.21 & 44.81 & Yes \\
NuExtract3 & 4B & Multi & Extraction MLLM & olmOCR, HR & 44.48 / 72.62 & 44.81 / 73.12 & No \\
ZoomGain-4B & 4B & Multi & Zoom MLLM & Zoom, V*, HR & 50.83 / 83.77 / 76.00 & 47.04 / 77.49 / 73.12 & Yes \\
Sico-GUI-4B & 4B & Multi & GUI MLLM & ScreenSpot & 25.30 & 35.74 & No \\
Fara1.5-4B & 4B & Multi & Web MLLM & ScreenSpot & 31.63 & 35.74 & No \\
WeMM-Ecom-4B & 4B & Both & Commerce MLLM & EcomQA & 79.19 & 71.68 & Yes \\
CaPtain-4B & 4B & Both & Embodied MLLM & EmbSpatial & 71.30 & 67.60 & Yes \\
MedChain-R1-4B & 4B & Both & Medicine MLLM & MedQA, MedMCQA & 57.66 / 56.40 & 68.03 / 61.30 & No \\
S5-nano & 4B & Mix & Portuguese LLM & BLUEX & 69.80 & 67.20 & Yes \\
AfriqueQwen3.5-4B-50Langs-Instruct-v1 & 4B & Mix & African LLM & AfriMMLU & 41.00 & 39.40 & Yes \\
crs-4b & 4B & Mix & Medicine LLM & MedQA, MedMCQA & 61.43 / 60.90 & 68.03 / 61.30 & No \\
Fara1.5-9B & 9B & Multi & Web MLLM & ScreenSpot & 36.94 & 41.30 & No \\
UI-Venus-2-9B & 9B & Multi & GUI MLLM & ScreenSpot & 45.41 & 41.30 & Yes \\
ZoomGain-9B & 9B & Multi & Zoom MLLM & Zoom, V*, HR & 52.49 / 82.20 / 79.25 & 48.10 / 80.63 / 72.62 & Yes \\
lift & 9B & Multi & OCR MLLM & olmOCR & 47.76 & 50.61 & No \\
ZwZ2-9B & 9B & Multi & Zoom MLLM & Zoom, V*, HR & 50.83 / 84.29 / 77.25 & 48.10 / 80.63 / 72.62 & Yes \\
WeMM-Ecom-9B & 9B & Both & Commerce MLLM & EcomQA & 79.19 & 74.57 & Yes \\
RynnBrain1.1-9B & 9B & Both & Embodied MLLM & EmbSpatial & 80.70 & 70.60 & Yes \\
MedChain-R1-9B & 9B & Both & Medicine MLLM & MedQA, MedMCQA & 66.77 / 64.10 & 72.98 / 66.20 & No \\
AfriqueQwen3.5-9B-50Langs-Instruct-v1 & 9B & Mix & African LLM & AfriMMLU & 46.20 & 41.80 & Yes \\
HuatuoGPT-3-9B & 9B & Mix & Medicine LLM & MedQA, MedMCQA & 75.96 / 67.10 & 72.98 / 66.20 & Yes \\
Qwen-SEA-LION-v5-9B & 9B & Mix & SE Asian LLM & Kalahi-SEA & 83.33 & 80.67 & Yes \\
\bottomrule
\end{tabular}
\caption{\textbf{Community checkpoints.} Multi denotes the multimodal suite, Mix denotes the cross-modal suite, and Both marks shared experts. Scores follow the native task order. HR, Zoom, V*, ScreenSpot, olmOCR and EcomQA denote HR-Bench-4K, ZoomBench, V*Bench, ScreenSpot-Pro, olmOCR-Bench and Chinese-EcomQA.}
\label{tab:app_openweight_models}
\end{table}
}]

\paragraph{Checkpoints and scope.}
We list public Hugging Face model names in Table~\ref{tab:app_openweight_models}. At each scale we merge checkpoints derived from the same Qwen3.5 base \citep{qwen2026qwen35}. The multimodal suite combines five general-purpose visual specialists and three domain specialists. The cross-modal suite pairs the latter with three text specialists. All methods use the public full-model scope including vision. For \calibflow{}, text-only experts do not contribute visual updates. We capture activations on frozen Base with 256 prompts per expert and use 256 general prompts for positive boundary weights.

\paragraph{Evaluation protocol.}
All open-weight runs disable thinking mode on MedQA \citep{jin2020medqa} and MedMCQA \citep{pal2022medmcqa} for consistent evaluation. Common-8 comprises MMStar \citep{chen2024mmstar}, MMMU \citep{yue2024mmmu}, MMBench-EN \citep{liu2024mmbench}, HallusionBench \citep{guan2024hallusionbench}, IFEval \citep{zhou2023ifeval}, C-Eval \citep{huang2023ceval}, ARC-Challenge \citep{clark2018arc} and BBH \citep{suzgun2023bbh}. The nine additional tasks in the multimodal suite and six in the cross-modal suite bring the totals to 17 and 14, respectively.

\paragraph{Native tasks.}
The visual tasks include HR-Bench-4K \citep{wang2025hrbench}, ZoomBench \citep{wei2026zooming,inclusionai2026zoombench}, V*Bench \citep{wu2024vstar}, ScreenSpot-Pro \citep{li2025screenspotpro}, olmOCR-Bench \citep{poznanski2025olmocr,poznanski2025olmocr2}, EmbSpatial \citep{du2024embspatial} and Chinese-EcomQA \citep{chen2025ecomqa}. The language specialists also cover BLUEX \citep{almeida2023bluex}, AfriMMLU \citep{adelani2025irokobench} and Kalahi-SEA \citep{montalan2024kalahi}.
\begin{table*}[!t]
\centering
\small
\renewcommand{\arraystretch}{1.15}
\setlength{\tabcolsep}{2.2pt}
\resizebox{\textwidth}{!}{%
\begin{tabular}{@{}lrrrrrr@{\hspace{7pt}}rrrrrr@{}}
\toprule
 & \multicolumn{6}{c}{Multimodal ($K{=}8$, 17 tasks)} & \multicolumn{6}{c}{Cross-modal ($K{=}6$, 14 tasks)} \\
\cmidrule(lr){2-7}\cmidrule(lr){8-13}
Method & Ret. & Gen. & Core & All & Spec. & Raw & Ret. & Gen. & Core & All & Spec. & Raw \\
\midrule
Qwen3.5-4B (Base) & 100.00 & 69.06 & 92.08 & 104.58 & 60.76 & 64.66 & 100.00 & 69.06 & 94.42 & 99.45 & 62.53 & 66.26 \\
\emph{Single-Domain Specialists} & --- & --- & 100.00 & 100.00 & 61.89 & --- & --- & --- & 100.00 & 100.00 & 63.94 & --- \\
\midrule
Mean \citep{wortsman2022model} & \textbf{107.85} & \textbf{72.94} & \textbf{98.78} & \underline{112.68} & \textbf{63.86} & \textbf{68.13} & \textbf{107.88} & \textbf{72.70} & 100.41 & \underline{104.40} & \underline{65.60} & \textbf{69.66} \\
Task Arithmetic (TA) \citep{ilharco2023editing} & 81.40 & 55.34 & 71.46 & 57.92 & 44.50 & 49.60 & 72.08 & 49.40 & 53.98 & 58.74 & 35.62 & 43.50 \\
OptMerge \citep{wei2026optmerge} & \underline{107.74} & \underline{72.92} & \underline{98.42} & 112.26 & \underline{63.84} & \underline{68.11} & \underline{107.69} & \underline{72.59} & 100.11 & 104.15 & 65.54 & 69.57 \\
RegMean++ \citep{nguyen2026regmeanpp} & 107.73 & 72.79 & 97.93 & 111.62 & 63.68 & 67.96 & 107.45 & 72.52 & 100.65 & \textbf{104.52} & \textbf{65.70} & \underline{69.60} \\
Mean + SVC \citep{li2026svc} & 104.44 & 70.69 & 95.61 & 103.08 & 60.88 & 65.50 & 103.58 & 69.75 & 99.57 & 100.56 & 63.38 & 67.02 \\
WUDI \citep{cheng2025wudi} & 104.37 & 70.93 & 94.64 & 106.01 & 61.60 & 65.99 & 103.01 & 69.55 & 98.73 & 99.73 & 62.53 & 66.55 \\
\midrule
\calibflow{} ($\lambda_{\mathrm{gen}}{=}0$) & 106.21 & 71.87 & 97.27 & 112.39 & 63.01 & 67.18 & 105.04 & 70.95 & 101.71 & 102.89 & 64.53 & 68.20 \\
\calibflow{} ($\lambda_{\mathrm{gen}}{=}1$) & 105.29 & 71.41 & 97.32 & 112.20 & 63.09 & 67.01 & 105.00 & 70.80 & \underline{101.75} & 103.03 & 64.84 & 68.25 \\
\calibflow{} ($\lambda_{\mathrm{gen}}{=}2$) & 104.96 & 71.15 & 97.77 & \textbf{112.84} & 63.47 & 67.09 & 105.19 & 70.97 & \textbf{102.51} & 103.63 & 65.10 & 68.46 \\
\bottomrule
\end{tabular}}
\caption{\textbf{Public Qwen3.5-4B results.} Gen. and Spec. give unweighted raw means over Common-8 and distinct specialist tasks (9 multimodal, 6 cross-modal). Other metrics and ranks follow Table~\ref{tab:openweight_main}. Mean leads retention and overall raw mean in both suites. On the multimodal suite, Mean also leads core absorption, whereas the strongest boundary weight gives the highest all-expert absorption.}
\label{tab:app_openweight_4b}
\end{table*}

\begin{table*}[!t]
\centering
\small
\renewcommand{\arraystretch}{1.02}
\setlength{\tabcolsep}{2.2pt}
\resizebox{\textwidth}{!}{%
\begin{tabular}{@{}lrrrrrr@{\hspace{7pt}}rrrrrr@{}}
\toprule
 & \multicolumn{6}{c}{Multimodal ($K{=}8$, 17 tasks)} & \multicolumn{6}{c}{Cross-modal ($K{=}6$, 14 tasks)} \\
\cmidrule(lr){2-7}\cmidrule(lr){8-13}
Method & Ret. & Gen. & Core & All & Spec. & Raw & Ret. & Gen. & Core & All & Spec. & Raw \\
\midrule
Qwen3.5-9B (Base) & 100.00 & 74.52 & 92.23 & 98.15 & 64.18 & 69.05 & 100.00 & 74.52 & 93.26 & 95.43 & 67.80 & 71.64 \\
\emph{Single-Domain Specialists} & --- & --- & 100.00 & 100.00 & 66.66 & --- & --- & --- & 100.00 & 100.00 & 72.08 & --- \\
\midrule
Mean \citep{wortsman2022model} & 101.94 & 75.80 & 100.38 & 106.05 & 67.67 & 71.50 & 102.45 & 76.14 & 99.73 & 101.39 & 72.09 & 74.40 \\
Mean + CSP \citep{sun2026csp} & \underline{102.15} & \underline{75.92} & 100.86 & 106.44 & 68.08 & \textbf{71.77} & \textbf{102.72} & \textbf{76.33} & 99.48 & 101.22 & 71.92 & 74.44 \\
Mean + SVC \citep{li2026svc} & 101.77 & 75.56 & 101.29 & 106.20 & 67.63 & 71.36 & 101.54 & 75.37 & 100.93 & 102.07 & 72.00 & 73.92 \\
Task Arithmetic (TA) \citep{ilharco2023editing} & 77.56 & 57.69 & 65.19 & 59.04 & 47.20 & 52.13 & 89.32 & 66.37 & 66.74 & 70.89 & 48.19 & 58.58 \\
TA + CSP \citep{sun2026csp} & 87.40 & 64.86 & 76.28 & 73.12 & 54.44 & 59.34 & 93.64 & 69.37 & 94.60 & 94.55 & 66.17 & 68.00 \\
TA + SVC \citep{li2026svc} & 100.85 & 74.86 & 97.70 & 101.87 & 65.60 & 69.96 & 99.13 & 73.67 & 99.41 & 100.35 & 70.67 & 72.38 \\
TIES-Merging \citep{yadav2023ties} & 97.95 & 72.80 & 82.30 & 93.02 & 57.37 & 64.63 & 91.66 & 68.08 & 93.72 & 92.89 & 65.66 & 67.04 \\
TSV-M \citep{gargiulo2025tsv} & 101.39 & 75.27 & 100.12 & 105.20 & 67.15 & 70.97 & 100.66 & 74.88 & 98.67 & 99.90 & 70.71 & 73.09 \\
OptMerge \citep{wei2026optmerge} & \textbf{102.17} & \textbf{75.94} & 100.49 & 105.89 & 67.76 & 71.61 & 102.66 & \underline{76.29} & 99.98 & 101.62 & 72.14 & 74.51 \\
PoE-EBM \citep{bui2026poeebm} & 80.79 & 60.06 & 49.11 & 49.48 & 42.40 & 50.71 & 72.99 & 53.90 & 83.65 & 86.10 & 59.96 & 56.50 \\
RegMean \citep{jin2023dataless} & 101.98 & 75.80 & 101.23 & 106.85 & 68.16 & \underline{71.76} & \underline{102.67} & 76.27 & 98.43 & 100.24 & 71.25 & 74.12 \\
RegMean++ \citep{nguyen2026regmeanpp} & 101.91 & 75.77 & 100.82 & 106.45 & 67.99 & 71.65 & 102.50 & 76.22 & 98.82 & 100.57 & 71.40 & 74.16 \\
ESM \citep{li2026esm} & 37.66 & 28.27 & 30.87 & 28.10 & 22.24 & 25.08 & 1.59 & 1.32 & 0.00 & 0.00 & 0.00 & 0.75 \\
WUDI \citep{cheng2025wudi} & 100.45 & 74.64 & 100.56 & 105.22 & 67.59 & 70.91 & 100.96 & 75.00 & 98.07 & 99.94 & 70.46 & 73.05 \\
\midrule
\calibflow{} ($\lambda_{\mathrm{gen}}{=}0$) & 101.65 & 75.43 & \underline{102.31} & \textbf{107.43} & \underline{68.24} & 71.62 & 101.92 & 75.69 & 102.06 & 103.10 & 72.94 & 74.51 \\
\calibflow{} ($\lambda_{\mathrm{gen}}{=}1$) & 101.64 & 75.53 & 101.90 & 106.92 & 68.17 & 71.63 & 101.62 & 75.55 & \textbf{103.01} & \textbf{103.91} & \textbf{73.45} & \underline{74.65} \\
\calibflow{} ($\lambda_{\mathrm{gen}}{=}2$) & 101.44 & 75.37 & \textbf{102.44} & \underline{107.42} & \textbf{68.28} & 71.62 & 101.97 & 75.84 & \underline{102.98} & \underline{103.84} & \underline{73.28} & \textbf{74.75} \\
\bottomrule
\end{tabular}}
\caption{\textbf{Public Qwen3.5-9B results.} Gen. and Spec. give unweighted raw means over Common-8 and distinct specialist tasks (9 multimodal, 6 cross-modal). Other metrics and ranks follow Table~\ref{tab:openweight_main}. OptMerge leads retention on the multimodal suite while Mean + CSP leads retention on the cross-modal suite. On the multimodal suite, Mean + CSP achieves the highest overall raw mean (closely followed by RegMean), whereas \calibflow{} leads every specialist metric across all 14 baselines; on the cross-modal suite, \calibflow{} leads every specialist metric and overall raw mean across all 14 baselines.}
\label{tab:app_openweight_9b}
\end{table*}

\paragraph{Metrics.}
We average merged-to-Base ratios across the common tasks for retention. For each specialist, we first average merged-to-expert ratios across its native tasks. All absorption averages these values over all specialists. Core absorption restricts the average to specialists strictly outperforming Base on their native tasks. In this inventory each expert either wins or loses on every native task. We express all ratios as percentages. Raw is the unweighted mean over distinct tasks, counting shared tasks once. Base averages 69.06 on Common-8 at 4B and 74.52 at 9B. On the multimodal and cross-modal specialist tasks, respectively, Base averages 60.76 and 62.53 at 4B and 64.18 and 67.80 at 9B.

\paragraph{Why report both absorption measures?}
A weak specialist can give a high ratio even when the merge merely recovers Base performance. This matters most for the smaller multimodal models, where the all-expert ranking reverses the comparison between \calibflow{} and Mean on core absorption. The core set depends on the checkpoint inventory and changes with scale. We compare methods within each cell (\S\ref{sec:public}). We report all 52 results, including all anchor weights at both scales and all 14 baselines across both suites at 9B (Tables~\ref{tab:app_openweight_4b} and~\ref{tab:app_openweight_9b}).

\twocolumn[{
\setlength{\columnwidth}{\textwidth}
\section{Cross-Family Generalization on Gemma-4-12B-IT}
\label{app:gemma4}

\begin{table}[H]
\renewcommand{\arraystretch}{0.94}
\centering
\scriptsize
\setlength{\tabcolsep}{4pt}
\resizebox{\textwidth}{!}{%
\begin{tabular}{@{}lrrrrrrrrrrr@{}}
\toprule
\multirow{2}{*}{Method} & \multicolumn{2}{c}{General} & \multicolumn{2}{c}{Specialist} & \multirow{2}{*}{Raw25} & \multicolumn{6}{c}{Score by domain} \\
\cmidrule(lr){2-3}\cmidrule(lr){4-5}\cmidrule(lr){7-12}
 & Ret. (\%) & Avg & Abs. (\%) & Avg & & Gnd & Chart & VQA & OCR & GUI & Emb \\
\midrule
\rowcolor{groupbg}\multicolumn{12}{l}{\emph{Reference}} \\
Gemma-4-12B-IT (Base) & 100.00 & 63.28 & 77.34 & 55.08 & 57.37 & 71.50 & 70.96 & 68.33 & 52.47 & 4.96 & 43.10 \\
\emph{Single-Domain Specialists} & --- & --- & 100.00 & 68.70 & --- & 90.33 & 71.40 & 71.82 & 76.12 & 10.65 & 57.58 \\
\midrule
\rowcolor{groupbg}\multicolumn{12}{l}{\emph{Baselines}} \\
Mean \citep{wortsman2022model} & \underline{99.24} & \underline{62.80} & 84.73 & 57.90 & 59.27 & 74.77 & 71.14 & \textbf{69.73} & 57.02 & 8.03 & 45.24 \\
Mean + CSP \citep{sun2026csp} & 98.53 & 62.35 & 85.09 & 57.99 & 59.21 & 74.92 & 71.33 & 69.67 & 56.94 & 8.14 & 45.77 \\
Mean + SVC \citep{li2026svc} & 87.34 & 55.27 & 91.50 & 62.44 & 60.43 & 79.78 & 70.41 & 66.63 & 69.62 & 10.09 & 47.88 \\
Task Arithmetic (TA) \citep{ilharco2023editing} & 61.03 & 38.62 & 35.51 & 23.52 & 27.75 & 11.42 & 37.32 & 36.62 & 23.33 & 0.00 & 38.29 \\
TA + CSP \citep{sun2026csp} & 62.78 & 39.73 & 38.95 & 26.30 & 30.06 & 13.13 & 42.29 & 40.28 & 27.48 & 0.00 & 39.02 \\
TA + SVC \citep{li2026svc} & 87.07 & 55.10 & 92.60 & 62.76 & 60.62 & 80.41 & 70.58 & 66.64 & 69.92 & 10.60 & 48.12 \\
TIES-Merging \citep{yadav2023ties} & 83.08 & 52.57 & 82.03 & 58.38 & 56.75 & 74.30 & 68.12 & 64.00 & 64.83 & 6.84 & 43.78 \\
TSV-M \citep{gargiulo2025tsv} & 89.54 & 56.66 & 94.56 & 63.71 & 61.74 & 83.25 & 70.94 & 66.92 & 70.13 & 11.23 & 49.01 \\
OptMerge \citep{wei2026optmerge} & \textbf{99.29} & \textbf{62.83} & 84.86 & 57.92 & 59.29 & 74.80 & 71.16 & \underline{69.70} & 56.94 & 8.07 & 45.52 \\
PoE-EBM \citep{bui2026poeebm} & 84.73 & 53.62 & 83.86 & 57.15 & 56.16 & 76.48 & 67.29 & 64.28 & 58.10 & 8.79 & 43.69 \\
RegMean \citep{jin2023dataless} & 98.72 & 62.47 & 94.46 & 62.27 & 62.33 & 81.88 & 70.97 & 68.64 & 66.13 & 12.34 & 45.13 \\
RegMean++ \citep{nguyen2026regmeanpp} & 32.10 & 20.31 & 25.12 & 17.64 & 18.39 & 23.28 & 5.48 & 32.13 & 9.62 & 0.00 & 34.48 \\
ESM \citep{li2026esm} & 89.18 & 56.43 & 95.58 & 65.71 & 63.11 & 85.21 & \underline{71.37} & 67.15 & \textbf{73.89} & 10.09 & \textbf{54.07} \\
Expert-Merging++ \citep{zhang2025expertmerging} & 84.17 & 53.26 & 82.60 & 58.48 & 57.02 & 74.34 & 70.00 & 65.91 & 63.38 & 6.90 & 43.45 \\
ProDistill \citep{xu2025prodistill} & 91.43 & 57.86 & 88.31 & 60.45 & 59.73 & 81.59 & 69.98 & 63.57 & 64.08 & 9.51 & 45.83 \\
WUDI \citep{cheng2025wudi} & 92.02 & 58.23 & 96.72 & 64.21 & 62.53 & 85.25 & 70.28 & 66.66 & 68.92 & 11.97 & 52.82 \\
\midrule
\rowcolor{groupbg}\multicolumn{12}{l}{\emph{Spectral flow}} \\
\irlspassrow
\calibflow{} ($\lambda_{\mathrm{gen}}{=}0$) & 92.24 & 58.37 & \textbf{99.20} & \underline{65.95} & \underline{63.83} & \textbf{86.89} & 71.31 & 67.18 & \underline{72.84} & \textbf{12.55} & \underline{53.05} \\
\irlspassrow
\textbf{\calibflow{}} ($\lambda_{\mathrm{gen}}{=}1$)$^\dagger$ & 96.57 & 61.11 & \underline{99.09} & \textbf{65.98} & \textbf{64.62} & \underline{86.59} & \textbf{71.69} & 67.70 & 72.83 & \underline{12.40} & 52.95 \\
\bottomrule
\end{tabular}}
\caption{\textbf{Gemma-4-12B-IT on 25 benchmarks.} Avg and \emph{Score by domain} give unweighted raw means on Common7, Expert18 and each specialist domain. Raw25 weights all 25 tasks equally. \textbf{Bold} and \underline{underlining} mark the top two distinct merged scores, excluding Reference rows. $^\dagger$Uses general prompts.}
\label{tab:gemma4_domains}
\end{table}

}]
\renewcommand{\dbltopfraction}{0.96}
\renewcommand{\textfraction}{0.04}
\begin{figure*}[t]
    \centering
    \includegraphics[width=\textwidth]{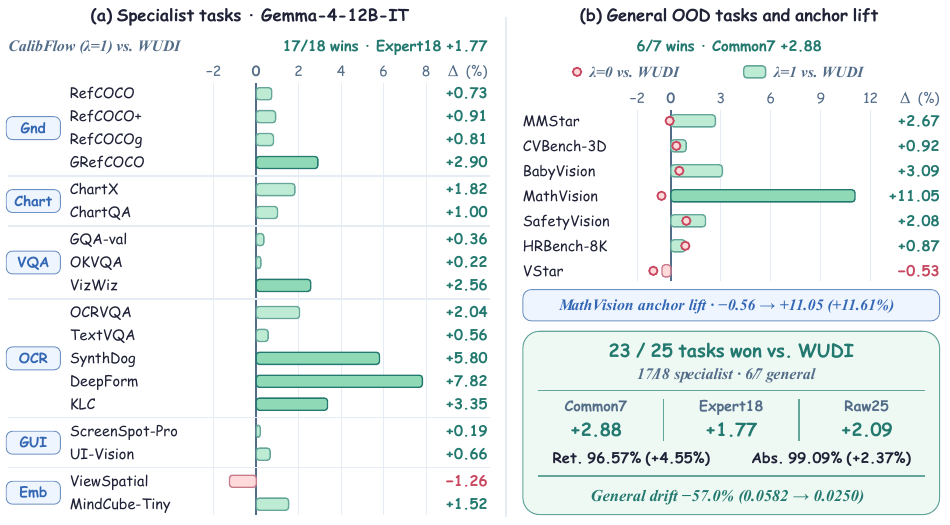}
    \caption{\textbf{Gemma-4-12B-IT vs.\ WUDI.} (a) Anchored specialist wins ($17/18$). (b) Common7 differences at $\lambda_{\mathrm{gen}}{=}0$ and $\lambda_{\mathrm{gen}}{=}1$. Anchoring lifts MathVision by $+11.61\%$ with $6/7$ general wins, $23/25$ overall and $57.0\%$ less general drift.}
    \label{fig:gemma4_tasks}
\end{figure*}

\begin{table*}[t]
\centering
\scriptsize
\renewcommand{\arraystretch}{0.91}
\setlength{\tabcolsep}{8.8pt}
\resizebox{\textwidth}{!}{%
\begin{tabular}{@{}lrrrrrrrr@{}}
\toprule
Benchmark & Base & Ref. & Mean & RegMean & WUDI & \calibflow{} ($\lambda{=}0$) & \calibflow{} ($\lambda{=}1$) & $\Delta$ vs.\ WUDI \\
\midrule
RefCOCO & 81.19 & 93.78 & 85.17 & 89.25 & 90.33 & 91.59 & 91.06 & $+0.73$ \\
RefCOCO+ & 70.00 & 91.39 & 75.50 & 81.91 & 84.51 & 86.76 & 85.42 & $+0.91$ \\
RefCOCOg & 81.45 & 89.60 & 86.00 & 88.15 & 87.14 & 87.89 & 87.95 & $+0.81$ \\
GRefCOCO & 53.34 & 86.56 & 52.39 & 68.19 & 79.03 & 81.30 & 81.93 & $+2.90$ \\
\midrule
ChartX & 62.24 & 61.28 & 62.67 & 61.89 & 59.64 & 61.02 & 61.46 & $+1.82$ \\
ChartQA & 79.68 & 81.52 & 79.60 & 80.04 & 80.92 & 81.60 & 81.92 & $+1.00$ \\
\midrule
GQA-val & 73.73 & 76.72 & 75.99 & 76.48 & 76.21 & 76.45 & 76.57 & $+0.36$ \\
OKVQA & 65.32 & 68.47 & 67.24 & 69.12 & 69.30 & 69.58 & 69.52 & $+0.22$ \\
VizWiz & 65.92 & 70.28 & 65.96 & 60.32 & 54.45 & 55.51 & 57.01 & $+2.56$ \\
\midrule
OCRVQA & 68.61 & 83.16 & 67.06 & 69.79 & 75.30 & 78.02 & 77.34 & $+2.04$ \\
TextVQA & 71.36 & 75.06 & 72.94 & 73.08 & 72.62 & 73.06 & 73.18 & $+0.56$ \\
SynthDog & 20.20 & 79.00 & 33.20 & 57.20 & 68.20 & 74.60 & 74.00 & $+5.80$ \\
DeepForm & 27.82 & 60.69 & 36.32 & 51.95 & 48.97 & 55.63 & 56.78 & $+7.82$ \\
KLC & 74.38 & 82.71 & 75.60 & 78.62 & 79.51 & 82.90 & 82.86 & $+3.35$ \\
\midrule
ScreenSpot-Pro & 2.59 & 8.10 & 4.55 & 9.23 & 9.61 & 9.99 & 9.80 & $+0.19$ \\
UI-Vision & 7.34 & 13.20 & 11.51 & 15.45 & 14.33 & 15.10 & 14.99 & $+0.66$ \\
\midrule
ViewSpatial & 36.40 & 44.59 & 35.35 & 35.21 & 42.30 & 40.67 & 41.04 & $-1.26$ \\
MindCube-Tiny & 49.81 & 70.57 & 55.14 & 55.05 & 63.33 & 65.43 & 64.86 & $+1.52$ \\
\midrule
MMStar & 72.60 & 72.60 & 72.53 & 72.47 & 68.60 & 68.53 & 71.27 & $+2.67$ \\
CVBench-3D & 90.58 & 90.58 & 90.00 & 89.08 & 89.00 & 89.33 & 89.92 & $+0.92$ \\
BabyVision & 19.85 & 19.85 & 19.59 & 19.59 & 12.63 & 13.14 & 15.72 & $+3.09$ \\
MathVision & 63.91 & 63.91 & 59.84 & 60.16 & 48.39 & 47.83 & 59.44 & $+11.05$ \\
SafetyVision & 81.99 & 81.99 & 82.22 & 82.45 & 81.06 & 81.99 & 83.14 & $+2.08$ \\
HRBench-8K & 55.37 & 55.37 & 56.25 & 56.50 & 54.00 & 54.87 & 54.87 & $+0.87$ \\
VStar & 58.64 & 58.64 & 59.16 & 57.07 & 53.93 & 52.88 & 53.40 & $-0.53$ \\
\bottomrule
\end{tabular}}
\caption{\textbf{Gemma-4-12B-IT task scores (\%).} Blocks follow the domain order above, then Common7. Ref. is the native specialist or Base for general tasks. We subtract WUDI from \calibflow{} ($\lambda{=}1$) before rounding to obtain $\Delta$ (\%).}
\label{tab:gemma4_tasks}
\end{table*}

\paragraph{Parameter scope.}
Google Gemma-4-12B-IT \citep{gemma2026gemma4} uses full and sliding attention in a $1{:}5$ ratio. We solve 328 two-dimensional language matrices across 192 activation streams. Of 677 tensors, 184 use mean deltas, including the tied input/output embedding. The remaining 165 stay at Base, including vision and audio parameters.

\paragraph{Calibration.}
We collect 256 unlabeled prompts per specialist and 256 unlabeled general prompts filtered for benchmark leakage (Appendix~\ref{app:k6_scaling}). Embodied skips 66 prompts longer than 4,096 tokens to fill its quota. The other six pools skip none.
We reuse the byte-identical solver without tuning, with $t_s=2.5$, smooth MAD--tanh weighting ($\gamma_{\max}=\ln 1.26$, $\tau=2.0$) and adaptive mixing $(\alpha_0,\kappa_\alpha)=(0.42,0.75)$ in $[0.24,0.62]$.

\paragraph{Solve diagnostics.}
Normalized specialist weights span $[0.797,1.247]$ at $\lambda_{\mathrm{gen}}=0$ and $[0.801,1.250]$ at $\lambda_{\mathrm{gen}}=1$. Both solves have zero saturated weights and zero CPU eigensolver fallbacks. The mean general-subspace energy ratio falls from $0.0582$ to $0.0250$ (a $57.0\%$ reduction).

\paragraph{Evaluation.}
Tables~\ref{tab:gemma4_domains} and~\ref{tab:gemma4_tasks} report both settings on the benchmarks in Appendices~\ref{app:common7} and~\ref{app:k6_scaling}.
For retention we divide Common7 means rounded to hundredths. Absorption averages unrounded domain ratios. All six references are local.

\paragraph{Anchor ablation.}
Unanchored \calibflow{} leads absorption at $99.20\%$ and retains $92.24\%$, exceeding WUDI \citep{cheng2025wudi} by $2.48\%$ and $0.22\%$, respectively, with wins on $21/25$ tasks.
Adding the unlabeled general anchor \mbox{($\lambda_{\mathrm{gen}}=0\to 1$)} raises retention by $4.33\%$ to $96.57\%$ and Common7 by $2.74\%$. Scores rise on $6/7$ general benchmarks and tie on HRBench-8K. MathVision improves from $47.83\%$ to $59.44\%$ ($+11.61\%$).
Expert18 rises from $65.95\%$ to $65.98\%$ and Raw25 from $63.83\%$ to $64.62\%$ ($+0.79\%$), while macro absorption falls to $99.09\%$ ($-0.11\%$).

\paragraph{Task comparisons.}
Anchored \calibflow{} outperforms WUDI on $23/25$ tasks ($6/7$ general and $17/18$ specialist), losing only VStar and ViewSpatial (Figure~\ref{fig:gemma4_tasks}). Both settings strictly dominate twelve of sixteen baselines on retention and absorption (WUDI, ESM, TSV-M, Expert-Merging++, ProDistill, PoE-EBM, RegMean++, TIES-Merging, TA, TA + CSP, TA + SVC and Mean + SVC).

\paragraph{Raw scores.}
Anchored \calibflow{} gains $2.88\%$ on Common7, $1.77\%$ on Expert18 and $2.09\%$ on Raw25 over WUDI. The largest gains are on MathVision ($+11.05\%$), DeepForm ($+7.82\%$) and SynthDog ($+5.80\%$). SafetyVision improves by $2.08\%$ and exceeds Base. Relative to RegMean, the gains on Expert18 and Raw25 are $3.71\%$ and $2.29\%$.

\paragraph{Baseline comparisons.}
Against RegMean, anchored \calibflow{} gains $4.63\%$ in absorption and loses $2.15\%$ in retention.
ESM \citep{li2026esm} leads OCR ($97.06\%$) and Embodied ($93.90\%$) absorption but retains $89.18\%$, scoring $30.43\%$ on MathVision. Anchored \calibflow{} exceeds ESM by $7.39\%$ in retention, $3.51\%$ in absorption and $1.51\%$ on Raw25. Gains over ProDistill \citep{xu2025prodistill} are $5.14\%$, $10.78\%$ and $4.89\%$. TSV-M \citep{gargiulo2025tsv} achieves $94.56\%$ absorption ($63.71$ Expert18) but retains $89.54\%$ (dropping to $38.26\%$ on MathVision); anchored \calibflow{} leads TSV-M on $24/25$ tasks ($18/18$ specialist, $+7.03\%$ retention, $+4.53\%$ absorption and $+2.88$ Raw25).

\twocolumn[{
\setlength{\columnwidth}{\textwidth}
\section{High-Multiplicity Cross-Modal Stress Test (\texorpdfstring{$K{=}16$}{K=16})}
\label{app:mix16}

\begin{table}[H]
\centering
\footnotesize
\renewcommand{\arraystretch}{0.86}
\setlength{\tabcolsep}{7.6pt}
\resizebox{\textwidth}{!}{%
\begin{tabular}{@{}lrrrrrrrr@{}}
\toprule
Method & Ret. (\%) & C8 Avg & LLM-G & LLM-V & MLLM-G & MLLM-V & \textbf{Abs. (\%)} & 16K Avg \\
\midrule
\rowcolor{groupbg}\multicolumn{9}{l}{\emph{Qwen3.5-0.8B}} \\
Base & 100.00 & 46.36 & 55.57 & 87.87 & 81.40 & 77.12 & 73.03 & --- \\
\emph{Specialists} & --- & --- & 100.00 & 100.00 & 100.00 & 100.00 & 100.00 & --- \\
WUDI & 28.41 & 14.62 & 14.83 & 38.95 & 20.67 & 13.35 & 19.94 & 0.00 \\
\irlspassrow
\calibflow{} (1-Pass) & \underline{112.14} & \underline{49.20} & \underline{67.99} & \underline{86.47} & \underline{82.92} & \underline{63.99} & \underline{76.24} & \underline{6.13} \\
\irlspassrow
\calibflow{} ($\lambda_{\mathrm{gen}}{=}1$)$^\dagger$ & \textbf{120.96} & \textbf{53.27} & \textbf{78.44} & \textbf{90.68} & \textbf{85.31} & \textbf{80.45} & \textbf{83.07} & \textbf{9.55} \\
\rowcolor{groupbg}\multicolumn{9}{l}{\emph{Qwen3.5-2B}} \\
Base & 100.00 & 60.80 & 45.52 & 93.94 & 65.59 & 89.24 & 73.23 & --- \\
\emph{Specialists} & --- & --- & 100.00 & 100.00 & 100.00 & 100.00 & 100.00 & --- \\
WUDI & 102.90 & 60.99 & 80.15 & 86.89 & \underline{78.43} & 88.60 & 84.04 & \textbf{32.95} \\
\irlspassrow
\calibflow{} (1-Pass) & \underline{104.50} & \underline{61.91} & \textbf{85.48} & \underline{91.42} & 77.53 & \textbf{93.96} & \underline{88.24} & 27.53 \\
\irlspassrow
\calibflow{} ($\lambda_{\mathrm{gen}}{=}1$)$^\dagger$ & \textbf{105.22} & \textbf{62.37} & \underline{82.53} & \textbf{93.00} & \textbf{84.33} & \underline{93.02} & \textbf{88.45} & \underline{32.37} \\
\rowcolor{groupbg}\multicolumn{9}{l}{\emph{Qwen3.5-4B}} \\
Base & 100.00 & 68.95 & 80.77 & 96.65 & 89.86 & 93.59 & 88.59 & --- \\
\emph{Specialists} & --- & --- & 100.00 & 100.00 & 100.00 & 100.00 & 100.00 & --- \\
WUDI & 106.48 & 71.35 & \textbf{94.74} & \textbf{109.53} & 74.14 & 100.57 & 91.31 & \textbf{55.25} \\
\irlspassrow
\calibflow{} (1-Pass) & \textbf{110.62} & \textbf{74.09} & \underline{94.11} & \underline{106.71} & \textbf{94.77} & \textbf{105.66} & \textbf{98.35} & 54.30 \\
\irlspassrow
\calibflow{} ($\lambda_{\mathrm{gen}}{=}1$)$^\dagger$ & \underline{109.18} & \underline{73.27} & 92.97 & 104.11 & \underline{94.17} & \underline{104.13} & \underline{97.08} & \underline{54.33} \\
\rowcolor{groupbg}\multicolumn{9}{l}{\emph{Qwen3.5-9B}} \\
Base & 100.00 & 74.50 & 80.92 & 94.84 & 91.86 & 90.20 & 89.32 & --- \\
\emph{Specialists} & --- & --- & 100.00 & 100.00 & 100.00 & 100.00 & 100.00 & --- \\
WUDI & 96.65 & 71.88 & \textbf{103.97} & \underline{95.43} & 69.19 & 85.76 & 85.92 & \textbf{67.61} \\
\irlspassrow
\calibflow{} (1-Pass) & \textbf{101.37} & \textbf{75.26} & 98.46 & \textbf{100.19} & \underline{98.50} & \textbf{99.58} & \underline{98.97} & 58.51 \\
\irlspassrow
\calibflow{} ($\lambda_{\mathrm{gen}}{=}1$)$^\dagger$ & \underline{101.15} & \underline{75.14} & \underline{99.73} & \textbf{100.19} & \textbf{98.76} & \underline{98.92} & \textbf{99.33} & \underline{59.63} \\
\bottomrule
\end{tabular}}
\caption{\textbf{Mix-16 across four Qwen3.5 scales (0.8B--9B).} Ret.\ averages Common-8 ratios to Base. C8 Avg and 16K Avg are raw means. G and V denote general and vertical specialists. Abs.\ pools the four quadrants by eligible benchmark. Base and \emph{Specialists} provide reference anchors per scale. \textbf{Bold} and \underline{underlining} mark the top two distinct merged scores per scale. $^\dagger$Uses the general anchor.}
\label{tab:mix16_summary}
\end{table}
}]

\begin{figure*}[t]
\centering
\includegraphics[width=0.97\textwidth]{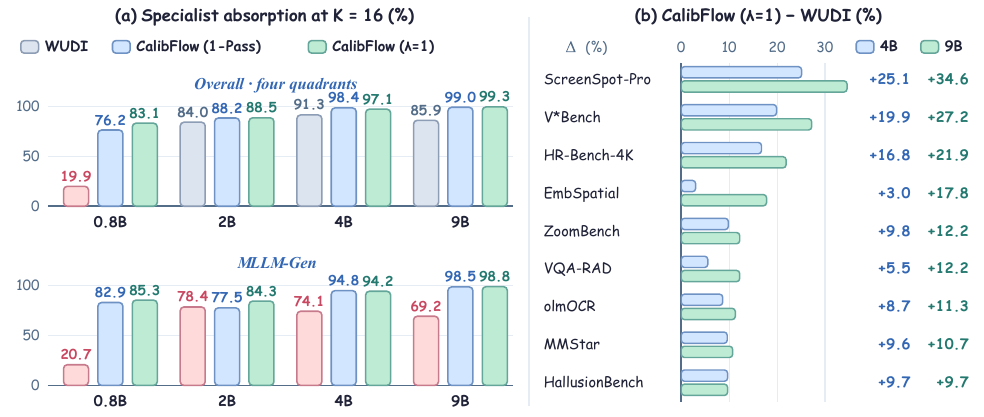}
\caption{\textbf{Cross-modal robustness at $K{=}16$ across four scales.} (a) Overall absorption and its general multimodal subset across Qwen3.5-0.8B, 2B, 4B and 9B; red highlights WUDI collapse at 0.8B and degradation on MLLM-Gen. (b) Anchored \textbf{\calibflow{}} gains over WUDI on selected visual tasks at 4B and 9B, led by ScreenSpot-Pro and V*Bench.}
\label{fig:mix16_robustness}
\end{figure*}

\begin{table*}[t]
\centering
\footnotesize
\renewcommand{\arraystretch}{0.94}
\setlength{\tabcolsep}{3.5pt}
\begin{tabular*}{\textwidth}{@{\extracolsep{\fill}}lrrrrrrrrrr@{}}
\toprule
& \multicolumn{5}{c}{Qwen3.5-4B} & \multicolumn{5}{c}{Qwen3.5-9B} \\
\cmidrule(lr){2-6}\cmidrule(lr){7-11}
Benchmark & Ref. & WUDI & 1-Pass & $\lambda_{\mathrm{gen}}{=}1$ $^\dagger$ & $\Delta$ & Ref. & WUDI & 1-Pass & $\lambda_{\mathrm{gen}}{=}1$ $^\dagger$ & $\Delta$ \\
\midrule
\rowcolor{groupbg}\multicolumn{11}{l}{\emph{General benchmarks (Ref.\ = Base)}} \\
MMStar & 65.87 & 57.60 & \textbf{68.07} & \underline{67.20} & $+9.60$ & 67.53 & 59.80 & \textbf{71.73} & \underline{70.53} & $+10.73$ \\
MMBench-EN & 87.50 & 86.10 & \textbf{89.90} & \underline{89.70} & $+3.60$ & 89.90 & 83.70 & \textbf{90.70} & \underline{90.60} & $+6.90$ \\
HallusionBench & 66.14 & 65.62 & \underline{74.34} & \textbf{75.29} & $+9.67$ & 74.24 & 64.46 & \underline{73.50} & \textbf{74.13} & $+9.67$ \\
\rowcolor{groupbg}\multicolumn{11}{l}{\emph{Specialist benchmarks (Ref.\ = Corresponding Specialist)}} \\
HR-Bench-4K & 76.62 & 59.50 & \underline{75.62} & \textbf{76.25} & $+16.75$ & 78.00 & 56.75 & \underline{78.25} & \textbf{78.63} & $+21.88$ \\
ZoomBench & 52.96 & 39.93 & \textbf{50.95} & \underline{49.76} & $+9.83$ & 53.08 & 39.46 & \textbf{51.78} & \underline{51.66} & $+12.20$ \\
V*Bench & 83.25 & 60.21 & \textbf{80.63} & \underline{80.10} & $+19.89$ & 82.72 & 53.40 & \textbf{82.20} & \underline{80.63} & $+27.23$ \\
ScreenSpot-Pro & --- & 5.00 & \textbf{31.82} & \underline{30.11} & $+25.11$ & 46.43 & 12.27 & \textbf{47.50} & \underline{46.87} & $+34.60$ \\
olmOCR-Bench & 54.85 & 39.06 & \textbf{47.89} & \underline{47.71} & $+8.65$ & 53.08 & 39.12 & \underline{49.68} & \textbf{50.40} & $+11.28$ \\
EmbSpatial & 71.50 & 74.40 & \textbf{79.60} & \underline{77.40} & $+3.00$ & 81.00 & 63.80 & \underline{81.50} & \textbf{81.60} & $+17.80$ \\
Chinese-EcomQA & 79.19 & \underline{76.88} & \textbf{79.19} & \textbf{79.19} & $+2.31$ & 79.77 & 73.99 & \textbf{78.61} & \underline{77.46} & $+3.47$ \\
AfriMMLU & 40.00 & \textbf{46.60} & \underline{44.00} & 43.40 & $-3.20$ & 46.20 & \underline{42.40} & \textbf{50.00} & \textbf{50.00} & $+7.60$ \\
VQA-RAD & --- & 51.22 & \underline{56.32} & \textbf{56.76} & $+5.54$ & --- & 46.34 & \underline{55.21} & \textbf{58.54} & $+12.20$ \\
PathVQA & --- & 30.70 & \underline{36.50} & \textbf{37.10} & $+6.40$ & --- & 31.90 & \underline{36.10} & \textbf{37.30} & $+5.40$ \\
\bottomrule
\end{tabular*}
\caption{\textbf{Multimodal and vertical scores (\%).} Within each scale we compare WUDI, \calibflow{} (1-Pass) and \calibflow{} ($\lambda_{\mathrm{gen}}{=}1$)$^\dagger$ alongside Reference (Ref.) scores: pretrained Base on general benchmarks and the strongest Base-beating specialist on specialist benchmarks (dashes indicate tasks without a Base-beating specialist at that scale). We compute $\Delta$ (\%) relative to WUDI for the anchored merge before rounding. Ranks follow Table~\ref{tab:mix16_summary}.}
\label{tab:mix16_breakdown}
\end{table*}

\nobalance
\paragraph{Pool and protocol.}
At each of Qwen3.5-0.8B, 2B, 4B and 9B \citep{qwen2026qwen35}, Mix-16 combines five general LLMs, five general MLLMs, three vertical LLMs and three vertical MLLMs. We evaluate 27 tasks at 0.8B, 29 at 2B and 28 at 4B and 9B.
At 2B--9B, the six vertical experts cover African languages, clinical medicine, medical image understanding (VQA-RAD, \citealp{lau2018vqarad}; PathVQA, \citealp{he2020pathvqa}), embodied spatial reasoning, e-commerce and either multilingual translation (2B and 9B) or Portuguese academic tasks (4B); at 0.8B, they cover French, African languages/translation, clinical medicine, Thai OCR, e-commerce and game visual understanding. Full 16-expert rosters and configurations for every scale are provided in our public repository.

We compare weight-only WUDI \citep{cheng2025wudi} with two \calibflow{} configurations, both using 256 domain prompts per specialist and excluding text-only experts from visual updates. The one-pass variant captures expert-native activations with interference weights and $\lambda_{\mathrm{gen}}{=}0$. Canonical two-pass \calibflow{} captures activations on frozen Base with smooth MAD--tanh weighting, 256 additional unlabeled general prompts, $\lambda_{\mathrm{gen}}{=}1$ and $t_s{=}2.5$.

\paragraph{Scoring.}
We retain the positive-gain criterion of Appendix~\ref{app:openweight}. Where specialists share a benchmark, we select the strongest specialist that outperforms Base. We average merged-to-specialist ratios within each quadrant and pool all eligible benchmarks with equal weight for overall absorption. The eligible sets differ across scales (18, 13, 12 and 15 benchmarks for 0.8B, 2B, 4B and 9B, respectively), so we compare methods within each scale.

\paragraph{Multimodal collapse.}
Both \calibflow{} settings outperform WUDI on Common-8 retention and overall absorption at all four scales (Table~\ref{tab:mix16_summary}). At 0.8B, weight-only WUDI collapses catastrophically to $28.41\%$ retention and $19.94\%$ absorption ($20.67\%$ on MLLM-Gen, $0.00$ on 16K reasoning), whereas anchored \calibflow{} achieves $120.96\%$ retention ($+92.55\%$, exceeding Base as specialists curb small-model reasoning loops) and $83.07\%$ absorption ($+63.13\%$). At 9B, anchored \calibflow{} gains $+4.50\%$ retention and $+13.41\%$ absorption, keeping all four quadrants within $98.76\%$--$100.19\%$.

WUDI captures only $20.67\%$ of general multimodal specialist performance at 0.8B, $74.14\%$ at 4B and $69.19\%$ at 9B; ScreenSpot-Pro falls to $0.00\%$ (0.8B), $5.00\%$ (4B) and $12.27\%$ (9B), and V*Bench to $9.42\%$ (0.8B) and $53.40\%$ (9B). Both 16-expert flow variants recover this lost capability across scales (Figure~\ref{fig:mix16_robustness}, Table~\ref{tab:mix16_breakdown}).

\paragraph{Scale and long reasoning.}
At 0.8B and 2B, switching from one pass to anchored two-pass flow yields consistent gains ($+8.82\%$ retention, $+6.83\%$ absorption and $+3.42$ 16K mean at 0.8B; $+6.80\%$ MLLM-Gen and $+4.84$ 16K mean at 2B). At 4B, one pass leads overall absorption ($98.35\%$ vs.\ $97.08\%$).

The 16K mean covers GPQA-Diamond \citep{rein2024gpqa}, MATH-500 \citep{hendrycks2021math,lightman2024verify} and LiveCodeBench \citep{jain2025livecodebench}. Anchored \calibflow{} leads this measure at 0.8B ($9.55$ vs.\ $0.00$ for WUDI), while WUDI leads at 2B--9B ($67.61$ vs.\ $59.63$ at 9B) at the expense of Common-8 retention ($96.65\%$) and severe multimodal degradation. On AfriMMLU \citep{adelani2025irokobench} at 4B, anchored \calibflow{} trails WUDI by $3.20\%$.

\end{document}